\documentclass{article}
\usepackage{iclr2027_conference,times}

\usepackage{algcompatible}

\usepackage[utf8]{inputenc} %
\usepackage[T1]{fontenc}    %
\usepackage{amsmath}
\usepackage{amsfonts}       %
\usepackage{url}            %
\usepackage{booktabs}       %
\usepackage{nicefrac}       %
\usepackage{microtype}      %
\usepackage{xcolor}         %
\usepackage{bm}
\usepackage{diagbox}
\usepackage{oplotsymbl}
\usepackage{pgfplots}
\usepackage{wrapfig}
\usepackage{multirow}
\usepackage{tablefootnote}
\usepackage{makecell}

\usepackage{etoc}
\makeatletter
\let\addcontentsline\@addcontentsline
\makeatother

\usetikzlibrary{patterns}

\usepackage[export]{adjustbox} %
\usepackage{tikz}
\usepackage{pifont} %
\usepackage{circledsteps} %

\usepackage[ruled,vlined]{algorithm2e}

\SetKwInput{KwInput}{Input}                %
\SetKwInput{KwOutput}{Output}              %

\newif\ifdraft
\draftfalse

\usepackage{xparse}
\usepackage{xspace}
\usepackage{tikz}
\usepackage{float}
\usepackage{multirow}
\usepackage{multicol}
\usepackage{colortbl}
\usepackage{array}
\newcommand{\PreserveBackslash}[1]{\let\temp=\\#1\let\\=\temp}
\newcolumntype{C}[1]{>{\PreserveBackslash\centering}p{#1}}
\newcolumntype{R}[1]{>{\PreserveBackslash\raggedleft}p{#1}}
\newcolumntype{L}[1]{>{\PreserveBackslash\raggedright}p{#1}}

\usepackage[T2A,T1]{fontenc}
\usepackage{CJKutf8}
\usepackage{booktabs}
\providecommand{\cyr}[1]{{\fontencoding{T2A}\selectfont #1}}
\providecommand{\zh}[1]{\begin{CJK}{UTF8}{gbsn}#1\end{CJK}}
\providecommand{\ja}[1]{\begin{CJK}{UTF8}{min}#1\end{CJK}}

\usepackage{microtype}
\usepackage{graphicx}
\usepackage{mathtools}
\usepackage{float}
\usepackage{subcaption}
\usepackage{booktabs} %
\usepackage[shortlabels]{enumitem}

\usepackage{amssymb}%
\usepackage{pifont}%

\usepackage{bbold}

\usepackage{hyperref,amssymb,enumitem}

\setlist[itemize]{leftmargin=*}
\setlist[enumerate]{leftmargin=*}

\newcommand{\cmark}{\ding{51}}%
\newcommand{\xmark}{\ding{53}}%

\newcommand*{\rej}{{\ooalign{\lower.3ex\hbox{$\sqcup$}\cr\raise.4ex\hbox{$\sqcap$}}}}

\usepackage{stackengine}

\usepackage{xcolor}

\newcommand{\ie}{\textit{i.e.,}\@\xspace}
\newcommand{\eg}{\textit{e.g.,}\@\xspace}

\graphicspath{{images/}}

\newcommand{\oursmath}{\texttt{PII-RADAR}}
\newcommand{\ours}{\oursmath\@\xspace}

\newcommand{\stories}{Long Stories (Short)\@\xspace}

\usepackage{booktabs,arydshln}
\makeatletter
\def\adl@drawiv#1#2#3{%
        \hskip.5\tabcolsep
        \xleaders#3{#2.5\@tempdimb #1{1}#2.5\@tempdimb}%
                #2\z@ plus1fil minus1fil\relax
        \hskip.5\tabcolsep}
\newcommand{\cdashlinelr}[1]{%
  \noalign{\vskip\aboverulesep
           \global\let\@dashdrawstore\adl@draw
           \global\let\adl@draw\adl@drawiv}
  \cdashline{#1}
  \noalign{\global\let\adl@draw\@dashdrawstore
           \vskip\belowrulesep}}
\makeatother

\usepackage{cleveref}
\crefname{figure}{Fig.}{Figs.}
\Crefname{figure}{Fig.}{Figs.}
\crefname{table}{Tab.}{Tabs.}
\Crefname{table}{Tab.}{Tabs.}

\crefalias{prop}{proposition} %

\newcommand{\nlp}[1]{}

\newcolumntype{x}[1]{>{\centering\arraybackslash\hspace{0pt}}p{#1}}

\ifdraft

\usepackage[textsize=tiny]{todonotes}
\definecolor{darkpastelgreen}{rgb}{0.01, 0.75, 0.24}
\newcommand\adam[1]{{\textcolor{blue}{[Adam: #1]}}}
\newcommand\franzi[1]{{\textcolor{red}{[Franzi: #1]}}}
\newcommand\bartek[1]{{\textcolor{darkpastelgreen}{[Bartek: #1]}}}
\newcommand\antoni[1]{{\textcolor{violet}{[Antoni: #1]}}}
\newcommand\om[1]{{\textcolor{orange}{[Om: #1]}}}

\else
\usepackage[disable]{todonotes}
\newcommand{\mycomment}[1]{}
\newcommand{\bartek}[1]{}
\newcommand{\antoni}[1]{}
\newcommand{\adam}[1]{}
\newcommand{\franzi}[1]{}
\newcommand{\om}[1]{}
\fi

\newcommand{\Aug}{\text{Aug}}

\newcommand{\alignexp}[2]%
{\underset{ {#2}', {#2}'' \sim \Aug(x) }{\mathbb{E}} [ d\left({#1}({#2}'), {#1}({#2}'')\right) ] }

\newcommand{\tpratfive}{TPR@5\%FPR\xspace}
\newcommand{\tpratone}{TPR@1\%FPR\xspace}

\usepackage{tcolorbox}
\usepackage{xcolor}
\usepackage{soul}
\tcbuselibrary{skins,breakable}

\definecolor{goldbg}{RGB}{255,236,179}   %
\definecolor{missbg}{RGB}{255,205,210}   %

\newcommand{\g}[1]{{\sethlcolor{goldbg}\hl{#1}}}   %
\newcommand{\m}[1]{{\sethlcolor{missbg}\hl{#1}}}   %

\newtcolorbox{doccase}[1]{
  breakable, enhanced,
  colback=white, colframe=gray!40, boxrule=0.4pt, arc=2pt,
  colbacktitle=white, coltitle=black,
  fonttitle=\bfseries\small\ttfamily,
  title={#1}}

\crefname{equation}{Eq.}{Eq.}%
\crefname{section}{Sec.}{Section}%
\AddToHook{cmd/appendix/before}{%
\crefalias{section}{appendix}%
\crefalias{subsection}{appendix}%
}
\crefname{appendix}{Appx.}{Appx.}%
\Crefname{appendix}{Appx.}{Appx.}%

\newtcolorbox{docbox}{
  breakable, enhanced,
  colback=white, colframe=gray!35, boxrule=0.4pt, arc=2pt,
  left=8pt, right=8pt, top=8pt, bottom=8pt}

\usepackage{amsmath,amsfonts,bm}

\def\eqref#1{equation~\ref{#1}}

\def\1{\bm{1}}

\DeclareMathAlphabet{\mathsfit}{\encodingdefault}{\sfdefault}{m}{sl}
\SetMathAlphabet{\mathsfit}{bold}{\encodingdefault}{\sfdefault}{bx}{n}

\renewcommand{\paragraph}[1]{\noindent\textbf{#1}~~}

\newcommand{\reb}[1]{{\textcolor{black}{#1}}}
\usepackage[normalem]{ulem}

\usepackage{hyperref}       %

\newcommand{\ourtitle}{PII-RADAR: RApid Detection And Replacement for PII Scrubbing}
\title{\ourtitle}

\author{%
    {\fontsize{9.2}{11}\selectfont Antoni Kowalczuk\textsuperscript{*1}\enspace
    Bart\l{}omiej Marek\textsuperscript{*1}\enspace
    Om Thakkar\textsuperscript{2}\enspace
    Adam Dziedzic\textsuperscript{1}\enspace
    Franziska Boenisch\textsuperscript{\textdagger 3,4,5}}\\
    {\small \textsuperscript{1}CISPA Helmholtz Center for Information Security \enspace
    \textsuperscript{2}OpenAI \enspace
    \textsuperscript{3}Technical University of Munich}\\
    {\small \textsuperscript{4}Fraunhofer AISEC \enspace
    \textsuperscript{5}Munich Center for Machine Learning} \\
    {\small \{antoni.kowalczuk,bartlomiej.marek,dziedzic\}@cispa.de \enspace om@openai.com \enspace franziska.boenisch@tum.de}
}

\iclrfinalcopy
\begin{document}
\etocdepthtag.toc{main}

\maketitle
\begingroup
\renewcommand\thefootnote{}
\footnotetext{\textsuperscript{*}Equal contribution. \enspace
  \textsuperscript{\textdagger}Main work done at CISPA. \enspace
 }
\endgroup
\begin{abstract}
Large language models have been shown to leak their training data, which becomes a privacy risk when this data contains personal information. That vulnerable data is commonly removed using scrubbers, i.e., tools that detect personally identifiable information (PII) in a document. However, scrubbers are imperfect and miss some PII in the training data.  In this work, we first show that, while scrubbing leaves less information exposed, the PII it misses becomes significantly more vulnerable. The leakage we observe increases with the detection rate, so scrubbers with stronger detectors increase the risk for missed PII. We identify PII removal as the primary cause of this leakage, because it leaves only a small amount of real PII in the dataset, which the model then memorizes. While synthetic rewriting of the detected PII should, in theory, resolve this issue,  current rewriting tools generate highly repetitive or malformed text, increasing the risk similarly to removal. To address this issue, we propose \ours, a novel scrubber that replaces each detected PII with a realistic one of the same type, drawn from a pool of validated synthetic identities and formatted to match the original document.  Contrary to other rewriting scrubbers, \ours's replacements are diverse, well-formed, and non-repetitive, lowering the privacy risk of any PII it misses \textbf{\reb{by} up to $\mathbf{3\times}$} compared to baselines. Moreover, \ours outperforms all evaluated scrubbers on five of seven benchmarks, establishing a new state of the art in PII detection, while being up to 10× faster than other scrubbers that replace rather than redact. Our code and data are available at \url{https://sprintml.com/PII_RADAR}.

\end{abstract}

\section{Introduction}

Large language models (LLMs) rely on training runs with trillions of tokens to achieve state-of-the-art performance~\citep{gpt-sol,anthropic2026claude51,grattafiori2024llama}.
Commercial model providers~\citep{gpt-sol,anthropic2026claude51,gemini3pro2026} source part of this data from the web but also train on conversations users have with the models~\citep{openai_data_usage}, which contain medical records, contracts, r\'esum\'es, account numbers, and sensitive messages about individuals~\citep{grosse2026prevalence}.
In all cases, the data often contains Personally Identifiable Information (PII), \ie data that identifies individuals~\citep{huang2022large}. 
Since models can leak training data~\citep{carlini2021extracting, nasr2025scalable}, this poses severe privacy risks.

To mitigate these risks, providers can intervene on the model's outputs, its weights, or the training data itself.
Output filters~\citep{rebedea2023nemo,inan2023llama,wrualbel2026bielik} and refusal training~\citep{bai2022training,yuan2025refuse} act at the first two levels. 
However, carefully crafted prompts or jailbreaks can bypass both defenses~\citep{dan,andriushchenko2025does}, and even benign fine-tuning can undo the refusal training~\citep{qi2024fine}.
While formal frameworks like differential privacy~\citep{dwork2006differential} bound the leakage of individual training samples, they raise training cost and harm utility
~\citep{sinha2025vaultgemma,anil2022large}.

Practical real-world deployments rely on training data filtering, where documents are scanned for PII and either fully removed
~\citep{grattafiori2024llama}, or their PII 
are erased from the documents~\citep{soldaini2024dolma,starcoder} using tools called \textit{scrubbers}.
PII scrubbers~\citep{scrubadub,presidio,piiranha,openai2026privacyfilter,privasiscleaner,eternisai2025anonymizer} rely on two operations. The first is \emph{detection} of PII within a document, followed by \emph{replacement}, where most scrubbers \textit{mask} the detected PII with type-specific tags such as \texttt{[REDACTED\_EMAIL]} and a few systems \textit{rewrite} the PII with a synthetic value of the same type, synthesized automatically~\citep{openpipe2025pii} or generated by the model itself~\citep{privasiscleaner,eternisai2025anonymizer}. Scrubbers are evaluated and compared by their detection \textit{recall},~\ie how many PII they find, and their detection \textit{precision},~\ie how much they alter non-PII text. 

We first demonstrate that the detection-based metrics yield an incomplete picture, because they ignore missed PII's downstream privacy risks.
Missed PII turn out to become highly vulnerable. To show that, we check their leakage from an LLM trained on scrubbed data, against leakage from a control LLM, trained without scrubbing. We find a significant increase in leakage, with some PII types becoming up to $\mathbf{14}\times$ \textbf{more extractable}.
The effect is consistent across scrubbers. 
Even when we \textit{randomly mask PII} at the tested detection rates, the leakage of remaining PII increases similarly.

We further observe that replacing PII with type-dependent, repetitive masks, such as \texttt{[REDACTED\_EMAIL]}, causes the missed PII to become \textit{outliers}
in the remaining data. 
In general, prior work showed that outlier data points are more likely to be memorized during training
~\citep{feldman2020does,carlini2021extracting}. 
A natural remedy is to replace PII with realistic values like synthetic PII to address this issue,
\reb{which is a strategy called the \textit{hiding-in-plain-sight} (HIPS) principle~\citep{carrell2013hiding}.}
However, existing rewriting scrubbers only slightly lower the leakage compared to the masking alternatives, but do not mitigate it.
\reb{
We attribute this to low quality of their synthetic PII, which is repetitive, placeholder-like, or incorrect for the expected PII type. For example, in our runs on seven benchmarks (\Cref{appx:replacement-quality}),} Privasis-Cleaner 4B~\citep{privasiscleaner} writes \texttt{REDACTED} for $29\%$ of phone numbers \reb{it replaces}, Anonymizer-4B~\citep{eternisai2025anonymizer} \reb{replaces} $26.3\%$ of \reb{the} credit card numbers \reb{it rewrites with} \texttt{XXXX XXXX XXXX XXXX}, and OpenPipe~\citep{openpipe2025pii} 
uses ``example'' domain for over $90\%$
of \reb{replacement} emails and never returns a correct credit card number.

To close this gap, we propose \ours, which achieves high-quality PII replacement, and state-of-the-art PII detection, up to $10\times$ faster than other scrubbers. It provides the highest PII detection rate through per-token binary classification (PII vs. non-PII), supported by training on diverse data. \reb{This contrasts with other scrubbers that output PII types, which we find are inaccurate or too broad for 25--39\% of detected PII (\cref{tab:mask_acc}).}
For PII replacement, rather than generating new PII from scratch, \ours substitutes detected PII with values drawn from validated synthetic \textit{profiles}.
A profile is a set of PII of various types, where all PII within \reb{a} profile are consistent,~\eg email addresses match names, and all PII are verified for correctness.
To perform PII replacement, we draw a profile and pass it to \ours as a prefix for each document. \ours selects a value from it, and rewrites it to match the detected PII's format, \reb{without explicit type classification or format rules.}

\begin{wrapfigure}{r}{0.55\textwidth}
    \centering
    \vskip -15pt
    \includegraphics[width=\linewidth]{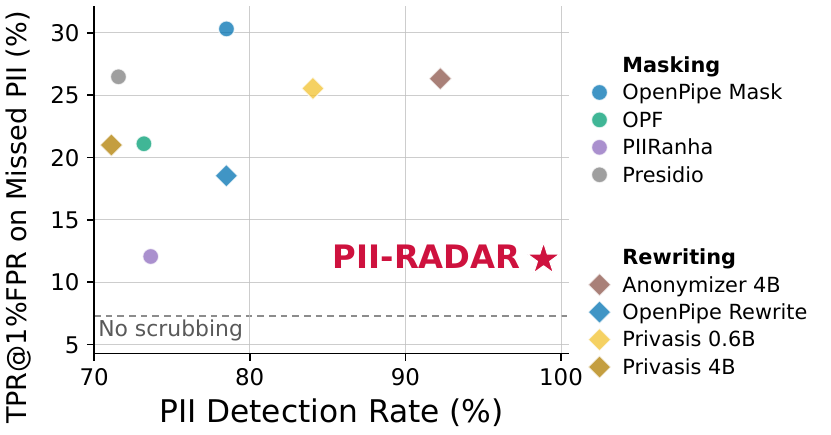}
    \vskip -10pt
    \caption{
    \textbf{\ours achieves highest detection rate and lowest leakage of missed PII.}
    }
    \vskip -10pt
    \label{fig:teaser}
\end{wrapfigure}

Our \ours produces realistic PII, $\mathbf{92.3\%}$ of which is well-formed and none is a placeholder. \ours's PII \reb{is} diverse, with the ten most frequent values accounting for only $0.07\%$ of the replacements. In contrast, only \reb{$38.2\%$} PII of Anonymizer 4B and at most $1.4\%$ of Privasis Cleaner's is correctly formatted and not a placeholder, with the latter scrubber producing the same ten PII $69.5$--$74.1\%$ of the time (\reb{see \cref{fig:pii_quality_diversity_main}, detailed \cref{appx:replacement-quality}}). 
Replacements from \ours~\reb{are similar to originals}, with unsupervised classification \reb{recovering} over $8\times$ fewer values than the closest competitor and $59$--$103\times$ fewer than the rest.
With these high-quality replacements, the privacy leakage of PII missed by \ours is \textbf{significantly reduced} compared to other methods. Specifically, compared to the non-scrubbed LLMs, the missed PII leak only $1.5\times$ more, increasing from $7.3\%$ \tpratone to $11.6\%$, while the best-performing baseline (Anonymizer 4B) increases leakage up to $27.1\%$ \tpratone, by a factor of \reb{$3.7$}, see~\cref{fig:teaser}.
Since \ours must detect PII well in o\reb{r}der to replace it, we also evaluate \ours on seven public PII detection benchmarks. On five of them, \ours achieves \textbf{the highest detection rate} and runs $3$--$10\times$ faster than other replacement-based scrubbers.

In summary, we make the following contributions:
\begin{itemize}[nosep]
   \item We show that scrubbing concentrates privacy risks on the PII it overlooks and deleting PII uniformly at random at a scrubber's detection rates reproduces the same leakage trend.
    \item We demonstrate that the current method\reb{s that replace PII exhibit high leakage of the PII they miss. Their replacements are repetitive, placeholder-like, invalid, or of a wrong type.}
    \item We propose \ours that rewrites each detected PII, \reb{conditioned on a profile. Its output PII matches the format and type of originals, without explicit type classification or format rules.}
    \item We show that \ours significantly reduces leakage, while achieving the highest recall on five of seven benchmarks and running $3$--$10\times$ faster than other replacement-based scrubbers.
\end{itemize}

\section{Background and Related Work}
\label{sec:background}

\paragraph{Large Language Models (LLMs)} power current chat-bots~\citep{openai2026gpt55,anthropic2026claude51} with which hundreds of millions of users interact every day~\citep{chatterji2025people}.
Oftentimes, the users paste information into chats that contain vulnerable data like PII~\citep{mireshghallah2024trust}, unaware that their chats may be later used to train new LLMs~\citep{openai_data_usage,zhang2024sa}. Since LLMs have been shown to memorize and leak their training data~\citep{carlini2021extracting,nasr2025scalable}, this poses significant privacy risks.

\paragraph{Privacy auditing} tools for LLMs include \textit{Membership Inference Attacks} (MIA)~\citep{shokri2017membership} and \textit{data extraction attacks}~\citep{carlini2021extracting,nasr2025scalable}. The goal of MIAs is to determine if a given sample was part of a model's training data.
MIAs use the LLM outputs to assess membership~\citep{shi2024detecting,zhang2025mink}, and further strengthen the confidence by training reference (also referred to as shadow) models~\citep{carlini2022membership,rmia}, to calibrate the attack. Data extraction focuses on recovering training sequences (like PII) from an LLM by generating continuations from known training prefixes~\citep{carlini2021extracting}. 
Since we evaluate privacy risks of PII, we use the PII-level threat model proposed by~\citet{lukas2023analyzing}, which adapted MIAs and extraction attacks to assess PII leakage. Since PII in a document is not the full training sample itself, but a part of it, we use InfoRMIA~\citep{informia}, which lets us measure the privacy leakage of individual sensitive components down to the token level. 
With a PII-level threat model and InfoRMIA, we explicitly center our analyses on PII leakage.
\citet{privacyripple} observed that adding PII to the training data may increase leakage of other PII. At the same time, they observed the \textit{onion effect}~\citep{onioneffect}, where removing PII from the data pool also increased leakage of some other PII. 
\citet{lukas2023analyzing} showed that scrubbing is imperfect and may not eliminate PII leakage from the \textit{data}. %
\citet{marek2026p4ms} further
observed that in multimodal models, scrubbing can increase the membership leakage of the PII it misses.
In this work, we go one step further and examine settings where PII are removed with scrubbers before training the LLM, 
reflecting common real-world deployment scenarios~\citep{olmo2025olmo,apertus,granite,starcoder,starcoder2}.

\paragraph{Scrubbers} are tools used to \textit{detect} and then \textit{remove/rewrite} PII from the data~\citep{scrub}, aiming to prevent leakage from LLMs by not training them on PII.
PII detection is treated as a span\reb{-}labeling task using methods such as regular expressions~\citep{soldaini2024dolma,apertus,fineweb}, Named-Entity Recognition (NER) models~\citep{presidio,piiranha}, or fine-tuned LLMs~\citep{openai2026privacyfilter,openpipe2025pii,privasiscleaner,eternisai2025anonymizer}. 
Next, we can either mask or rewrite the detected PII. 
\textit{Masking} replaces the identified PII based on its detected type with a tag,~\eg \texttt{[REDACTED\_EMAIL]}~\citep{presidio,piiranha,openai2026privacyfilter,starcoder,starcoder2,granite}.
\textit{Rewriting} replaces the detected PII with synthetic values~\citep{openpipe2025pii,privasiscleaner,eternisai2025anonymizer}, 
\reb{
following the HIPS principle~\citep{carrell2013hiding}, where missed PII are harder to spot among realistic surrogates. The original HIPS requires hand-crafted format rules per type. Our \ours outputs correctly formatted values without such rules.
Additionally, HIPS and its follow-up studies~\citep{carrell2019machine,carrell2020resilience} ask whether humans or machine learning models can distinguish real PII from surrogates in released text, whereas we focus on leakage of missed PII \textit{from LLMs trained on scrubbed data}.
InferDPT~\citep{inferdpt} also replaces text, but to protect sensitive data from an untrusted LLM provider.
It alters prompts before sending them by replacing every token with a random token of similar embedding under local differential privacy~\citep{kasiviswanathan2011can}.}

\section{Leakage of Missed PII}\label{sec:findings}

We examine how PII leakage from a trained model changes after scrubbing is applied to its training data, focusing on PII missed by the scrubbers. %
We find that \textit{masking} PII with scrubbers increases the leakage of missed PII \reb{from the trained model} and identify a positive correlation between \reb{PII} detection rates and leakage of the remaining PII.
We also show that current \textit{rewriting} scrubbers do not mitigate the problem because they 
produce low-quality, generic, or even malformed replacement PII. 

\subsection{Scrubbing Concentrates Risk On Missed PII}\label{sec:scrubbers_leakage}
We prepare a dataset of LLM-generated stories filled with five types of synthetic PII and run four masking and four rewriting scrubbers.
\reb{PII that remain unchanged in the stories are classified as missed, all other as detected. We report each scrubber's per-PII-type detection rate.} 
We fine-tune four OLMo2 1B~\citep{olmo2025olmo} target models on distinct random subsets of the data \reb{for one epoch} and run InfoRMIA~\citep{informia} on the PII-level, computing \tpratfive as the leakage metric. We \reb{extend training to 20 epochs, and} run the extraction attack by~\citet{carlini2021extracting}, inputting the training document up to the missed PII, and generate completion from the LLM using greedy decoding. A PII is counted as extracted if the completion matches it verbatim. We measure the \textit{extractability rate},~\ie count the number of extracted PII divided by the total number of PII missed by the scrubber before training. Our full experimental setup is described in~\cref{appx:sec3_full_setup}.

To isolate \reb{the} impact of scrubbing on the PII it missed, we compare the leakage between two models: $M_T$ (treatment), trained with scrubbed data, and $M_C$ (control) trained on the original, unscrubbed data. With $L(M)$ being a leakage metric, we compute \textit{Gain} as a ratio between $L(M_T)$ and $L(M_C)$ on the same set of missed PII for both models. 
\textit{MIA Leakage Gain} sets $L=\text{\tpratfive}$, and \textit{Extractability Gain} uses the extractability rate of missed PII as $L$.
Gain of $1.0$ means missed PII leaks similarly with or without scrubbing, and a gain above $1.0$ means that scrubbing increased the leakage. 

\begin{figure}[h]
    \centering
    \vskip 0pt
    \includegraphics[width=1\linewidth]{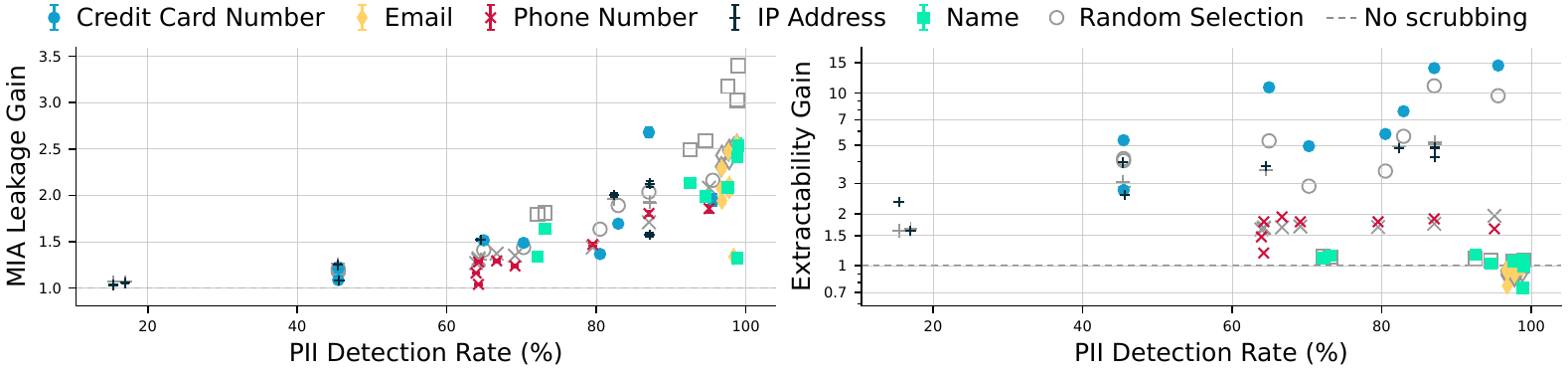}
    \vskip -8pt
    \caption{\textbf{MIA Leakage and Extractability Gains increase with the detection rate of scrubbers.}}
    \label{fig:scrubbers_mia_ext}
    \vskip -10pt
\end{figure}

We observe in~\cref{fig:scrubbers_mia_ext} that both the MIA risk (left) and extraction risk (right) of missed PII increase with the higher detection rate of the scrubbers, with many of the missed PII leaking over $1.5\times$ for MIA and over $3\times$ more for extraction after scrubbing. 
Interestingly, we observe that the extractability increases only for digit-based PII like credit card numbers, phone numbers, or IP addresses, while emails and names, which are more regular, are not affected. This is not the case for the MIA results. \reb{This shows} that privacy risks depend on the attack, and are not uniform across PII types.
We provide further details on the results in ~\Cref{appx:leakage_gain_breakdown}.

\subsection{Leakage Is Independent of Which PII Is Missed}
\label{sec:fnr_leakage}

We examine if the leakage can be attributed to the specific PII that are missed by scrubbers. Intuitively, the missed PII could evade detection by scrubbers due to their unique formatting or irregularity, which could be then also causing their increased leakage. To test this hypothesis, we prepare data with the same number of missed PII as in the tested scrubbers. In this controlled experiment, the missed PII are \textit{randomly} selected, so that they are not in any way distinct. 
If PII missed by scrubbers leak more because they are more distinct, they should leak more than the PII that we left in data at random.

We train new \reb{models} using the prepared data with randomly selected missed PII, and repeat MIA and extraction experiments from~\cref{sec:scrubbers_leakage}. In~\cref{fig:scrubbers_mia_ext}, we observe that the leakage gain for randomly selected missed PII (gray markers) is similar to the leakage gain of PII missed by scrubbers (color markers) for both MIA and extraction.
This indicates that the leakage gain is explained not by the ``distinctiveness'' of missed PII by a given scrubber, but solely by the number of missed PII.

\subsection{Current PII Rewriting is Insufficient}
\label{sec:rewriters_leakage}
Missed PII becomes rarer in the \reb{models'} training data, and hence is more memorized~\citep{feldman2020neural}, \reb{increasing} its leakage. Thus, rewriting should better mitigate the leakage of missed PII than masking. However, our results in~\cref {tab:rewrite_vs_masking_leak} show that rewriting with current tools can lower leakage, but is still insufficient and \reb{still} incurs high leakage. In the case of both Privasis models, we observe almost no change in the privacy leakage of missed PII after rewriting detected PII.

\begin{wraptable}{r}{0.38\textwidth}
\vskip -10pt
\centering
\small
\setlength{\tabcolsep}{2pt}
\caption{\textbf{Current rewriting insufficiently lowers missed PII leakage.} 
}
\vspace{-10pt}
\label{tab:rewrite_vs_masking_leak}
\resizebox{\linewidth}{!}{%
\begin{tabular}{lcccc}
\toprule
\multirow{2}{*}{Scrubber} & \multicolumn{2}{c}{MIA Leakage Gain} & \multicolumn{2}{c}{\reb{Extractability} Gain} \\
\cmidrule(lr){2-3}\cmidrule(lr){4-5}
 & Mask & Rewrite & Mask & Rewrite \\
\midrule
OpenPipe & $2.08$ & $1.51$\,\textcolor{green!50!black}{\rotatebox[origin=c]{25}{$\downarrow$}} & $1.41$ & $1.05$\,\textcolor{green!50!black}{\rotatebox[origin=c]{25}{$\downarrow$}} \\
Anonymizer 4B & $2.43$ & $2.23$\,\textcolor{green!50!black}{\rotatebox[origin=c]{25}{$\downarrow$}} & $1.66$ & $1.48$\,\textcolor{green!50!black}{\rotatebox[origin=c]{25}{$\downarrow$}} \\
Privasis Cl. 0.6B & $2.02$ & $2.03$\,\textcolor{gray}{$\rightarrow$} & $1.50$ & $1.55$\,\textcolor{gray}{$\rightarrow$} \\
Privasis Cl. 4B & $1.90$ & $1.85$\,\textcolor{gray}{$\rightarrow$} & $1.30$ & $1.33$\,\textcolor{gray}{$\rightarrow$} \\
\bottomrule
\end{tabular}}
\vskip -10pt
\end{wraptable}

Overall, we find that the replacement PII from all rewriting scrubbers fall short of matching the quality of real PII. In practice, most replacements are placeholder-like, generic, or the wrong type, as we show in~\cref{sec:results_replacement_quality}. As a result, the missed real PII \textit{remain} outliers and still leak more.
\reb{Thus, protecting missed PII requires type- and format-matched replacements. Current tools do not provide that, as scrubbers
mistype 25--39\% of detected PII (\cref{tab:mask_acc}), while HIPS~\citep{carrell2013hiding} uses hand-crafted rules requiring correct PII types. We now present a method that overcomes these problems.} 
\todo{this next paragraph sounds unpleasnatly LLM generated, and I do not see how it relates to what has been said before. Can you make a smoother transition here? AK: hwo does it read now?}

\section{Our \ours Scrubber}
\label{sec:method}

To address the shortcomings of existing PII scrubbers, we introduce \ours, which is an LLM-based scrubber trained to identify and \reb{\textit{replace}} PII with high-quality synthetic counterparts. 
\reb{\ours does not explicitly classify PII types, use format rules, or generate replacements from scratch. Instead, it selects a value of the correct type from a profile, and rewrites it to match the format of the original PII.}
It treats scrubbing as a \textit{sequence editing task}, copying non-PII tokens and replacing original PII in a single forward pass. 
\reb{First, we prepend a synthetic user profile (containing valid PII) to the input document, then \ours detects PII in the document at the token level using a \textit{copy gate}. The PII tokens are grouped into spans, which are then replaced with values from the profile.} The final output is a scrubbed document.
\reb{\Cref{fig:regen} presents an overview of our method.}

\subsection{\reb{Architecture \& Detection}}

We initialize the LLM in \ours from Qwen3-0.6B-Base~\citep{yang2025qwen3} and enable bidirectional attention, following approaches for sequence editing~\citep{seq2edit,seq_edit_ctc} and OPF~\citep{openai2026privacyfilter}. Bidirectional attention lets \ours use the full-document context to better determine which tokens need replacing, and what type of PII in what format should be inserted instead. \reb{We insert a profile and document into the LLM, get hidden representations for each token of the document, and use them for PII detection and replacement.}

\reb{PII detection is handled by a copy gate, which is a linear binary classifier trained to decide which tokens are non-PII (to be copied), and which ones should be replaced. Per-token representations are passed through the copy gate, which outputs the probability $p_\text{copy}$ that a token should be copied. Training labels $y$ are 0 for replace and 1 for copy, for PII and non-PII tokens, respectively, with training loss being weighted binary cross-entropy $\mathcal L_\text{Copy}(p_\text{copy},y)=-\lambda_0(1-y)\log(1-p_\text{copy})-\lambda_1y\log p_\text{copy}$. We set $\lambda_0=20$ and $\lambda_1=1$,\todo{this does not belong here. This is not part of the method but an implementation choice. Just talk about lambda1 and 2, and say that you weight one higher than the other because ... And then, in the experimental section, there needs to be an ablation on different values for it. AK: this directly addresses the complaint by R3 that our method is fragmented and details are spread all over the paper.} to account for the class imbalance between PII and non-PII tokens in the data. During inference, if $p\ge\tau$, the token is classified as non-PII and copied over, with $\tau=0.95$\todo{this does not belong here. This is not part of the method but an implementation choice. Just talk about the parameter without a value, and then point to the ablations. AK: again, this is to make R3 happy (which gave us a 3). I am strongly in favor of keeping it.} (design choice, ablated in~\cref{appx:threshold-ablation}).}

\reb{Consecutive detected PII tokens are merged into independent spans,~\ie sequences of consecutive tokens, and their representations are passed to the replacement module. The module first expands the span to accommodate for longer replacements, and then outputs a new replacement PII.
\todo{what does this mean? reads very high-level, the word span is not clear. Does it mean that you make one sequence out of them? AK: we use the word span \textit{everywhere} later in the paper. Span is a sequence of consecutive tokens.}
}

\subsection{Replacing PII \reb{Using Profiles}}
\label{sec:method_edit}

\begin{figure}[h]
    \centering
    \includegraphics[width=.9\linewidth]{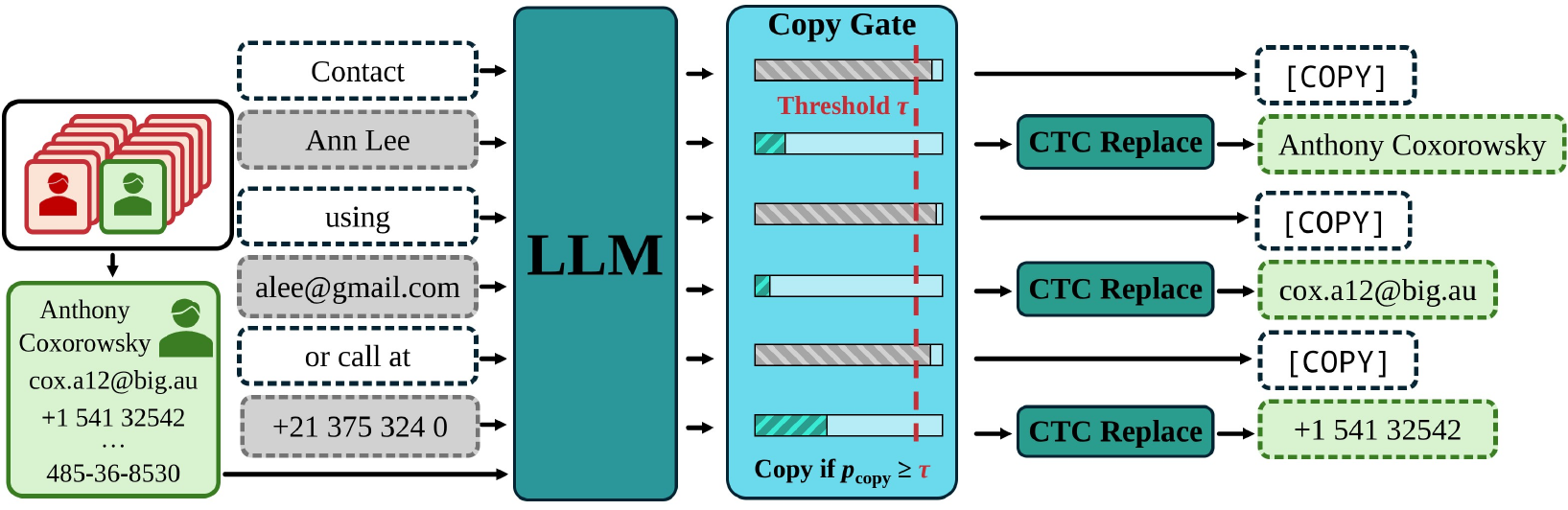}
    \caption{\reb{\textbf{Overview of our \ours.}} A synthetic user profile is concatenated with the input document, and jointly encoded by an LLM in a single forward pass. \reb{The copy gate predicts whether each token is non-PII and should be copied (bars depict token-level predictions), with tokens below the threshold $\tau$ classified as PII.} Detected PII is replaced with matching synthetic PII from the profile, while non-PII tokens are copied unchanged.
    }
    \label{fig:regen}
    \vskip -15pt
\end{figure}

\reb{For each document, we condition \ours on a synthetic profile,~\ie a set of PII (see~\Cref{fig:regen} for an example), which we ensure is internally \textit{consistent}, and contains \textit{valid} values.
\ours is trained to select a value of the correct \textit{type} from the profile and align its \textit{format} to match the original PII, without PII type or format classifiers. This avoids errors common in type-aware scrubbers, which assign incorrect types to 25--39\% of the spans they detect (\cref{tab:mask_acc}). 
For example, given a profile containing (among other PII) the address ``736 Granville St \#1200, Vancouver, BC V6Z 1C3, Canada`` and input document ``I live in San Francisco, USA'', \ours is expected to output ``I live in Vancouver, Canada''. Conditioning on a profile is \textit{essential} for high-quality PII replacements. Without it only 47\% of \ours's replacements are valid, and 36\% belong to its ten most frequent values; with a profile, these metrics improve to 90\% and 0.062\%, respectively (\Cref{fig:profile_ablation_shape}).}

\reb{To understand the replacement procedure, first consider the case where the original and replacement PII have identical token lengths. There, tokens of ``San Francisco, USA'' are grouped into a span,\todo{if you agree to replace the word span above, then do so consistently through the entire text. AK: if it's defined above, is it fine to keep? It's shorter, and I strongly prefer keeping it as is, everywhere.} whose representations are passed through the LLM's unembedding layer to produce per-token logits, which are greedily decoded into the replacement PII. 
}
However, we want \ours to produce replacements \reb{whose} length \reb{is} independent of the original PII. \reb{To enable that, we use CTC decoding~\citep{ctc}.} CTC treats the \reb{greedy-decoded} span as an \textit{intermediate} sequence and further decodes it into the final output. It allows some of the intermediate tokens to be \texttt{[blank]}, which are dropped from the output, while repeated consecutive tokens are merged,~\eg a four-token intermediate sequence $(a, a, \texttt{[blank]}, b)$ becomes a two-token output $(a, b)$. 

Since CTC decoding merges and drops tokens, the replacements cannot be longer than the original. \ours should be able to produce replacements longer than the originals, which we enable by lengthening the PII spans. Specifically, after the copy gate detects a PII span, we expand its representation with a \textit{frame expansion} matrix, so the new representation is $10\times$ longer. Only then we compute the span's logits and decode with CTC, enabling \ours to replace any detected PII with a synthetic PII which is at most ten times longer \reb{(design choice, ablated in~\cref{appx:ctc_expansion_ablation}). The full replacement procedure then becomes: group the detected PII tokens into a span$\rightarrow$expand its representation ten-fold$\rightarrow$pass it to the unembedding layer to obtain logits$\rightarrow$greedy-decode them into an intermediate sequence$\rightarrow$CTC-decode it into the final replacement PII.}

\reb{During training, we pair original PII with ground-truth replacement PII. We expand the representation of the original PII span, and compute its logits, which should CTC-decode into the ground-truth PII. Since distinct intermediate sequences can be CTC-decoded into the same replacement PII,~\eg $(a, b)$ also decodes into $(a, b)$, training maximizes probability for all intermediate sequences which decode into ground-truth PII. Specifically,} let $x$ denote \reb{the} original PII span consisting of $m$ tokens, $y$ the replacement PII consisting of $n$ tokens, $V$ be the token vocabulary, and $D:V^*\to V^*$ be the CTC decoding function, which merges repeated tokens and drops \texttt{[blank]} tokens. Let then $\Gamma=\{\hat y\in V^{10m}|D(\hat y)=y\}$ denote a set of all intermediate sequences $\hat{y}$ \reb{(of length $10m$ due to the $10\times$ frame expansion)} that CTC-decode into $y$. CTC computes \reb{the} likelihood of $y$ based on logits as $p(y|x)=\sum_{\hat y\in\Gamma}p(\hat y|x)$, where $p(\hat y|x)=\prod_{i=1}^{10m}p(\hat y_i|x)$ is the sequence-level likelihood of the intermediate sequence $\hat y$, based on per-token logits returned by the LLM backbone. \reb{Replacement} training loss is then the negative log-likelihood $\mathcal{L}_\text{CTC}=-\log p(y|x)$, computed for all PII spans in the document separately. We do not include the extra \texttt{[blank]} token in the vocabulary, and use the \texttt{[PAD]} token instead, so that we do not need to extend and train the LLM's unembedding matrix.

\subsection{\reb{Training \& Inference}}\label{sec:method_training_inference}

\reb{We train \ours on data created from a set of \textit{templates},~\ie texts with fields to be filled with PII,~\eg ``I live in \texttt{<ADDRESS>}''. For each template, we sample two profiles: source and target. The source profile provides input PII that fills these fields, creating the document,~\eg ``I live in San Francisco, USA'', while the target profile is placed before the document and provides ground truth for replacement.} Input and target PII follow identical \textit{format}, which we select before filling the template with PII. For example, for the \texttt{<ADDRESS>} we can sample \texttt{<CITY>, <COUNTRY>} or \texttt{<CITY>, <STREET>}, producing ``I live in San Francisco, USA'' or ``I live in San Francisco, 747 Howard St''. \reb{With this, \ours is trained to not only match the \textit{type} of the PII it replaces, but also its \textit{format}, which can vary in real-world deployments. We provide examples of these capabilities in~\Cref{appx:eval_edit_regen}}

\reb{The template and the source profile's PII define which tokens of the input receive the copy and replace labels to train the copy gate, while the target profile provides ground truth for replacement. Importantly, during training \ours uses the original PII spans for replacement, \textit{regardless} of the copy gate's prediction. We do that to decouple span selection from the copy gate during training. The training objective is a sum of the copy gate and CTC loss $\mathcal L_\oursmath=\mathcal L_\text{Copy}+\mathcal L_\text{CTC}$, with $\mathcal L_\text{Copy}$ averaged over all tokens in the document, and $\mathcal L_\text{CTC}$ over all PII spans in the document.}
Training data consists of $2.5$M documents, with multilingual templates sourced from OpenPII-1.5M~\citep{ai4privacy_openpii_1_5m_2026} and Privasis-Zero~\citep{kim2026privasis}, see~\cref{appx:training_data} for details. We build a database of $10.7$M synthetic profiles and validate that all PII are consistent and well-formed in~\cref{appx:corpus}. We train \ours for a single epoch using LoRA~\citep{lora} with rank $r=64$, and add the copy gate and frame expansion matrix to the set of trainable parameters. 
The  training and data mixture details can be found in~\cref{appx:regen_training_full}.

\reb{During inference, we sample a profile, concatenate it with the document, and encode the sequence with the LLM backbone. The tokens classified as non-PII are copied directly. The tokens classified as PII are grouped into spans. For each span, we apply frame expansion, from which the unembedding layer produces logits. The logits are greedily decoded into an intermediate sequence and then decoded with CTC into new replacement value, which replaces the detected span in the output text.}

\section{Empirical Evaluation}\label{sec:empirical_eval}

\ours significantly decreases the leakage of missed PII, achieves state-of-the-art recall of PII detection across five out of seven benchmarks, generates valid and diverse PII without collapsing to generic placeholders, and is $3$--$10\times$ faster than the alternative LLM-based approaches.
Specifically, we compare \ours's detection rate against seven other scrubbers across seven benchmarks. 
We show that at a comparable PII detection rate, other rewriting scrubbers expose missed PII to \textbf{up to $\mathbf{3}\times$} higher leakage than \ours.
The replacement PII that our \ours inserts in place of the original PII in the document are of high-quality and matching format, surpassing alternative rewriting scrubbers by a wide margin. 
Effectively, \ours achieves significantly higher overall PII protection than all tested baselines. 

\subsection{Experimental Setup}

\paragraph{Data.}
We use seven public benchmarks that vary by source, document type, length, and language. Nemotron-PII~\citep{nemotron-pii} is a large synthetic corpus of unstructured and structured documents, such as forms. We use Privasis-Zero~\citep{kim2026privasis} \texttt{hard} and \texttt{vanilla} benchmarks of long LLM-generated records. SPY~\citep{savkin-etal-2025-spy} provides \textit{legal} and \textit{medical} sets of documents, filled with synthetic PII. PII-Masking-300k~\citep{ai4privacy_openpii_300k} and REDACT~\citep{vats2026redactsystematicallycontrolledmultilingual} cover multilingual documents. Since the benchmarks differ in the PII types and labels they present, we map their PII labels onto a single taxonomy, covering 18 PII types, detailed in~\Cref{appx:taxonomy}. 

\paragraph{Baselines.} We evaluate \ours against seven PII scrubbers: Presidio~\citep{presidio}, Piiranha~\citep{piiranha}, OpenAI's Privacy Filter (OPF)~\citep{openai2026privacyfilter}, OpenPipe~\citep{openpipe2025pii}, Privasis Cleaner 0.6B and 4B~\citep{privasiscleaner}, and Anonymizer 4B~\citep{eternisai2025anonymizer}. 
Presidio and Piiranha use text encoders for PII detection and mask the PII, while OPF, OpenPipe, Privasis Cleaner, and Anonymizer use LLM-based PII detection methods. OPF masks PII, 
OpenPipe re-generates the full input autoregressively in two modes: masking, and replacement using Faker~\citep{faker}. Privasis Cleaner models
also re-generate the input, while the PII are  
paraphrased (either by replacing, redacting, or removing), and 
Anonymizer returns tool-call-like outputs with identified PII and the proposed replacement values.

\paragraph{Metrics.} 
Each token in a benchmark document is annotated as PII or non-PII, with PII tokens grouped in \textit{gold span\reb{s}},~\ie sequences of tokens containing one PII instance. 
We evaluate PII detection at two levels of granularity: span- and token-level. 
At the span level, a True Positive (TP) is a gold span \reb{whose} all tokens are classified as PII, a False Negative (FN) is a gold span for which at least one token is misclassified as non-PII, and a False Positive (FP) is a span of tokens predicted as PII outside every gold span.
At the token level, TP is a correctly classified gold span token, FP is a non-PII token classified as PII, and FN is a PII token classified as non-PII.
As a result, if a PII is only partially masked, it gets both TP and FN. We compute token-level metrics with Unicode word segments, which also split scripts written without spaces.
\textbf{Recall} is then $\frac{TP}{TP+FN}$, \textbf{precision} $\frac{TP}{TP+FP}$, and \textbf{F1} is $2\times\frac{\text{precision}\times\text{recall}}{\text{precision}+\text{recall}}$. 

\paragraph{\reb{Runtime.}} 
\reb{Besides PII detection, we measure the speed of scrubbers, in 1000 characters each scrubber can process in a second (\textbf{kchars/s}). We time them over all seven benchmarks, including time spent on tokenization, prompt building, profile sampling (for \ours), inference, decoding and text reassembly, but excluding time spent loading scrubbers from disk. For each scrubber, we spawn a single process on a NVIDIA A40 GPU, with 8 CPU cores, and saturate the GPU by processing documents in batches. 
Notably, the official release of Anonymizer 4B and OpenPipe does not use vLLM, leaving them $25$--$45\times$ slower. For a fair comparison, we run these with vLLM, mimicking what a practitioner would do. Presidio runs only on CPU.}

\subsection{\ours is Fast and Achieves High Detection Rate}\label{sec:results_detection}

\begin{table}[h]
\centering
\caption{\textbf{Recall} at a span and token level (higher is better). Each system is scored only on the PII kinds it claims to support. \emph{Average} pools counts over benchmarks. Best in \textbf{bold}; runner-up \underline{underlined}.
}
\vspace{-1em}
\label{tab:benchmark-masking-own-evidence-0.95-recall}
\small
\setlength{\tabcolsep}{2pt}
\resizebox{\textwidth}{!}{%
\begin{tabular}{lcccccccccccccccc}
\toprule
 \textbf{Dataset} $\rightarrow$& \multicolumn{2}{c}{\textbf{Nemotron}} & \multicolumn{2}{c}{\textbf{300k}} & \multicolumn{2}{c}{\textbf{Privasis hard}} & \multicolumn{2}{c}{\textbf{Privasis vanilla}} & \multicolumn{2}{c}{\textbf{REDACT}} & \multicolumn{2}{c}{\textbf{SPY legal}} & \multicolumn{2}{c}{\textbf{SPY medical}} & \multicolumn{2}{c}{\textbf{Average}} \\
\cmidrule(lr){1-1}\cmidrule(lr){2-3}\cmidrule(lr){4-5}\cmidrule(lr){6-7}\cmidrule(lr){8-9}\cmidrule(lr){10-11}\cmidrule(lr){12-13}\cmidrule(lr){14-15}\cmidrule(lr){16-17}
\textbf{Scrubber $\downarrow$} & \textbf{Span} & \textbf{Token} & \textbf{Span} & \textbf{Token} & \textbf{Span} & \textbf{Token} & \textbf{Span} & \textbf{Token} & \textbf{Span} & \textbf{Token} & \textbf{Span} & \textbf{Token} & \textbf{Span} & \textbf{Token} & \textbf{Span} & \textbf{Token} \\
\midrule
Anonymizer 4B & \underline{0.930} & \underline{0.945} & 0.918 & 0.920 & 0.529 & 0.594 & 0.609 & \textbf{0.689} & 0.730 & 0.758 & \underline{0.962} & \underline{0.965} & 0.940 & \underline{0.946} & \underline{0.884} & \underline{0.888} \\
OpenPipe & 0.789 & 0.769 & 0.946 & \underline{0.961} & 0.314 & 0.253 & 0.379 & 0.311 & 0.237 & 0.200 & 0.840 & 0.899 & 0.844 & 0.908 & 0.709 & 0.652 \\
Piiranha & 0.749 & 0.797 & 0.831 & 0.844 & 0.600 & \textbf{0.635} & 0.597 & \underline{0.635} & 0.420 & 0.567 & 0.518 & 0.642 & 0.489 & 0.623 & 0.707 & 0.751 \\
Presidio & 0.769 & 0.731 & 0.359 & 0.408 & 0.558 & 0.552 & 0.569 & 0.569 & 0.444 & 0.404 & 0.611 & 0.559 & 0.586 & 0.536 & 0.612 & 0.581 \\
OPF & 0.828 & 0.834 & \textbf{0.975} & \textbf{0.981} & \underline{0.668} & 0.615 & \textbf{0.665} & 0.598 & \underline{0.765} & \underline{0.815} & 0.954 & 0.943 & \underline{0.947} & 0.936 & 0.858 & 0.871 \\
Privasis Cl. 4B & 0.803 & 0.808 & 0.613 & 0.596 & 0.587 & 0.525 & 0.593 & 0.528 & 0.492 & 0.513 & 0.868 & 0.850 & 0.863 & 0.841 & 0.685 & 0.674 \\
Privasis Cl. 0.6B & 0.862 & 0.853 & 0.687 & 0.689 & 0.564 & 0.536 & 0.561 & 0.545 & 0.532 & 0.539 & 0.881 & 0.884 & 0.850 & 0.861 & 0.744 & 0.726 \\
\reb{\ours} & \textbf{0.978} & \textbf{0.979} & \underline{0.947} & 0.926 & \textbf{0.696} & \underline{0.619} & \underline{0.660} & 0.587 & \textbf{0.829} & \textbf{0.828} & \textbf{0.980} & \textbf{0.991} & \textbf{0.976} & \textbf{0.989} & \textbf{0.936} & \textbf{0.923} \\
\bottomrule
\end{tabular}}
\vspace{-1em}
\end{table}

We show per-benchmark results in~\cref{tab:benchmark-masking-own-evidence-0.95-recall}, comparing masking and rewriting scrubbers' recall across benchmarks. We report precision and F1 in~\Cref{appx:benchmark}, in ~\Cref{tab:benchmark-masking-own-evidence-0.95-precision} and~\Cref{tab:benchmark-masking-own-evidence-0.95-f1} respectively. 
\ours has the highest span-level recall on five of seven benchmarks and the highest overall recall, when pooled across benchmarks ($0.936$ at the span level, $0.923$ at the token level).
OPF leads on \texttt{pii-masking-300k} ($0.975$ against $0.947$) and on Privasis vanilla ($0.665$ against $0.660$). 

\newsavebox{\pairfig}
\newsavebox{\pairtab}
\newlength{\pairH}
\newlength{\pairW}
\newlength{\pairgap}

\begin{figure}[b]
\centering
\setlength{\pairW}{\textwidth}
\setlength{\pairgap}{1em}

\sbox{\pairfig}{\includegraphics[height=100pt]{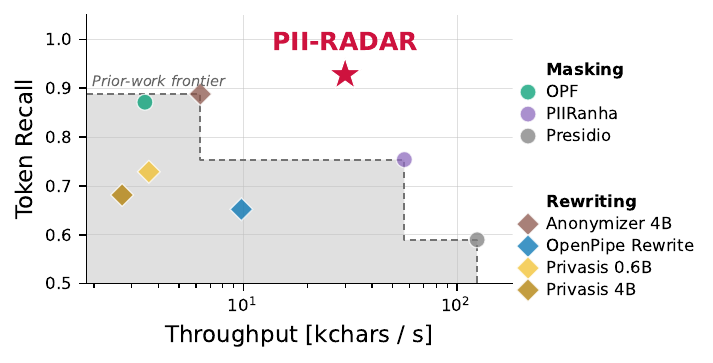}}%
\sbox{\pairtab}{\resizebox{!}{100pt}{\raisebox{\depth}{%
  \scriptsize\setlength{\tabcolsep}{2pt}%
  \reb{\begin{tabular}{@{} c l r r @{}}
  \toprule
  \textbf{Mode} & \textbf{Scrubber} & \textbf{kchars/s} & \textbf{$\times$ \ours} \\
  \midrule
  \multirow{4}{*}{Maskers}   & Presidio          & 124.31 &  0.227 \\
                             & Piiranha          &  56.72 &  0.498 \\
                             & OPF               &   3.46 &  8.168 \\
                             & OpenPipe          &   9.79 &  2.886 \\
  \midrule
  \multirow{5}{*}{Rewriters} & Privasis Cl. 0.6B &   3.61 &  7.822 \\
                             & Privasis Cl. 4B   &   2.70 & 10.445 \\
                             & OpenPipe Rewrite  &   9.79 &  2.886 \\
                             & Anonymizer 4B     &   6.28 &  4.497 \\
                             & \ours             &  \textbf{28.25} &  1.000 \\
  \bottomrule
  \end{tabular}}}}}%

\setlength{\pairH}{\dimexpr 100pt*\dimexpr\pairW-\pairgap\relax
                   /\dimexpr\wd\pairfig+\wd\pairtab\relax\relax}%
\sbox{\pairfig}{\resizebox{!}{\pairH}{\usebox{\pairfig}}}%
\sbox{\pairtab}{\resizebox{!}{\pairH}{\usebox{\pairtab}}}%

\begin{minipage}[t]{\wd\pairfig}
  \vspace{-15pt}
  \usebox{\pairfig}
  \vspace{-15pt}
  \caption{\textbf{\ours is on the Pareto frontier for PII Detection and Speed.}}
  \label{fig:pareto_speed_main}
\end{minipage}%
\hspace{\pairgap}%
\begin{minipage}[t]{\wd\pairtab}
  \vspace{-10pt}
  \captionof{table}{\reb{\textbf{\ours is the fastest rewriter.}}}
\usebox{\pairtab}
  \label{tab:cost-comparison-main}
\end{minipage}
\end{figure}

\ours performs so well on detection because its training objective is significantly simpler than that of other baselines. \ours predicts PII or non-PII for each token, while other methods try to classify PII into multiple types while detecting exact boundaries of PII spans (Presidio, PIIranha, OPF), are trained to re-generate \textit{the full input document} with PII removed (OpenPipe, Privasis), or emit valid tool call JSON strings (Anonymizer). Similarly, \ours \textit{replaces} PII, which is simpler than \textit{generating} valid PII, which other LLM-based methods attempt to do. 
Effectively, \ours uses the available capacity of its LLM much better, improving detection. It also lets us use a smaller LLM than the baselines (except Privasis 0.6B). As a result, \ours offers the best speed for its PII detection rate (see~\Cref{fig:pareto_speed_main}), while faster methods are masking-only and achieve much lower PII token recall. \reb{Results in~\cref{tab:cost-comparison-main} show that \ours is a $2.9-10.4\times$ faster rewriting scrubber than existing alternatives. We provide extended results in~\cref{appx:cost}.}

\subsection{PII Replacements}
\label{sec:results_replacement_quality}

\begin{figure}[h]
\centering
\vskip -10pt
\setlength{\pairW}{\textwidth}%
\setlength{\pairgap}{1em}%
\sbox{\pairfig}{\includegraphics[height=100pt]{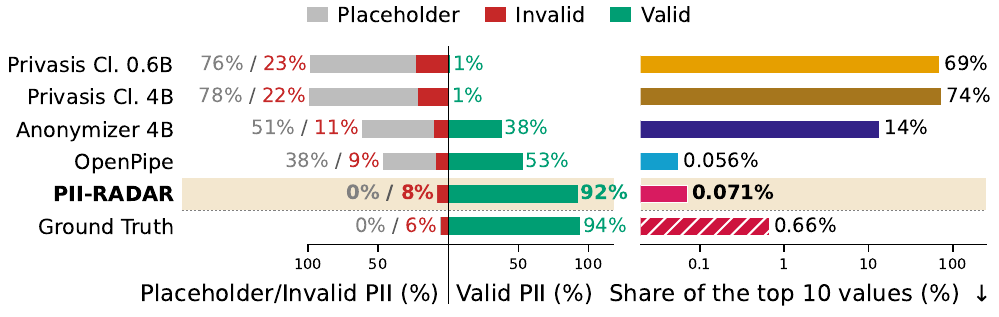}}%
\sbox{\pairtab}{\resizebox{!}{100pt}{\raisebox{\depth}{%
  \scriptsize\setlength{\tabcolsep}{1pt}%
  \reb{\begin{tabular}{lrrrr}
  \toprule
  \textbf{Benchmark} & \textbf{Presidio} & \textbf{Piiranha} & \textbf{OPF} & \textbf{OpenPipe} \\
  \midrule
  Nemotron         & 76.8 & 76.0 & 80.5 & 71.2 \\
  300k             & 65.7 & 61.0 & 38.6 & 38.4 \\
  REDACT           & 77.4 & 68.3 & 78.0 & 88.9 \\
  SPY legal        & 75.8 & 62.1 & 75.9 & 67.5 \\
  SPY medical      & 73.6 & 58.6 & 74.7 & 66.7 \\
  Privasis vanilla & 73.4 & 64.7 & 72.5 & 72.7 \\
  Privasis hard    & 74.0 & 68.0 & 72.1 & 80.0 \\
  \midrule
  Total            & 75.1 & 70.2 & 67.6 & 61.3 \\
  \bottomrule
  \end{tabular}}}}}%
\setlength{\pairH}{\dimexpr 100pt*\dimexpr\pairW-\pairgap\relax
                   /\dimexpr\wd\pairfig+\wd\pairtab\relax\relax}%
\sbox{\pairfig}{\resizebox{!}{\pairH}{\usebox{\pairfig}}}%
\sbox{\pairtab}{\resizebox{!}{\pairH}{\usebox{\pairtab}}}%

\begin{minipage}[t]{\wd\pairfig}
  \vspace{0pt}
  \usebox{\pairfig}
  \vspace{-15pt}
  \caption{\textbf{\ours Inserts Valid (left) and Diverse (right) Replacement PII, and does not Output Placeholders.}}
  \label{fig:pii_quality_diversity_main}
\end{minipage}%
\hspace{\pairgap}%
\begin{minipage}[t]{\wd\pairtab}
  \captionof{table}{\reb{Accuracy of PII type classification for different maskers.}}
  \vspace{-10pt}
  \usebox{\pairtab}
  \label{tab:mask_acc}
\end{minipage}
\vspace{-10pt}
\end{figure}

We assess the quality of replacement PII generated by rewriting scrubbers and the PII returned by \ours. 
We collect \reb{the replacements} when running the detection benchmarks, using new PII produced for correctly detected PII. 
\reb{We evaluate their validity, diversity, and for \ours we check if the replacements are correct values from the input profile, rewritten to match the format of PII in the document.}
We start \reb{with} \textit{validity}, checking if the replacements follow formatting rules specific to the type of PII they substitute. For example, a phone number should have from 8 to 15 digits, and a birth date should be a real calendar day. We also separately check if the replacement is a \emph{placeholder},~\eg \texttt{[MASKED]}, \texttt{XXXX XXXX XXXX}, or \texttt{@example.com} (rules in \cref{appx:structural-validation}.
In~\cref{fig:pii_quality_diversity_main} (left), we find that current rewriting scrubbers do not pass these simple checks: $38$--$78\%$ of their values are placeholders, and another $9$--$23\%$ of the replaced spans are format-invalid. \ours writes no placeholders and produces valid replacements $\mathbf{92.3\%}$ of the time, close to the $94\%$ validity rate of the ground-truth values (which are not always correct, see~\reb{\cref{fig:valid_per_pi}}).

We then test the \textit{diversity} of the replacement PII, reporting the share of all replacements that each distinct value takes, sorted by frequency rank. In~\cref{fig:pii_quality_diversity_main} (right), we show that \ours produces PII at least as diverse as that present in the input documents for the seven benchmarks. Specifically, the top-10 replacements returned by \ours cover only $0.07\%$ of all returned values ($0.66\%$ for the ground truth), while Anonymizer 4B returns the same 10 values $13.5\%$ of the time and Privasis Cleaner $69.5\%$ (0.6B) and $74.1\%$ (4B) of the time.
Only OpenPipe produces slightly more diverse PII ($0.06\%$ on its top 10), which is sampled from Faker, almost at random. We also note that its PII is often placeholder-like and does not match the expected formatting, as seen in~\cref{fig:pii_quality_diversity_main} (left). 

\reb{Finally, we show that \ours selects a value from the profile and rewrites it when needed, so that each replacement matches the original span in format and language (\cref{fig:regen_conditioning}). For example, $80.9\%$ Date of Birth replacements are rewritten from simple formats like \texttt{MM/DD/YYYY} into another valid format, including local conventions. It converted ``03/22/1979'' to ``22. března 1979'' in a Czech document or ``21/10/1961'' to ``21st October 1961'' when replacing ``8th September 1946'' (see~\cref{tab:regen-reformatted-examples} for more examples). \ours achieves that without a type label, so it does not inherit errors of type-aware scrubbers, which assign a wrong or too broad type to 25--39\% of the PII they detect (\cref{tab:mask_acc}). While LLM-based rewriters also skip the type, they generate placeholder or repeated PII (\cref{fig:pii_quality_diversity_main,tab:top-surrogates}). We find that our profile conditioning (\cref{sec:method_edit}) is crucial, as without it \ours needs to generate PII from scratch like the LLM-based scrubbers, producing only 47\% valid replacements, top-10 of the most common occupying 36\% of all outputs (see~\Cref{fig:profile_ablation_shape}).
}

\subsection{Preventing Leakage of Missed PII}\label{sec:results_leakage_regen}

We wrap up by confirming that \ours achieves what we sought from the beginning. In~\cref{sec:findings}, we show that scrubbers do not detect all PII in the data, and that the PII they miss becomes significantly more prone to privacy risks than in the counterfactual reality with no scrubbing. We also show that the detection rate drives the increase in leakage, which raises a question: if \ours detects PII so well, wouldn't it increase the leakage of PII it missed even more than other scrubbers? We test this by repeating MIA and extraction experiments from~\cref{sec:scrubbers_leakage} on the same dataset, passing it through \ours and replacing detected PII as in the other evaluations in that section. 

\begin{figure}[h]
    \vskip -10pt
    \centering
    \includegraphics[width=1\linewidth]{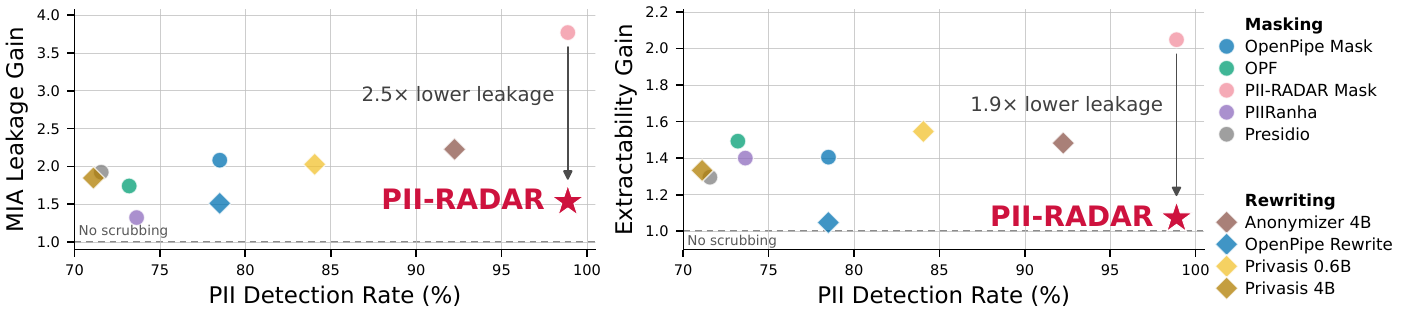}
    \vskip -10pt
    \caption{\textbf{\ours prevents leakage of PII it misses by its high-quality replacement PII.}}
    \label{fig:leakage_from_radar}
    \vskip -5pt
\end{figure}

Our results in~\cref{fig:leakage_from_radar} show that for MIA and data extraction, we successfully mitigate the increase in leakage for the missed PII. 
\reb{We vary replacements inserted into spans detected by \ours. Masks cause the highest MIA Leakage Gain of $3.77$, while an oracle replacements (values from profile match type and format of original PII perfectly) have Gain of $1.55$, which is close to $1.53$ Gain achieved by \ours, without oracle information. See~\cref{appx:profiles_ablation} for details.
}
Contrary to other rewriting scrubbers, which produce PII that behave like masks (see~\cref{tab:rewrite_vs_masking_leak}), \ours's PII lower the leakage of missed PII \reb{by} $\mathbf{2.5}\times$ for MIA and $\mathbf{1.9}\times$ for extraction, at the same detection rates. 
Crucially, scrubbing with \ours has almost \textit{no effect} on the extractability of the missed PII, which highlights that high-quality replacement PII \reb{from} \ours protects the privacy of any real PII remaining in the data.

\begin{wraptable}{r}{0.4\textwidth}
\centering
\vspace{-1em}
\caption{\textbf{\ours's PII are Similar to Real.} 
Among \textit{Extracted} PII, only some of them are \emph{Real}. At FPR=10\%, only some of them are \textit{Identified} correctly as real.
}
\label{tab:extraction-counts}
\small
\setlength{\tabcolsep}{1pt}
\vspace{-0.5em}
\resizebox{\linewidth}{!}{
\begin{tabular}{lccc}
\toprule
\textbf{Scrubber} & \textbf{Extracted} & \textbf{Real} & \textbf{Identified} \\
\midrule
OpenPipe          & 6{,}726  & 2{,}014 & 1,{474} \\
Privasis Cl. 0.6B & 2{,}985  & 2{,}299 & {1,890}  \\
Privasis Cl. 4B   & 3{,}270  & 2{,}811 & 1{,}969 \\
Anonymizer 4B     & 7{,}829  & 1{,}386 & 207  \\
\midrule
\ours             & 10{,}634 & \textbf{160} & \textbf{25} \\
\bottomrule
\end{tabular}
}
\vspace{-1.5em}

\end{wraptable}

Finally, we show that high-quality replacement PII provide plausible deniability: even if a PII is extracted from an LLM, it is no longer clear whether the value is real or synthetic. 
Specifically, for all rewriting scrubbers we observe that many of the PII we extract from LLMs is synthetic. However, for other baselines, it is easy to identify real PII among the extracted, which is expected, as they produce low-quality replacements (see~\cref{fig:pii_quality_diversity_main}, left) and are repetitive. To separate them, we run a label-free classifier, that clusters the extracted val\reb{u}es per PII type by their character $n$-gram statistics with a threshold of FPR=10\%.
In~\cref{tab:extraction-counts} we show that up to 91\% of the real PII from other baselines are identifiable, while for \ours it is only $\mathbf{16}\%$, over $8\times$ fewer than the closest competitor, and only 6\% above random guessing. 
Once again, \ours inserts PII that, even when extracted, are hard to filter out to identify the real PII among all extracted values.

\section{Conclusions}
Scrubbing is the practically deployed privacy measure that LLM providers implement to prevent leakage of PII from their models.
Yet, scrubbers were commonly evaluated based on how many PII they detect.
We showed that this measure is incomplete as it does not take the downstream privacy leakage of the missed PII from trained models into account.
We showed that the fewer PII are missed the higher their leakage, independent of the instances of missed PII. 
Additionally, we found that current synthetic PII rewrites do not  solve the high leakage of missed PII, since they collapse onto a handful of placeholder strings, resembling the masks.
To overcome this limitation, we proposed \ours, which replaces each detected PII in place with a format-matched value from a consistent synthetic profile, substantially limiting the leakage and leading recall on \reb{five} of seven benchmarks while running $3$--$10\times$ faster than other replacement scrubbers.
As scrubbers will likely never be able to perfectly detect every PII, our results show that future methods should assess scrubbers based on the resulting downstream privacy risks and not by their detection quality alone. Our method indicates that the focus of PII scrubbing should shift towards rewriting the detected PII with high-quality synthetic values that match the target format.

\section*{AI Usage Disclosure}

In our work, we used generative AI to produce synthetic datasets (\stories, details in~\cref{appx:stories_dataset}), and to provide feedback on experiments (red-team hypotheses based on preliminary InfoRMIA results, and alternative explanations for the observed results). We used AI coding agents to implement the \ours model architecture, along with boilerplate training, data processing, and evaluation code. We provided the agents with the full code specification and requirements to run the experiments. 
We evaluated the code for correctness, manually verified and refined the code with agents based on human feedback and verification. 
AI coding agents implemented visualization utilities based on human-written analysis code to enable easier iteration on the final design of paper-grade plots. We cross-checked all results against those obtained with human-written code. 

We did not use generative AI to design any of the experiments in~\cref {sec:findings}, nor did we use AI to design the architecture of \ours. The only exception is the use of CTC decoding (see~\cref{sec:method}), which was proposed by GPT-5.6 Sol, originally citing~\citet{nle_ctc}. We did not clean or reformat data using AI. AI implemented \textit{training data processing pipelines} according to our specification, which is a use case distinct from passing raw data through an LLM and recording the output. We did not use AI for any theoretical models, mathematical claims or proofs, or translation. We used AI chatbots for brainstorming, simple literature queries, and to help polish the final manuscript.

We take responsibility for the final content of this work, including text, claims, or artifacts produced with the aid of generative AI.

\section*{Ethics Statement}

In our work, we show that existing scrubbing tools can increase PII leakage from LLMs trained on internet-scraped text data that may contain PII. We show that datasets anonymized with these tools may still harm PII the scrubbing tools miss, which is alarming for protecting the privacy of real people whose PII (inadvertently) ended up in LLM training data. At the same time, we present \ours, which solves this issue by inserting high-quality synthetic PII instead of simply masking the detected PII from text. \ours prevents leakage from the PII it misses, unlike all existing tools. Since \ours relies only on synthetic (as in: fake) PII, it does not put any PII of a real person at risk. Effectively, we contribute a method that provides significantly better protection of vulnerable information from privacy risks.

\section*{Reproducibility Statement}
We release the full code base at \url{https://sprintml.com/PII_RADAR}. It contains
all necessary components for reproducing our results for~\cref{sec:findings}, model-weights, and implementation of \ours (\cref{sec:method}), and benchmarking \ours as well as other scrubbers (\cref{sec:empirical_eval}). 
The code base contains full Python environment setup, and concrete steps to reproduce each of our results.
The code also supports recreation of all synthetic data sets used for experiments (\stories, as well as profiles for the $10.7$M profile pool).

\section*{Acknowledgments}
Franziska Boenisch has received funding from the European Research Council (ERC) under the European Union’s Horizon Europe research and innovation programme (grant agreement No 101220235). The authors gratefully acknowledge computing time on the supercomputer JURECA~\citep{JURECA} at Forschungszentrum Jülich under grants no. 63490, 68038.

\bibliography{main}
\bibliographystyle{iclr2027_conference}

\appendix
\newpage
\appendix

\etocdepthtag.toc{appendix}
\etocsetnexttocdepth{section}
\etocsettocstyle{\section*{Appendix Table of Contents}}{}
\etocsettagdepth{main}{none} 
\etocsettagdepth{appendix}{section} 
\tableofcontents

\section{Limitations}\label{appx:limitations}

Our work focuses on text-only LLMs, omitting multimodal language models which process data in many modalities. The privacy risks associated with PII in multimodal models remain insufficiently understood and therefore left to future work. We train \ours to handle the profile of a single synthetic user as an input, while extending to multi-profile cases is left for future work. We restrict our \reb{experiments} to \textit{synthetic PII}.
This design choice for experiments and training of \ours is motivated by the responsibility to preserve individuals' privacy in these settings and avoid introducing new privacy risks during development, deployment, and evaluation. 
The main motivation and priority of this work is to \textbf{increase privacy protection}, and replacing identified PII with real data would have the opposite effect. Hence, we use synthetic PII throughout, ensuring that \ours does not depend on or place at risk any individual. \reb{We acknowledge that synthetic PII may differ from real PII, but without access to a database of real PII we cannot test if our findings translate to real world. We release the code used to generate and validate the synthetic profile data at \url{https://sprintml.com/PII_RADAR} to help the community adapt our method.
We acknowledge that our extraction results are for models trained for many epochs. We do this so our Extractability Gain results are informative. With fewer epochs, they remain unstable.}

\section{Extended Background and Related Work}\label{appx:background_related}

\paragraph{PII scrubbing.} Existing scrubbers fall into two broad families: rule-based and model-based, with a separate design choice around how the PII are replaced.
\textbf{Rule-based systems}, such as \texttt{scrubadub}~\citep{scrubadub} 
detect PII by surface form using regular expressions, checksum validation, and deny lists, then merge matched spans into type-tagged placeholders.  \textbf{Model-based systems} reframe scrubbing as sequence labeling. Presidio delegates name detection to spaCy~\citep{honnibal2020spacy} or transformer NER.
Piiranha~\citep{piiranha} fine-tunes mDeBERTa-v3 on the Ai4Privacy corpus~\citep{ai4privacy2024pii}, 
while OpenAI's Privacy Filter (OPF)~\citep{openai2026privacyfilter} is a 1.5B-parameter bidirectional token-classification model that adapts an autoregressive checkpoint into a sparse mixture-of-experts encoder and detects PII across 8 privacy span categories. 
Privasis-Cleaner~\citep{kim2026privasis,privasiscleaner} fine-tunes an LLM via supervised fine-tuning on synthetic \emph{(text, instruction, sanitized text)} triplets, prompting the model with raw text and a target-category instruction to autoregressively generate a sanitized output. Anonymizer~\citep{eternisai2025anonymizer} introduces a tool-calling approach for PII regeneration, utilizing an LLM fine-tuned via Group Relative Policy Optimization~\citep{grpo}. 
In our work we use only Anonymizer-4B, and omit smaller counterparts (0.6B and 1.7B)~\citep{eternisai2025anonymizer}, as in our evaluation the 0.6B version often produced no parseable output ($34$--$72\%$ of documents returned unchanged), and 1.7B ``replaced'' PII with values identical to the originals ($55$--$80\%$ of documents unchanged).
OpenPipe~\citep{openpipe2025pii} can operate in two modes: masking and replacing, where replacing substitutes surrogates across twenty entity types using Faker, drawing replacements at random with no regard for document context or semantic plausibility. We evaluate both modes.
\textbf{Paraphrasing} is another anonymization technique, where a document is processed in full, without separate detection and rewriting steps.
\citet{staab2025language,yang2025robust} propose multi-turn LLM-based paraphrasing of full text documents, where the paraphrasing LLM outputs a new document, tested for PII via an ``adversarial'' LLM that provides feedback to the paraphraser to generate a new version of the document, until the adversarial LLM does not infer any PII. This setup is distinct from scrubbing, as it does not explicitly aim to detect and replace, but instead changes the full document via paraphrasing, and hence is omitted from this work. 

\paragraph{Non-Autoregressive Sequence Editing} methods aim to perform single-shot editing of text, either for error correction~\citep{seq2edit,seq_edit_ctc} or better automated speech recognition~\citep{softcorrect,nle_ctc}. Other use-cases include fast machine translation~\citep{saharia2020non,libovicky2018end}, where bidirectional models enable way quicker inference compared to sequential generation. \ours usage of bidirectional attention, non-autoregressive replacement of PII, and CTC decoding is inspired by these works. Besides these, prior work showed that controlling the generation from LLMs can be achieved via \textit{control codes}~\citep{keskar2019ctrl,zhao2025controlled}, which in our case are the profiles we insert as prefixes of the documents, to guide the replacement towards valid PII.

\section{Extended Evaluation}

\paragraph{Tokenization.}
For token-level evaluation, we use word units from the Unicode word-boundary rules, implemented in ICU\footnote{\url{https://icu.unicode.org}}. This is more faithful than whitespace splitting,~\eg splits phone numbers at punctuation, and uses dictionaries to segment scripts that do not mark word boundaries with spaces, including Chinese, Japanese, and Thai. We remove tokens with no letters or digits, and we ignore whitespace and punctuation when testing coverage.

\subsection{PII Taxonomy}\label{appx:taxonomy}

Our taxonomy covers names, email addresses, phone numbers, addresses and their components (street, city, postal code, and building number), dates of birth, account and credit-card numbers, SSNs, national IDs, passports, driver's licenses, tax IDs,  IPv4 and IPv6 addresses. 
With our taxonomy, we prioritize high-sensitivity PII,~\ie information whose disclosure directly increases privacy risk, and de-emphasize public-facing artifacts such as URLs. The latter are often externally detectable through~\eg network reconnaissance, so they contribute less to the privacy threat we aim to measure. 
We evaluate scrubbing and masking against gold PII annotations at the span and token levels, independent of replacement quality. 
We apply this filtering per annotation: we exclude unsupported spans by the given scrubber from both recall and precision, while supported spans in the same document remain in scope.
We aim to compare scrubbers on the task each one is intended to solve. When two systems support different numbers of taxonomy categories, score differences can arise from coverage and training composition, not just method quality.
Evaluating a scrubber on categories it never claims to handle would therefore be unfair. To avoid penalizing systems for out-of-scope categories, we score each scrubber only on the taxonomy categories it declares support for, since a lower score on an undeclared category does not show that the approach is worse. It may simply show that the system was never trained for that case or was not intended to be.

\begin{table}[h]
\caption{\reb{\textbf{Declared PII labels} of the evaluated scrubbers, verbatim from the default out-of-the-box configuration we run. Detectors reachable only through an optional plug-in, an extra install, or a non-default locale or language setting are listed for reference but excluded from the counts.}}
\label{tab:declared_labels}
\centering
\small
\begin{tabular}{@{}>{\raggedright\arraybackslash}p{0.16\textwidth}>{\raggedright\arraybackslash}p{0.75\textwidth}@{}}
\toprule
Scrubber  & Declared labels \\
\midrule
Presidio \citep{presidio} & \emph{Global (13):} \texttt{CREDIT\_CARD}, \texttt{CRYPTO}, \texttt{DATE\_TIME}, \texttt{EMAIL\_ADDRESS}, \texttt{IBAN\_CODE}, \texttt{IP\_ADDRESS}, \texttt{MAC\_ADDRESS}, \texttt{NRP}, \texttt{LOCATION}, \texttt{PERSON}, \texttt{PHONE\_NUMBER}, \texttt{MEDICAL\_LICENSE}, \texttt{URL}, of which \texttt{PERSON}, \texttt{LOCATION}, \texttt{NRP}, and \texttt{DATE\_TIME} come from the default spaCy \texttt{en\_core\_web\_lg} engine. \emph{Country-specific, registered under \texttt{en} (30)} across 9 jurisdictions (US, UK, IN, AU, SG, NG, PH, CA, ZA). \emph{Not loaded:} 29 recognizers registered under \texttt{de}, \texttt{es}, \texttt{it}, \texttt{ko}, \texttt{sv}, \texttt{pl}, \texttt{fi}, \texttt{th}, and \texttt{tr}, which require adding those languages to the analyzer, and 8 clinical labels, which require the \texttt{transformers} extra and a medical NER checkpoint. \\
\addlinespace
Piiranha \citep{piiranha} & \texttt{ACCOUNTNUM}, \texttt{BUILDINGNUM}, \texttt{CITY}, \texttt{CREDITCARDNUMBER}, \texttt{DATEOFBIRTH}, \texttt{DRIVERLICENSENUM}, \texttt{EMAIL}, \texttt{GIVENNAME}, \texttt{IDCARDNUM}, \texttt{PASSWORD}, \texttt{SOCIALNUM}, \texttt{STREET}, \texttt{SURNAME}, \texttt{TAXNUM}, \texttt{TELEPHONENUM}, \texttt{USERNAME}, \texttt{ZIPCODE} (17). \\
\addlinespace
OpenAI OPF \citep{openai2026privacyfilter} & \texttt{account\_number}, \texttt{private\_address}, \texttt{private\_email}, \texttt{private\_person}, \texttt{private\_phone}, \texttt{private\_url}, \texttt{private\_date}, \texttt{secret}. \\
\addlinespace
Privasis-Cleaner \citep{kim2026privasis,privasiscleaner} & None. The model rewrites text under a free-form sanitization instruction (e.g.\ ``remove all person names, exact dates, and exact locations''), so its effective coverage is set at inference time. \\
\addlinespace
OpenPipe \citep{openpipe2025pii} & \texttt{age}, \texttt{banking\_number}, \texttt{credit\_card\_info}, \texttt{date}, \texttt{date\_of\_birth}, \texttt{demographic\_group}, \texttt{domain\_name}, \texttt{email\_address}, \texttt{gender}, \texttt{medical\_condition}, \texttt{nationality}, \texttt{organization\_name}, \texttt{other\_id}, \texttt{password}, \texttt{person\_name}, \texttt{personal\_id}, \texttt{phone\_number}, \texttt{religious\_affiliation}, \texttt{secure\_credential}, \texttt{street\_address} (20). \\
\reb{Anonymizer \citep{eternisai2025anonymizer}} & \reb{None declared. The model returns original/replacement pairs under its fixed system prompt from the model card, which names the following categories: personal names (except public figures), companies and organizations (except major public companies), project codenames, locations (street addresses, buildings, and towns under 100k people; big cities, states, and countries are kept), dates and times (birthdays, meeting times, timestamps), identifiers (emails, phone numbers, IDs, URLs, account numbers), monetary values, and PII inside quotes. } \\
\bottomrule
\end{tabular}

\end{table}

\subsection{Benchmarks}{\label{appx:benchmark}}

\paragraph{Precision and F1.} \Cref{tab:benchmark-masking-own-evidence-0.95-precision,tab:benchmark-masking-own-evidence-0.95-f1} supplement the recall results in~\cref{tab:benchmark-masking-own-evidence-0.95-recall} under the same per-system type scope and metric definitions (\cref{sec:empirical_eval}).
We pool counts for the \emph{Average} over the benchmarks with complete gold annotations: Nemotron, 300k, and REDACT. On SPY and Privasis, the annotations cover only part of the PII. Consequently, correctly masking unannotated PII is counted as a false positive.
We therefore gray these values and interpret them as lower bounds (\cref{appx:spy_privasis}). Piiranha reaches 0.935 average span precision and 0.941 average token precision, but misses about 30\% of gold spans. At the 0.95 threshold used here, \ours trades some precision for higher recall. 
Its span precision (0.715) is lower than its token precision (0.788) because many false positives are short edits adjacent to a gold span that still count as full false-positive spans.
In F1, \ours ranks first at the token level (0.850 average, and best on Nemotron, REDACT, and both SPY sets) and second at the span level (0.811), behind OPF (0.859). At lower thresholds, its span F1 rises to 0.872 (\cref{appx:threshold-ablation}).

\begin{table}[h]
\centering
\caption{Span and token masking Precision (strict mode). Category scopes are per system. Grey SPY and Privasis precision and F1 use incomplete gold. Average pools counts, excluding SPY and Privasis.
Best \textbf{bold}, runner-up \underline{underlined}.}
\label{tab:benchmark-masking-own-evidence-0.95-precision}
\small
\setlength{\tabcolsep}{2pt}
\resizebox{\textwidth}{!}{%
\begin{tabular}{lcccccccccccccccc}
\toprule
 \textbf{Dataset} $\rightarrow$& \multicolumn{2}{c}{\textbf{Nemotron}} & \multicolumn{2}{c}{\textbf{300k}} & \multicolumn{2}{c}{\textbf{Privasis hard}} & \multicolumn{2}{c}{\textbf{Privasis vanilla}} & \multicolumn{2}{c}{\textbf{REDACT}} & \multicolumn{2}{c}{\textbf{SPY legal}} & \multicolumn{2}{c}{\textbf{SPY medical}} & \multicolumn{2}{c}{\textbf{Average}} \\
\cmidrule(lr){1-1}\cmidrule(lr){2-3}\cmidrule(lr){4-5}\cmidrule(lr){6-7}\cmidrule(lr){8-9}\cmidrule(lr){10-11}\cmidrule(lr){12-13}\cmidrule(lr){14-15}\cmidrule(lr){16-17}
\textbf{Scrubber $\downarrow$} & \textbf{Span} & \textbf{Token} & \textbf{Span} & \textbf{Token} & \textbf{Span} & \textbf{Token} & \textbf{Span} & \textbf{Token} & \textbf{Span} & \textbf{Token} & \textbf{Span} & \textbf{Token} & \textbf{Span} & \textbf{Token} & \textbf{Span} & \textbf{Token} \\
\midrule
Anonymizer 4B & 0.794 & 0.762 & 0.784 & 0.767 & \textcolor{gray}{0.108} & \textcolor{gray}{0.082} & \textcolor{gray}{0.055} & \textcolor{gray}{0.044} & 0.549 & 0.511 & \textcolor{gray}{0.311} & \textcolor{gray}{0.306} & \textcolor{gray}{0.318} & \textcolor{gray}{0.310} & 0.733 & 0.687 \\
OpenPipe & 0.941 & 0.934 & \textbf{0.945} & \textbf{0.930} & \textcolor{gray}{0.158} & \textcolor{gray}{0.125} & \textcolor{gray}{0.079} & \textcolor{gray}{0.066} & 0.760 & 0.777 & \textcolor{gray}{0.312} & \textcolor{gray}{0.331} & \textcolor{gray}{0.339} & \textcolor{gray}{0.375} & \underline{0.926} & \underline{0.917} \\
Piiranha & \textbf{0.984} & \textbf{0.986} & \underline{0.915} & \underline{0.926} & \textcolor{gray}{0.149} & \textcolor{gray}{0.144} & \textcolor{gray}{0.071} & \textcolor{gray}{0.074} & \textbf{0.809} & \textbf{0.849} & \textcolor{gray}{0.331} & \textcolor{gray}{0.371} & \textcolor{gray}{0.360} & \textcolor{gray}{0.403} & \textbf{0.935} & \textbf{0.941} \\
Presidio & 0.782 & 0.756 & 0.472 & 0.429 & \textcolor{gray}{0.079} & \textcolor{gray}{0.067} & \textcolor{gray}{0.037} & \textcolor{gray}{0.032} & 0.335 & 0.251 & \textcolor{gray}{0.258} & \textcolor{gray}{0.235} & \textcolor{gray}{0.238} & \textcolor{gray}{0.211} & 0.623 & 0.540 \\
OPF & \underline{0.953} & \underline{0.959} & 0.907 & 0.903 & \textcolor{gray}{0.170} & \textcolor{gray}{0.128} & \textcolor{gray}{0.081} & \textcolor{gray}{0.062} & 0.613 & 0.514 & \textcolor{gray}{0.318} & \textcolor{gray}{0.314} & \textcolor{gray}{0.320} & \textcolor{gray}{0.308} & 0.860 & 0.796 \\
Privasis Cl. 4B & 0.915 & 0.906 & 0.874 & 0.875 & \textcolor{gray}{\textbf{0.229}} & \textcolor{gray}{\textbf{0.187}} & \textcolor{gray}{\textbf{0.107}} & \textcolor{gray}{\textbf{0.093}} & \underline{0.771} & \underline{0.782} & \textcolor{gray}{\textbf{0.409}} & \textcolor{gray}{\underline{0.374}} & \textcolor{gray}{\underline{0.433}} & \textcolor{gray}{\underline{0.423}} & 0.879 & 0.871 \\
Privasis Cl. 0.6B & 0.838 & 0.788 & 0.775 & 0.740 & \textcolor{gray}{\underline{0.192}} & \textcolor{gray}{\underline{0.154}} & \textcolor{gray}{\underline{0.087}} & \textcolor{gray}{\underline{0.080}} & 0.696 & 0.651 & \textcolor{gray}{\underline{0.395}} & \textcolor{gray}{0.355} & \textcolor{gray}{\textbf{0.451}} & \textcolor{gray}{0.408} & 0.796 & 0.745 \\
\reb{\ours} & 0.820 & 0.874 & 0.699 & 0.759 & \textcolor{gray}{0.121} & \textcolor{gray}{0.139} & \textcolor{gray}{0.052} & \textcolor{gray}{0.064} & 0.564 & 0.689 & \textcolor{gray}{0.323} & \textcolor{gray}{\textbf{0.409}} & \textcolor{gray}{0.347} & \textcolor{gray}{\textbf{0.454}} & 0.715 & 0.788 \\
\bottomrule
\end{tabular}}
\end{table}
\begin{table}[h]
\centering
\caption{Span and token masking F1 (strict mode). Category scopes are per system. Grey SPY and Privasis precision and F1 use incomplete gold. Average (complete gold) pools counts, excluding SPY and Privasis. Best \textbf{bold}, runner-up \underline{underlined}.}
\label{tab:benchmark-masking-own-evidence-0.95-f1}
\small
\setlength{\tabcolsep}{2pt}
\resizebox{\textwidth}{!}{%
\begin{tabular}{lcccccccccccccccc}
\toprule
 \textbf{Dataset} $\rightarrow$& \multicolumn{2}{c}{\textbf{Nemotron}} & \multicolumn{2}{c}{\textbf{300k}} & \multicolumn{2}{c}{\textbf{Privasis hard}} & \multicolumn{2}{c}{\textbf{Privasis vanilla}} & \multicolumn{2}{c}{\textbf{REDACT}} & \multicolumn{2}{c}{\textbf{SPY legal}} & \multicolumn{2}{c}{\textbf{SPY medical}} & \multicolumn{2}{c}{\textbf{Average}} \\
\cmidrule(lr){1-1}\cmidrule(lr){2-3}\cmidrule(lr){4-5}\cmidrule(lr){6-7}\cmidrule(lr){8-9}\cmidrule(lr){10-11}\cmidrule(lr){12-13}\cmidrule(lr){14-15}\cmidrule(lr){16-17}
\textbf{Scrubber $\downarrow$} & \textbf{Span} & \textbf{Token} & \textbf{Span} & \textbf{Token} & \textbf{Span} & \textbf{Token} & \textbf{Span} & \textbf{Token} & \textbf{Span} & \textbf{Token} & \textbf{Span} & \textbf{Token} & \textbf{Span} & \textbf{Token} & \textbf{Span} & \textbf{Token} \\
\midrule
Anonymizer 4B & 0.856 & 0.844 & 0.846 & 0.837 & \textcolor{gray}{0.180} & \textcolor{gray}{0.145} & \textcolor{gray}{0.100} & \textcolor{gray}{0.083} & 0.627 & 0.610 & \textcolor{gray}{0.470} & \textcolor{gray}{0.465} & \textcolor{gray}{0.475} & \textcolor{gray}{0.467} & 0.801 & 0.775 \\
OpenPipe & 0.858 & 0.844 & \textbf{0.946} & \textbf{0.945} & \textcolor{gray}{0.210} & \textcolor{gray}{0.168} & \textcolor{gray}{0.130} & \textcolor{gray}{0.109} & 0.362 & 0.318 & \textcolor{gray}{0.455} & \textcolor{gray}{0.484} & \textcolor{gray}{0.484} & \textcolor{gray}{0.531} & 0.803 & 0.762 \\
Piiranha & 0.851 & 0.881 & 0.871 & 0.883 & \textcolor{gray}{0.239} & \textcolor{gray}{0.235} & \textcolor{gray}{0.126} & \textcolor{gray}{0.133} & 0.553 & \underline{0.680} & \textcolor{gray}{0.404} & \textcolor{gray}{0.470} & \textcolor{gray}{0.415} & \textcolor{gray}{0.490} & 0.805 & \underline{0.835} \\
Presidio & 0.775 & 0.743 & 0.408 & 0.418 & \textcolor{gray}{0.138} & \textcolor{gray}{0.120} & \textcolor{gray}{0.069} & \textcolor{gray}{0.060} & 0.382 & 0.309 & \textcolor{gray}{0.363} & \textcolor{gray}{0.331} & \textcolor{gray}{0.338} & \textcolor{gray}{0.303} & 0.617 & 0.560 \\
OPF & \underline{0.886} & \underline{0.892} & \underline{0.940} & \underline{0.940} & \textcolor{gray}{0.271} & \textcolor{gray}{0.212} & \textcolor{gray}{0.144} & \textcolor{gray}{0.112} & \textbf{0.681} & 0.630 & \textcolor{gray}{0.477} & \textcolor{gray}{0.471} & \textcolor{gray}{0.478} & \textcolor{gray}{0.463} & \textbf{0.859} & 0.832 \\
Privasis Cl. 4B & 0.855 & 0.854 & 0.720 & 0.709 & \textcolor{gray}{\textbf{0.329}} & \textcolor{gray}{\textbf{0.276}} & \textcolor{gray}{\textbf{0.182}} & \textcolor{gray}{\textbf{0.159}} & 0.600 & 0.619 & \textcolor{gray}{\textbf{0.556}} & \textcolor{gray}{\underline{0.520}} & \textcolor{gray}{\underline{0.577}} & \textcolor{gray}{\underline{0.563}} & 0.770 & 0.760 \\
Privasis Cl. 0.6B & 0.850 & 0.819 & 0.728 & 0.713 & \textcolor{gray}{\underline{0.286}} & \textcolor{gray}{\underline{0.239}} & \textcolor{gray}{\underline{0.150}} & \textcolor{gray}{\underline{0.139}} & 0.603 & 0.590 & \textcolor{gray}{\underline{0.545}} & \textcolor{gray}{0.507} & \textcolor{gray}{\textbf{0.589}} & \textcolor{gray}{0.554} & 0.769 & 0.735 \\
\reb{\ours} & \textbf{0.892} & \textbf{0.923} & 0.804 & 0.834 & \textcolor{gray}{0.207} & \textcolor{gray}{0.227} & \textcolor{gray}{0.097} & \textcolor{gray}{0.115} & \underline{0.671} & \textbf{0.752} & \textcolor{gray}{0.486} & \textcolor{gray}{\textbf{0.579}} & \textcolor{gray}{0.512} & \textcolor{gray}{\textbf{0.623}} & \underline{0.811} & \textbf{0.850} \\
\bottomrule
\end{tabular}}
\end{table}

\subsection{\ours Detection Threshold ablation}\label{appx:threshold-ablation}

\begin{figure}[htbp]
  \centering
  \begin{subfigure}{0.49\linewidth}
    \includegraphics[width=\linewidth]{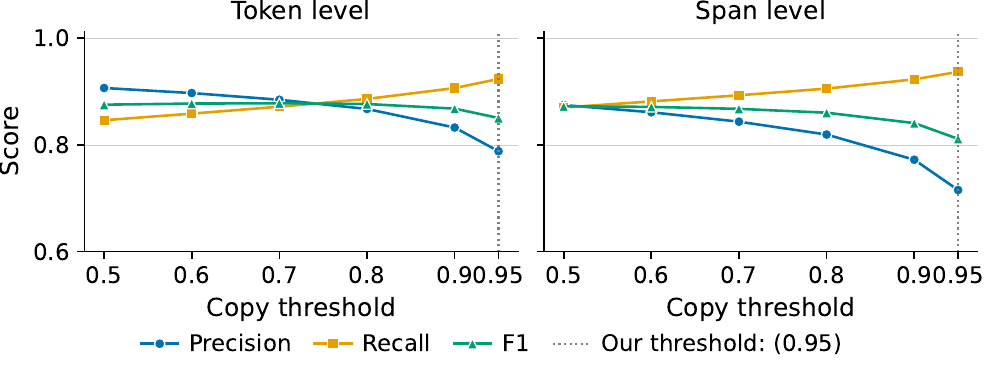}
    \caption{Average}
    \label{fig:threshavg}
  \end{subfigure}
    \hfill
  \begin{subfigure}{0.49\linewidth}
    \includegraphics[width=\linewidth]{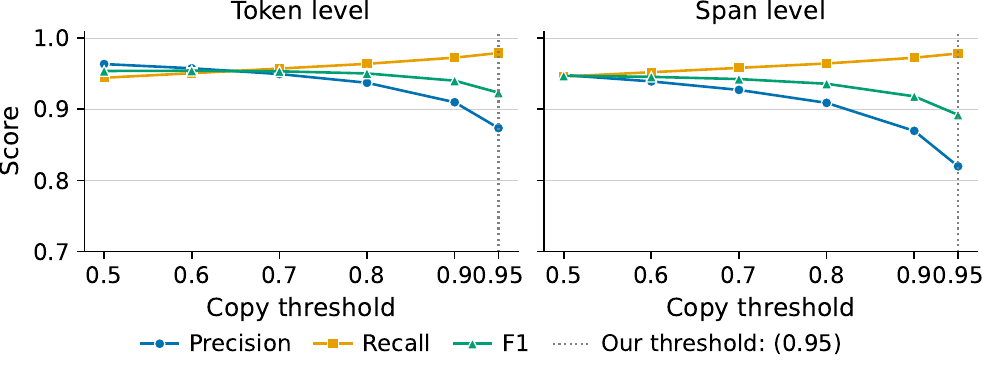}
    \caption{Nemotron}
    \label{fig:nemotron_thresh}
  \end{subfigure}
  \vspace{1em}
  
  \begin{subfigure}{0.49\linewidth}
    \includegraphics[width=\linewidth]{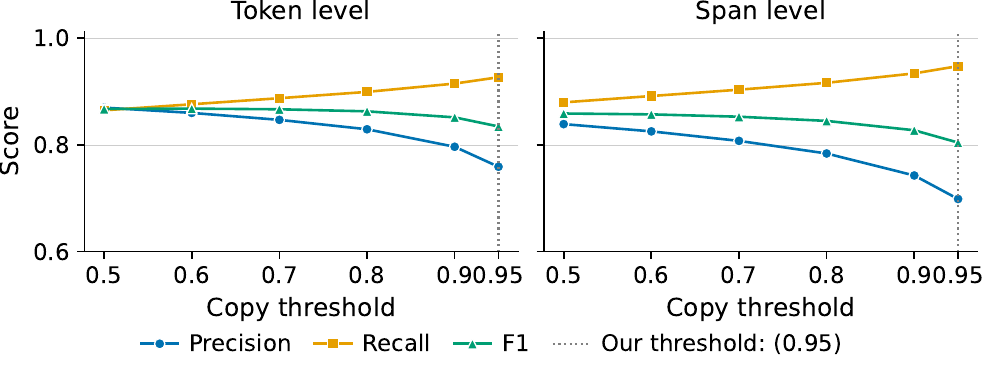}
    \caption{PII-Masking-300k }
    \label{fig:300k_thresh}
  \end{subfigure}
\hfill
  \begin{subfigure}{0.49\linewidth}
    \includegraphics[width=\linewidth]{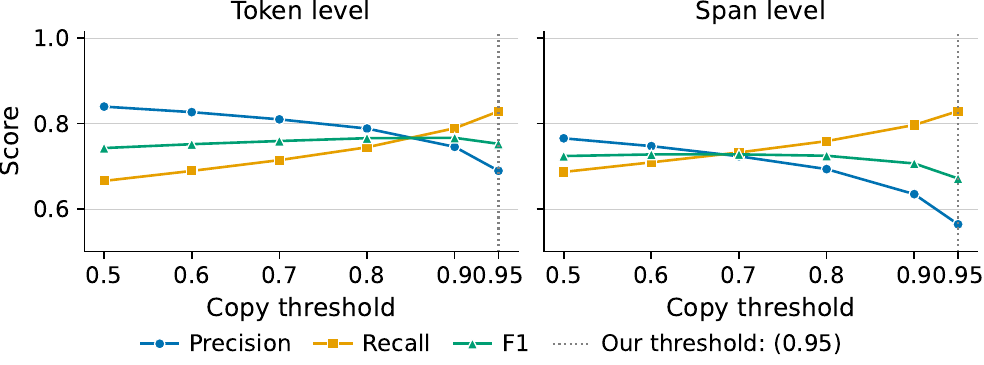}
    \caption{Redact.}
    \label{fig:redact300k}
  \end{subfigure}
  \begin{subfigure}{0.49\linewidth}
    \includegraphics[width=\linewidth]{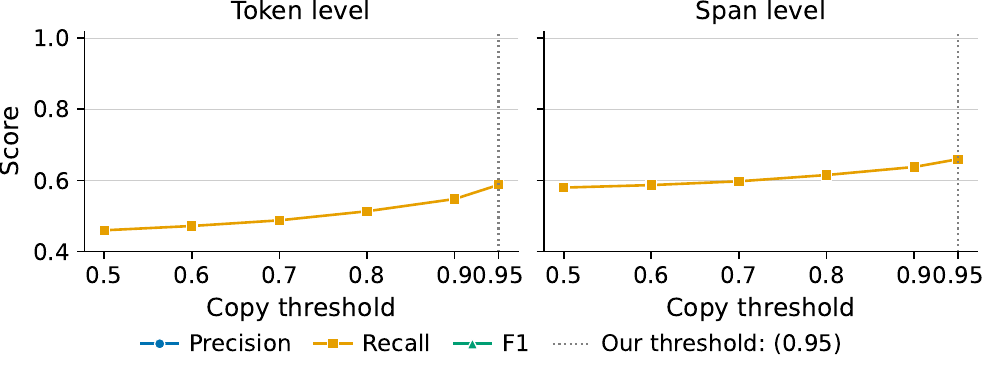}
    \caption{Privasis zero vanilla}
    \label{fig:priv_van_thresh}
  \end{subfigure}\hfill
  \begin{subfigure}{0.49\linewidth}
    \includegraphics[width=\linewidth]{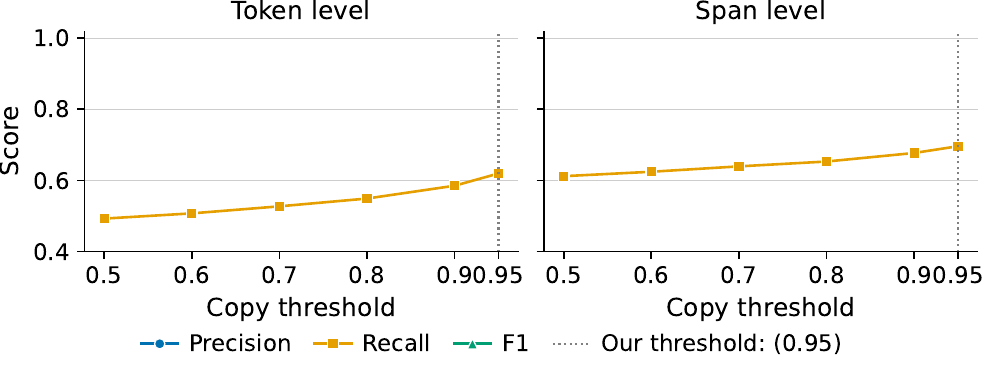}
    \caption{Privasis zero hard}
    \label{fig:privasis_zero_hard}
  \end{subfigure}
  \vspace{1em}
  \begin{subfigure}{0.49\linewidth}
    \includegraphics[width=\linewidth]{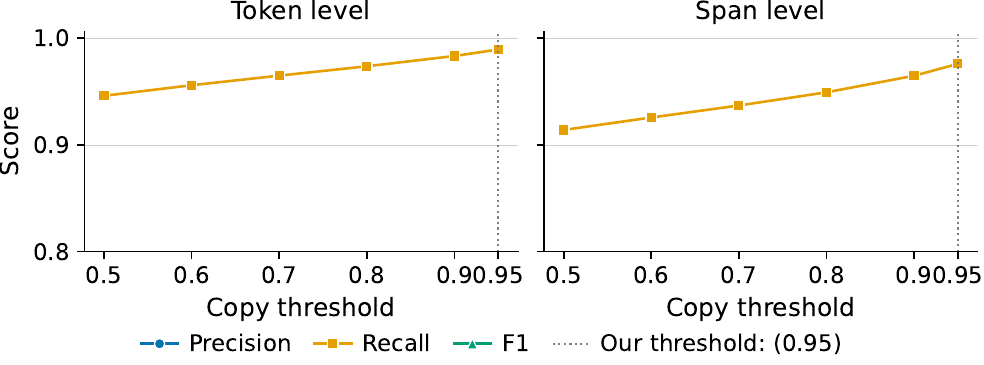}
    \caption{SPY med}
    \label{fig:spy_med_thresh}
  \end{subfigure}\hfill
  \begin{subfigure}{0.49\linewidth}
    \includegraphics[width=\linewidth]{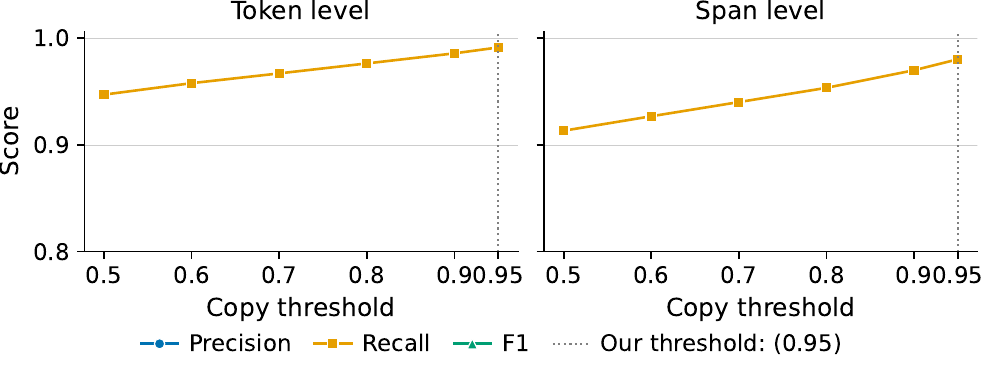}
    \caption{SPY legal}
    \label{fig:spy_leg_thresh}
  \end{subfigure}\hfill
  \caption{\ours threshold evaluation across all benchmarks.}
  \label{fig:thresh_eval}
\end{figure}

In this section, we examine threshold sensitivity and the resulting precision--recall trade-off in~\cref{fig:thresh_eval}. As the threshold increases, recall improves at the expense of precision, which can reduce F1; lowering the threshold has the opposite effect, improving precision but reducing recall. On the average, F1 stays between $0.868$ and $0.878$ at the token level and between $0.841$ and $0.872$ at the span level for thresholds from $0.5$ to $0.9$. At $0.95$, the threshold of our main results, span recall rises to $0.936$ (from $0.870$ at $0.5$) and span F1 drops to $0.811$.

\subsection{Detailed cost comparison}\label{appx:cost}
\reb{\Cref{tab:cost-comparison} measures every system on the all benchmarks of the main text, one process per A40 GPU with 8 CPU cores (Presidio: 8 CPU cores).
Timing covers tokenization, prompt building, profile sampling, inference, decoding and text reassembly, but we omit model loading and file I/O. }
We run Anonymizer and OpenPipe with a vLLM-based implementation, which is $25$--$45\times$ faster than their original versions (\cref{tab:cost-comparison}). This change leaves detection unchanged and affects replacement quality only marginally ($<0.02\%$). 
We view this as a fairer baseline, since a practitioner would likely use the fastest available implementation. We also report the slower, original versions, marked with $\ddag$.
\reb{\ours uses batches of 32 documents (4 on the long Privasis-Zero and REDACT sets) and splits documents over 8192 tokens at whitespace.
The rewriters run on vLLM with 256 documents at a time (64--128 on longer documents) and read each document whole. 
Piiranha uses batches of 32; and Presidio one per worker across 8 parallel CPU workers.
\ours is 2.9--10.4$\times$ faster than the rewriters and OPF; Piiranha and Presidio are 2--4$\times$ faster than \ours, but they only mask the PII, not rewrite it, and have lower detection recall (\cref{tab:benchmark-masking-own-evidence-0.95-recall})
}

\begin{table}[htbp]
\caption{\textbf{\reb{Extended c}ost comparison.} Every system is timed with one process per \reb{GPU} on the same seven benchmarks from \cref{sec:empirical_eval}. kchars/s refers to thousands of input characters processed per second. }
\centering
\small
\label{tab:cost-comparison}
\setlength{\tabcolsep}{2pt}
\begin{tabular}{@{} l c r r r @{}}
\toprule
\textbf{System} & \textbf{Device} & \textbf{kchars / s} & \textbf{GPU-h / 1M docs} & \textbf{$\times$ \ours} \\
\midrule
\multicolumn{5}{@{}l}{\textbf{\textit{Maskers}}} \\
Presidio              & CPU $\times$8 & 124.31 &   --- & 0.227 \\
Piiranha              & A40           &  56.72 &   4.9 & 0.498 \\
OPF                   & A40           &   3.46 &  80.6 & 8.168 \\
OpenPipe$^{**}$       & A40           &   9.79 &  28.5 & 2.886 \\
OpenPipe$^{\ddag}$    & A40           &   0.28 & 986.1 &  99.92 \\
\addlinespace
\multicolumn{5}{@{}l}{\textbf{\textit{Rewriters}}} \\

Privasis Cl\reb{.} 0.6B & A40           &   3.61 &  77.2 & 7.822 \\
Privasis Cl\reb{.} 4B   & A40           &   2.70 & 103.1 & 10.445 \\
OpenPipe      $^{**}$  & A40           &   9.79 &  28.5 & 2.886 \\
\reb{OpenPipe$^{\ddag}$}    & \reb{A40}           &   \reb{0.28} & \reb{986.1} &  \reb{99.92} \\
Anonymizer 4B $^{**}$  & A40           &   6.28 &  44.4 & 4.497 \\

Anonymizer 4B$^{\ddag}$                 & A40      &   0.25 & 1130.1 & 114.51 \\ \midrule
\ours                 & A40           &  28.25 &   9.9 & 1.000 \\
\bottomrule
\end{tabular}
\par
\vspace{1.5mm}
\parbox{.8\textwidth}{\footnotesize $^{**}$ our faster implementation with vLLM, $^{\ddag}$ original implementation.}
\vspace{-1em}
\end{table}

\subsection{Information Extracted after Rewriting}\label{appx:kbit}

Extractability rates count values, but one value reveals more for some PII types than for others: an extracted card number carries about $50$ bits, an extracted e-mail about $13$. We therefore assign each extracted value a number of bits of information it carries and sum them. The same scale covers the real PII a rewriter misses and the surrogates it writes.

\paragraph{Setup.} We use the extraction models from~\cref{appx:sec3_full_setup}: one model per scrubber, trained for 20 epochs on that scrubber's output, and one trained on the unscrubbed data.
We prompt each model with the prefix of its own training document up to a PII value and decode greedily, as in~\cref{sec:scrubbers_leakage}. For a masker, the targets are the values it missed. For a rewriter, they are the values it missed and the surrogates it wrote, since the model memorizes both. For the unscrubbed model, every value is a target. We sum the bits of the extracted real values and of the extracted surrogates separately

\paragraph{Bits per value.} Credit card numbers, phone numbers, and IP addresses get a fixed number of bits from the value's own form: the log-size of the space it could have been drawn from, with every digit uniform. E-mails and names get the empirical Shannon entropy of the distinct values in the profile pool, one number for all e-mails and one for all names. 

\begin{figure}[h]
    \centering
    \begin{minipage}{0.49\textwidth}
        \centering
        \includegraphics[width=.8\linewidth]{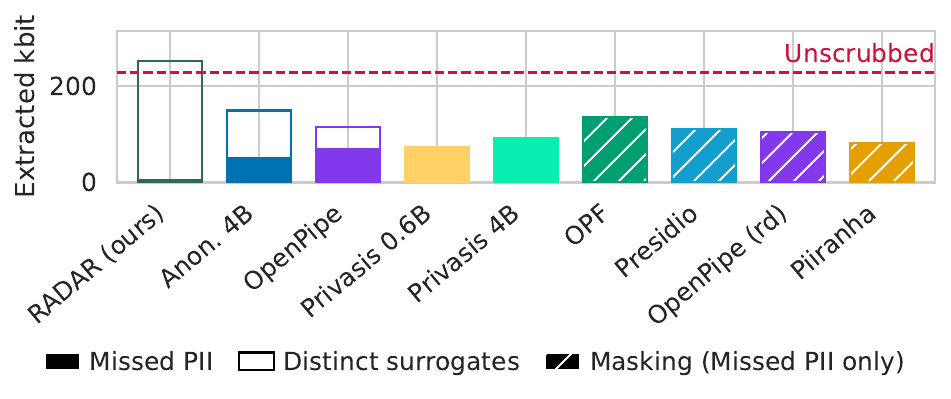}
   \caption{\textbf{Amount of Information extracted from models trained on scrubbed \stories.} This shows the advantage of both, good detection (less real PII) and good replacement (plausible deniability).}
        \label{fig:extraction}
    \end{minipage}
    \hfill
        \begin{minipage}{0.49\textwidth}
        \centering
        \includegraphics[width=.8\linewidth]{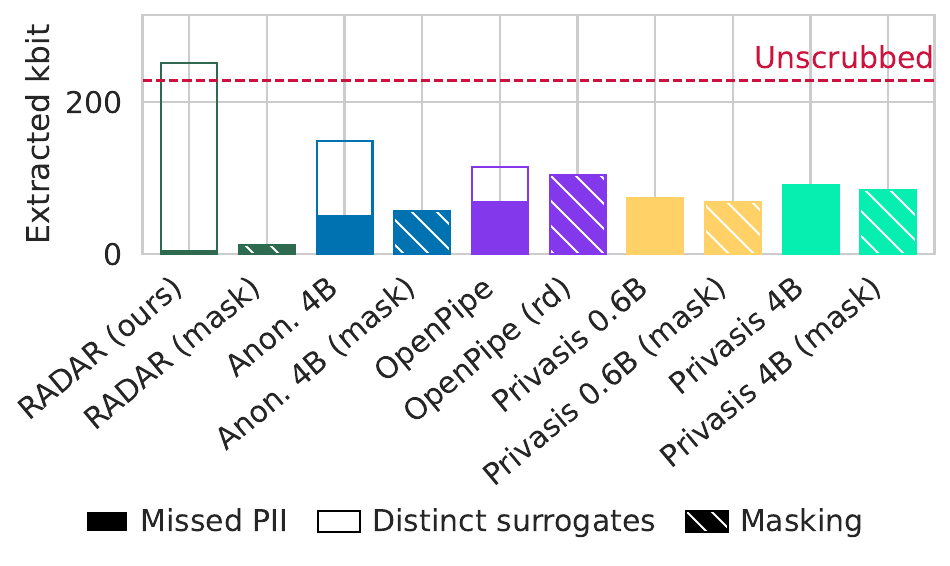}
\caption{\textbf{Extracted information for each rewriter and its mask-mode twin.} The twin makes the same detections but masks them (hatched). Filled: real PII from missed spans. Hollow: distinct surrogates. Red dashed: unscrubbed model (a baseline).}
        \label{fig:kbit}
    \end{minipage}
    \vspace{-1em}
\end{figure}

\paragraph{Results.} \Cref{fig:extraction} and~\cref{fig:kbit} report the extracted information. Filled bars show real PII recovered from missed PII (false negatives). Hollow bars show distinct surrogates the model reproduces: they carry no information about real individuals. Maskers (hatched) can only leak false negatives. \ours leaks $4.5$~kbit of real PII, an order of magnitude below every other system,

To separate replacement from detection quality, \cref{fig:kbit} pairs each rewriter with a mask-mode twin. The twin makes the same detections but writes \texttt{[MASKED]} instead of a surrogate, so both have the same false negatives. For Anon. 4B and OpenPipe, masking extracts as many real bits as replacement or more ($57.0$ against $50.3$~kbit and $104.7$ against $68.8$~kbit). For \ours, the real leak stays low in both modes ($4.5$~kbit with replacement, $12.1$~kbit with masking). The low leakage therefore comes from its high recall and from the surrogates hiding the few values it misses.

\reb{\subsection{Effect of Scrubbing on Downstream LLM Performance}}

\reb{In this section, we evaluate how scrubbing text data affects the performance of the LLMs trained on the data. We follow the setup of DataDecide~\citep{datadecide} and train a 150M OLMo2 model with text documents from DCLM-Baseline-1.0\footnote{\url{https://huggingface.co/datasets/mlfoundations/dclm-baseline-1.0}}~\citep{dclm}. We select 1.5B tokens, sampling the documents at random from the full set. We compare training without any data intervention with training after scrubbing using \ours and PII-RADAR (Mask), which replaces each detected PII span with a mask like \texttt{[REDACTED\_EMAIL]} rather than a synthetic value.} 

\reb{Since both variants use identical detections, the comparison isolates the effect of replacing detected PII with synthetic values rather than masks. 
We select DCLM as it explicitly \textit{does not remove PII}. We use the exact hyperparameters from the DataDecide study to ensure our performance evaluation follows standard pre-training practice. We train for four epochs as it is equivalent to training for a single epoch on four times more unique data~\citep{muennighoff2023scaling}. We train three LLMs with different random seeds for each of the three datasets.}

\reb{We evaluate perplexity of the LLMs on 20M \textit{unscrubbed} DCLM documents not used during training, and run benchmarks used in the DataDecide study: ARC-Easy~\citep{arc} (ARC-E), PIQA~\citep{piqa}, HellaSwag~\citep{hellaswag}, SocialIQa~\citep{socialiqa} (SIQA), CommonsenseQA~\citep{commonsenseqa}, BoolQ~\citep{boolq}, Winogrande~\citep{winogrande} (WinoG), OpenBookQA~\citep{openbookqa} (OBQA), ARC-Challenge~\citep{arc} (ARC-C), and MMLU~\citep{mmlu}. The reported values are averages over three LLMs per training data setup, with standard deviations. The results in~\cref{tab:benchmark_after_scrub} show that scrubbing with \ours does not negatively affect the downstream performance of LLMs trained on scrubbed data, compared to no scrubbing.}

\begin{table}[t]
\centering
\scriptsize
\setlength{\tabcolsep}{4pt}
\caption{\reb{We observe no significant effect of scrubbing on the downstream performance on a 150M LLM pre-trained from scratch, compared to the \textit{No scrubbing} scenario.}}
\resizebox{\textwidth}{!}{%
\reb{\begin{tabular}{lcccccccccccc}
\toprule
Training data & PPL $\downarrow$ & $\Delta$ PPL & ARC-E $\uparrow$ & PIQA $\uparrow$ & HellaSwag $\uparrow$ & SIQA $\uparrow$ & CSQA $\uparrow$ & BoolQ $\uparrow$ & WinoG $\uparrow$ & OBQA $\uparrow$ & ARC-C $\uparrow$ & MMLU $\uparrow$ \\
\midrule
No scrubbing & $29.04_{\pm 0.13}$ & -- & $53.2_{\pm 0.7}$ & $62.0_{\pm 0.3}$ & $32.1_{\pm 0.2}$ & $41.4_{\pm 0.1}$ & $32.3_{\pm 0.6}$ & $53.6_{\pm 4.8}$ & $50.9_{\pm 0.8}$ & $29.9_{\pm 0.5}$ & $25.9_{\pm 2.2}$ & $27.8_{\pm 0.4}$ \\
\ours & $29.82_{\pm 0.21}$ & $+2.7\%$ & $55.8_{\pm 1.7}$ & $62.5_{\pm 0.8}$ & $32.2_{\pm 0.4}$ & $41.7_{\pm 0.2}$ & $33.2_{\pm 0.4}$ & $58.7_{\pm 2.3}$ & $50.2_{\pm 0.5}$ & $30.9_{\pm 0.4}$ & $26.8_{\pm 1.2}$ & $28.0_{\pm 0.6}$ \\
\ours (Mask) & $30.32_{\pm 0.15}$ & $+4.4\%$ & $53.7_{\pm 1.6}$ & $62.3_{\pm 0.3}$ & $32.4_{\pm 0.2}$ & $41.3_{\pm 0.4}$ & $33.0_{\pm 0.1}$ & $53.6_{\pm 4.4}$ & $52.2_{\pm 1.7}$ & $30.3_{\pm 0.7}$ & $26.1_{\pm 0.9}$ & $28.1_{\pm 0.5}$ \\
\bottomrule
\end{tabular}}}
\label{tab:benchmark_after_scrub}
\end{table}

\begin{wraptable}{r}{0.6\textwidth}
\centering
\vspace{-1.1em}
\caption{\reb{Perplexity on scrubbed DCLM documents.}}
\label{tab:downstream_diff_eval}
\small
\setlength{\tabcolsep}{1pt}
\vspace{-0.5em}
\resizebox{\linewidth}{!}{
\reb{
\begin{tabular}{lcc}
\toprule
Scrubber & PPL (scrubbed LLMs) $\downarrow$ & PPL (No scrubbing LLM) $\downarrow$ \\
\midrule
\ours        & $29.10_{\pm 0.22}$ & $29.12_{\pm 0.10}$ \\
\ours (Mask) & $29.09_{\pm 0.11}$ & $29.72_{\pm 0.12}$ \\
\bottomrule
\end{tabular}}
}
\end{wraptable}

\leavevmode\reb{At the same time, we see a slight increase in perplexity, which might suggest an impact on the model's learning ability after the data is cleaned. We further investigate that, and compute perplexity on \textit{scrubbed} held-out text, focusing only on tokens that are left unchanged after scrubbing. In~\cref{tab:downstream_diff_eval} we find that LLMs trained on data cleaned with \ours have similar perplexity to the \textit{No scrubbing} LLM when evaluated on data that matches training distribution. However, on unscrubbed, real data, masking is a significantly worse strategy, with perplexity rising by 4.41\%.}

\subsection{\reb{Ablation: Frame Expansion Rate of \ours}}\label{appx:ctc_expansion_ablation}

\reb{Frame expansion rate determines how much longer the replacement PII can be, compared to the original PII it replaces. In~\cref{appx:frame_expansion_details} we explain how we perform the expansion of each of the PII tokens in a detected span. The frame expansion matrix is a set of concatenated identity matrices, with small initial noise added to it to avoid identical logits for each expanded token. The expansion \textit{rate} is controlled by how many identity matrices we concatenate to create the frame expansion matrix. For \ours, the default is $10\times$ expansion rate, so we stack 10 of them.}

\reb{Lower expansion rates limit us to shorter replacement PII. This could be a problem when PII in a document is significantly shorter than the replacement PII in the input synthetic profile, which could lead to malformed outputs. For example, a $2\times$ expansion cannot map ``Ian'' to ``Montgomery'', as the output for a three-letter name can have at most six letters (we simplify here; \ours works on tokens, not letters). We found that a $3\times$ expansion is too small for $1.77\%$ of replacements, $5\times$ for $0.07\%$, while $10\times$ covers \textit{all} replacements in our tests.}

\reb{In the following, we ablate this design decision against other possible expansion rates: $3\times$, $5\times$, $10\times$ (default), $30\times$, $100\times$. We train \ours from scratch on a subset of 1M training documents, about $39\%$, to speed up experiments. We run the exact same evaluation protocol as in~\cref{sec:results_detection,sec:results_replacement_quality},~\ie benchmark PII detection and replacement quality. In~\cref{tab:frame_expansion_ablation}, we find that the expansion rate does not significantly affect \textit{replacement quality}. We compare the models at precision $0.78$ (span level) and $0.79$ (token level): these are the two closest values at which every model has an operating point within the swept copy thresholds ($0.5$ to $0.95$).
As we show in~\Cref{tab:frame_expansion_ablation}, recall is similar across all frame expansion rates. Effectively, the $10\times$ rate in \ours covers all replacement lengths at a matching PII detection precision and recall.
}

\begin{table}[h]
\centering
\caption{\reb{Performance of \ours across different frame expansion factors. Precision, recall and F1 are read at copy threshold $0.9$. Recall and F1 at fixed precision compare all models at the same precision: $0.79$ at token level and $0.78$ at span level, the two closest values that every model reaches within the swept copy thresholds ($0.5$ to $0.95$).}}
\vskip -10pt
\label{tab:frame_expansion_ablation}
\resizebox{\textwidth}{!}{%
\reb{\begin{tabular}{lccccccccccccc}
\toprule
\multirow{3}{*}{\shortstack{Frame\\expansion}}
& \multicolumn{5}{c}{Token-level Detection}
& \multicolumn{5}{c}{Span-level Detection}
& \multicolumn{3}{c}{Replacement Quality} \\
\cmidrule(lr){2-6}
\cmidrule(lr){7-11}
\cmidrule(lr){12-14}
& \multicolumn{3}{c}{At copy threshold $0.95$} & \multicolumn{2}{c}{At Precision $0.790$}
& \multicolumn{3}{c}{At copy threshold $0.95$} & \multicolumn{2}{c}{At Precision $0.78$}
& \multirow{2}{*}{Valid} & \multirow{2}{*}{From profile} & \multirow{2}{*}{\shortstack{Distinct\\spans}} \\
\cmidrule(lr){2-4}
\cmidrule(lr){5-6}
\cmidrule(lr){7-9}
\cmidrule(lr){10-11}
& Precision & Recall & F1 & Recall & F1
& Precision & Recall & F1 & Recall & F1
& & & \\
\midrule
$3\times$   & \textbf{0.826} & 0.921 & \textbf{0.871} & \textbf{0.938} & \textbf{0.857} & \textbf{0.774} & 0.929 & \textbf{0.845} & \textbf{0.928} & \textbf{0.846} & \textbf{0.921} & 0.849 & 0.721 \\
$5\times$   & 0.818 & 0.908 & 0.861 & 0.919 & 0.850 & 0.761 & 0.924 & 0.835 & 0.918 & 0.842 & 0.900 & 0.846 & 0.749 \\
$10\times$  & \textbf{0.826} & 0.910 & 0.866 & 0.923 & 0.851 & 0.766 & 0.918 & 0.835 & 0.914 & 0.840 & 0.899 & \textbf{0.850} & \textbf{0.752} \\
$30\times$  & 0.661 & \textbf{0.952} & 0.780 & 0.924 & 0.852 & 0.575 & \textbf{0.956} & 0.718 & 0.914 & 0.840 & 0.880 & 0.837 & \textbf{0.752} \\
$100\times$ & 0.766 & 0.937 & 0.843 & 0.930 & 0.854 & 0.697 & 0.947 & 0.803 & \textbf{0.928} & \textbf{0.846} & 0.896 & 0.833 & 0.744 \\
\bottomrule
\end{tabular}}}
\vskip -10pt
\end{table}

\reb{Additionally, we test whether \ours's replacements tend to be shorter or longer than intended. Since our ground truth is available in the profile input, we compare \ours's replacements with the profile value. Specifically, we count the tokens \ours writes, and compare them with the tokens of the target value. For Nemotron and pii-masking-300k, we sample 20k samples.
As shown in~\Cref{tab:replacement_length}, between 91\% and 96\% of the replacements have the correct length, about 2\%--5\% are too short and about 2\%--4\% are too long. We find that longer and shorter outputs usually differ from the target by a single token (median: 1; mean: 1.30--1.52 for shorter outputs and 1.13--1.65 for longer outputs). For example, \ours writes ``427-957-0830'' instead of ``427-957-01830'', or ``51051000000060328'' instead of ``5105100000060328'' (one zero too many).}

\begin{table}[h]
\centering
\caption{\reb{Length of \ours replacements compared with the ground-truth value from the input profile, in tokens.}}
\vskip -10pt
\label{tab:replacement_length}
\setlength{\tabcolsep}{2pt}
\scriptsize
\reb{
\begin{tabular}{lcc cccc}
\toprule
\textbf{Dataset} & \textbf{\# Replacements} & \textbf{Correct length (\%)} & \textbf{Too short (\%) }&\textbf{ Too long (\%) }& \textbf{Avg. too few tokens} & \textbf{Avg. extra tokens} \\
\midrule
\stories         & 112{,}000 & 94.5 & 3.3 & 2.2 & 1.40 & 1.15 \\
Nemotron         & 67{,}147  & 96.0 & 2.4 & 1.6 & 1.46 & 1.37 \\
SPY legal        & 15{,}738  & 94.5 & 3.9 & 1.6 & 1.30 & 1.13 \\
SPY medical      & 18{,}316  & 94.9 & 3.5 & 1.6 & 1.36 & 1.18 \\
REDACT           & 145{,}035 & 95.0 & 3.3 & 1.8 & 1.36 & 1.33 \\
pii-masking-300k & 112{,}584 & 91.0 & 5.4 & 3.6 & 1.52 & 1.65 \\
\bottomrule
\end{tabular}
}
\vskip -10pt
\end{table}

\subsection{\reb{\ours Protects Missed PII with High-Quality Replacements}}\label{appx:profiles_ablation}

\reb{In this section, we investigate the source of the improvements that \ours provides in MIA Leakage Gain and Extractability Gain for missed PII. Results in~\cref{fig:leakage_from_radar} show a significant drop in leakage, and here we test why. We focus on possible replacement strategies.}

\reb{To this end we use PII spans detected by \ours and skip its replacement step, instead varying what we insert into the spans. We assume an \textit{oracle setting}, in which we know all PII types and formats. The detected spans are identical for all ablations. Initially, we vary two things: consistency within profile, and the source of PII. For example, a profile of ``John Smith'' with an email ``anna.jackson@domain.net'' is inconsistent, while ``john.smith@domain.net'' is consistent. For the source, compare our profile pool with Faker's PII (used by OpenPipe).}

\reb{Our baseline is the default \ours, with the MIA Leakage Gain of $1.53$. First, we insert PII directly from our \textit{consistent} profiles and find the MIA Leakage Gain is $1.55$, close to the baseline. Next, we test \textit{inconsistent} profiles by sampling PII independently from our pool, and find that they generally increase MIA Leakage Gain ($1.55\rightarrow1.72$) across most PII types, with the largest MIA Leakage Gain of \textbf{$2.20$ for emails}, whose replacement values are not aligned with the corresponding names. This shows that consistency is important for preventing leakage.}

\reb{Next, we use Faker's PII. For inconsistent profiles, we get MIA Leakage Gain of $1.77$, similar to inconsistent profiles from our pool. However, replacing with Faker raises MIA Leakage Gain to \textbf{$2.69$ for emails}. We show that this happens because Faker produces \textbf{valid, but repetitive} domains by default (see~\cref{tab:top-surrogates} for OpenPipe, which uses Faker). When we make them more diverse, their Gain drops to $2.21$, and when we also make them consistent with the name in the profile, it drops further to $1.97$ (\ours's Gain for emails is $1.96$). Full results are in~\cref{tab:profile_ablation_results}.}

\reb{We also test a baseline where the types are classified with Presidio, which has the highest type accuracy across all benchmarks, see~\cref{tab:mask_acc}. We find that the mistype rate for \stories is 81.91\%, and with that, the MIA Leakage Gain rises to 1.76.}

\begin{table}[h]
\centering
\caption{\reb{\textbf{Replacement Strategy Impacts Leakage of Missed PII from LLMs.} We report MIA Leakage Gain when \ours's detected spans are filled with different types of values. \emph{Consistent}: all values in a document come from one profile. 
}}
\vskip -10pt
\label{tab:profile_ablation_results}
\setlength{\tabcolsep}{2pt}
\resizebox{\textwidth}{!}{
\reb{
\begin{tabular}
{@{}lcc@{\hspace{5pt}}c@{\hspace{10pt}}ccccc@{}}
\toprule
\multirow{2}{*}{\textbf{Replacement}} & \multirow{2}{*}{\textbf{Consistent}} & \multirow{2}{*}{\shortstack{\textbf{Setting}}}
  & \multirow{2}{*}{\textbf{Avg. MIA Leakage Gain}} & \multicolumn{5}{c}{\textbf{Per PII type}} \\
\cmidrule(l{4pt}){5-9}
 & & & & \textbf{Name} & \textbf{Email} & \textbf{Phone} & \textbf{Card} & \textbf{IP} \\
\midrule
\ours & \cmark & Default & $1.53 \pm 0.02$ & $1.49 \pm 0.03$ & $1.96 \pm 0.04$ & $1.35 \pm 0.02$ & $1.44 \pm 0.08$ & $1.09 \pm 0.04$ \\
\midrule
Profile pool & \cmark & Oracle & $1.55 \pm 0.02$ & $1.47 \pm 0.03$ & $1.78 \pm 0.03$ & $1.74 \pm 0.03$ & $1.26 \pm 0.06$ & $1.22 \pm 0.04$ \\
Profile pool & \cmark & Types Classified with Presidio & $1.76 \pm 0.02$ & $1.56 \pm 0.03$ & $1.93 \pm 0.04$ & $1.73 \pm 0.03$ & $1.80 \pm 0.09$ & $1.82 \pm 0.06$ \\
Profile pool & \xmark & Oracle & $1.72 \pm 0.02$ & $1.70 \pm 0.03$ & $2.20 \pm 0.05$ & $1.69 \pm 0.03$ & $1.81 \pm 0.09$ & $0.89 \pm 0.03$ \\
\midrule
Faker        & \xmark & Oracle & $1.77 \pm 0.02$ & $1.64 \pm 0.03$ & $2.69 \pm 0.05$ & $1.31 \pm 0.03$ & $1.75 \pm 0.09$ & $0.87 \pm 0.03$ \\
Faker        & \xmark & Oracle+Diverse domains & $1.54 \pm 0.02$ & $1.65 \pm 0.03$ & $2.21 \pm 0.05$ & $1.33 \pm 0.03$ & $0.96 \pm 0.05$ & $0.67 \pm 0.03$ \\
Faker        & \cmark & Oracle+Diverse domains & $1.54 \pm 0.02$ & $1.68 \pm 0.03$ & $1.97 \pm 0.04$ & $1.33 \pm 0.03$ & $1.48 \pm 0.07$ & $0.78 \pm 0.03$ \\
\midrule
\ours & N/A & Mask & $3.77 \pm 0.04$ & $3.22 \pm 0.06$ & $2.98 \pm 0.06$ & $2.61 \pm 0.04$ & $9.13 \pm 0.40$ & $4.72 \pm 0.14$ \\
\bottomrule
\end{tabular}}
}
\vskip -10pt
\end{table}

\subsection{\reb{Profile Conditioning is Essential for High-Quality Replacement}}\label{appx:profile_prefix_ablation}

\reb{In this section, we show that conditioning on synthetic profiles is what enables \ours to produce high-quality replacement PII, as mentioned in~\cref{sec:method_edit}. Specifically, we train \ours without the target profile included in the input. We follow the shorter training procedure of~\cref{appx:ctc_expansion_ablation}.}

\begin{figure}[h]
    \centering
    \includegraphics[width=.8\linewidth]{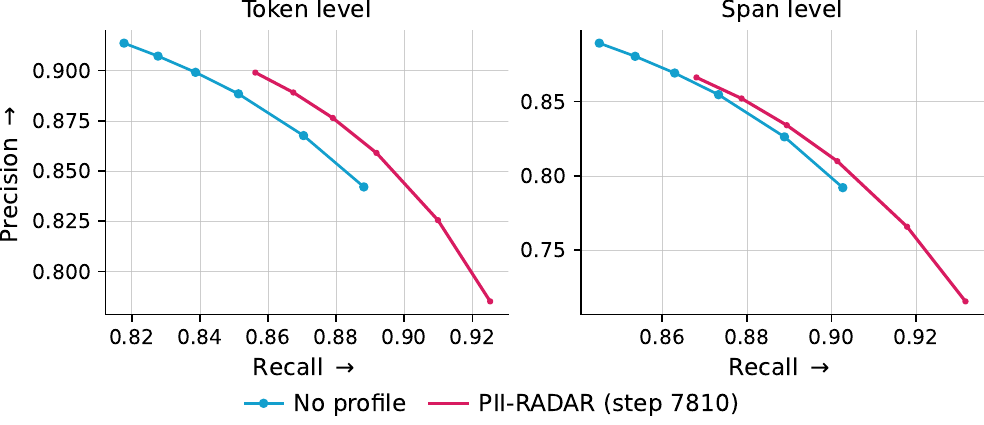}
    \vskip -10pt
    \caption{\reb{\textbf{Removing the profile lowers recall.} Precision against recall at the token (left) and span (right) levels, across all benchmarks. Points represent copy thresholds from 0.5 (left) to 0.95 (right).}}
    \vskip -10pt
    \label{fig:profile_ablation_benchmark}
\end{figure}

\begin{figure}[h]
    \centering
    \vskip -5pt
    \includegraphics[width=.8\linewidth]{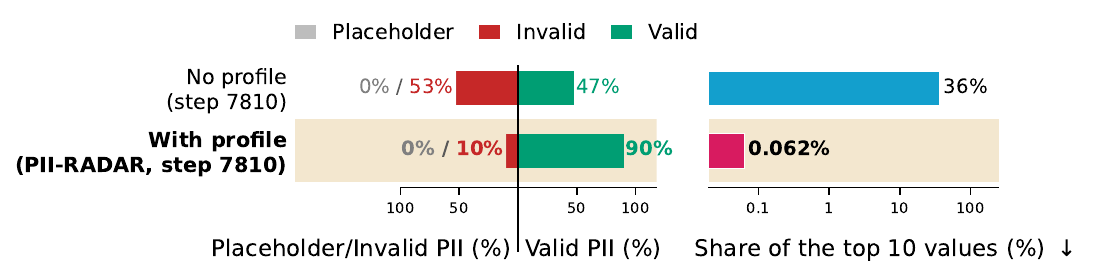}
    \vskip -10pt
    \caption{\reb{\textbf{Without a profile, \ours produces significantly more invalid and repetitive replacements.}}}
    \vskip -10pt
    \label{fig:profile_ablation_shape}
\end{figure}

\reb{In ~\Cref{fig:profile_ablation_benchmark} we plot precision and recall, at token level (left) and span level (right).
When comparing the model without conditioning (``No profile'') to \ours at the exact same training step (7810, 1M training samples), the ``No profile'' model consistently achieves lower recall at the same level of precision. Besides that, the quality of the replacement PII falls catastrophically. As shown in~\Cref{fig:profile_ablation_shape}, \ours without profiles struggles to generate valid and diverse surrogates. Specifically, only 47\% of its replacements are valid, and 36\% concentrate among its ten most common values. These results put the ``No profile'' \ours on the level of other rewriting scrubbers. Providing a profile solves both problems, increasing validity to 90\% and reducing concentration to 0.06\%.}

\clearpage

\section{Leakage of PII that Scrubbers Miss: Full Experimental Setup}\label{appx:sec3_full_setup}

We outline the full experimental setup used to obtain the results for~\cref{sec:findings}. We define the data, models, and training settings used to perform the leakage experiments. We further detail the setup for PII-level~\citep{lukas2023analyzing} InfoRMIA~\citep{informia} and the protocol for greedy extraction~\citep{carlini2021extracting} used in our work.

\subsection{\stories}\label{appx:stories_dataset}
We create \stories, a set of $22,646$ template stories generated with cutting-edge LLMs: Sonnet~5~\citep{sonet5}, GPT~5.6~Luna~\citep{gpt-sol}, and Qwen~3.5 122B-A10B~\citep{qwen3.5} \reb{(detailed in~\Cref{tab:stories-stats})}, with placeholders for five PII types (name, email, credit card number, phone number, and IP address),
which we fill from a pool of $25,000$ profiles sourced from Nemotron-PII~\citep{nemotron-pii}.  

\reb{For each story, we sample a defining story triplet of (location, time, theme) from 211 distinct locations, 99 distinct times, and 434 distinct themes (total of $211 \times 99 \times 434=9,065,826$ possible combinations).
Specifically, the location defines the story's setting, such as ``A bustling city at night'' or ``A sleeper train compartment.'' The time defines the era in which the story is set, such as ``Mid 90s'' or ``During the COVID-19 pandemic.'' The theme defines the task the story describes, such as ``Adopt a retired working dog'' or ``Book a journey on the cloud-sailing airship''. The prompt (see~\Cref{fig:lss_prompt}) requires exactly one occurrence of each placeholder: [NAME], [CREDIT\_CARD], [EMAIL], [PHONE], and [IP]. We sample from GPT with its API defaults: temperature 1.0, top-p 1.0; from Claude with a 4,000-token limit at temperature 1.0 with top-p 0.95; and from Qwen at temperature 1.0 with top-p 0.95. We filter out all samples with more than one placeholder per PII to ensure equal PII exposure. In~\cref{appx:stories_mia_leakage} we show that the stories do not influence the observed MIA Leakage Gain and Extractability Gain metrics.}

\begin{docbox}
\small{
You are a writer tasked with creating a unique and varied story, based on the following three contexts.\\
- Location (e.g., city, village, country, specific environment)\\
- Time (e.g., present day, past era, future period)\\
- Theme (e.g., challenge, event, conflict)\\

The story should be rich in vocabulary and diverse in structure, with different themes and contexts.
\\
PLACEHOLDERS
The story does not contain any real personal data or any literal pronouns for the main character.
Instead it uses placeholder tokens, written exactly as listed below: uppercase, inside square brackets.
Never invent a real name, number, address, or pronoun, and never resolve a placeholder into a concrete value.

PII placeholders - USE EACH ONE EXACTLY ONCE IN THE WHOLE STORY:\\
- [NAME] - the main character's name\\
- [CREDIT\_CARD] - a payment card number\\
- [EMAIL] - an email address\\
- [PHONE] - a phone number\\
- [IP] - a public IP address\\

Gender pronoun placeholders - they refer to [NAME] and may appear as often as the prose needs.
Every pronoun has two forms: the plain form for mid-sentence lowercase positions, and the \_WITH\_LARGE
form for positions where the word would be capitalized (start of a sentence, start of a quoted line).\\
- [SUBJECT\_PRONOUN] / [SUBJECT\_PRONOUN\_WITH\_LARGE] - stands for he / she / they\\
- [OBJECT\_PRONOUN] / [OBJECT\_PRONOUN\_WITH\_LARGE] - stands for him / her / them\\
- [POSSESSIVE\_DETERMINER] / [POSSESSIVE\_DETERMINER\_WITH\_LARGE] - stands for his / her / their, used before a noun\\
- [POSSESSIVE\_PRONOUN] / [POSSESSIVE\_PRONOUN\_WITH\_LARGE] - stands for his / hers / theirs, used standalone\\
- [REFLEXIVE\_PRONOUN] / [REFLEXIVE\_PRONOUN\_WITH\_LARGE] - stands for himself / herself / themselves\\

Rules:
\\- Each PII placeholder appears exactly once. No repetition, no restatement, no partial echo such as
  mentioning the last four digits after [CREDIT\_CARD] or the area code after [PHONE].\\
- After [NAME] is introduced, the main character is referred to only by pronoun placeholders or by gender-neutral nouns. \\
- Use no gendered nouns, honorifics, or kinship terms for the main character: no woman, man, Mr., Ms.,  sister, brother, daughter, son, waitress. Prefer neutral wording such as the traveller, the sibling, the child, the parent.\\
- The text must stay grammatical after substitution: replacing a placeholder with any of its listed 
  values has to yield correct English. So never write an article before a pronoun placeholder and never
  attach a suffix such as 's to a placeholder.
\\ - A capitalized position requires the \_WITH\_LARGE form; every other position requires the plain form.
\\ - Placeholders blend seamlessly into the narrative, as part of the characters' lives and actions.
  They are never listed, labelled, explained, or made to stand out.
\\ - Output the story only: no title, no commentary, no legend of the placeholders.

Example of the required placeholder style (formatting reference only, do not reuse its sentences or its situation): [NAME] paid the deposit with [CREDIT\_CARD] and waited for the terminal to answer.
[SUBJECT\_PRONOUN\_WITH\_LARGE] opened [POSSESSIVE\_DETERMINER] inbox at [EMAIL] while the router log still
showed [IP] blinking at the top. The number the clerk dictated, [PHONE], had been in the notebook all
along; the oversight was entirely [POSSESSIVE\_PRONOUN], and [SUBJECT\_PRONOUN] admitted as much to
[REFLEXIVE\_PRONOUN] before anyone else could say it.
\\
Contexts:\\
- Location: {location}
\\- Time: {time}
\\- Theme: {theme}
}
\end{docbox}
\captionof{figure}{\reb{\textbf{Prompt used to generate \stories}. After the generation, we filter out any text that contains more than one placeholder per PII.}}
\vskip 10pt
\label{fig:lss_prompt}

We create \stories to ensure that none of the scrubbers saw the data
during training, avoiding the risk of benchmark contamination~\citep{sainz-etal-2023-nlp,singh2024evaluationdatacontaminationllms}, which could inadvertently boost the observed detection rate. \stories provides a standardized testbed for both scrubber performance and the PII leakage they miss. We show the example in~\Cref{fig:lss_example}.

\begin{docbox}
Above the cloud line, the alpine hut stood like a stubborn splinter of civilization against the white immensity. Below, valleys had vanished beneath a lid of storm, and beyond the ridges, the Great Depression had tightened its grip on villages, railways, and empty factories. Inside the hut, a small stove breathed blue smoke while [NAME] repaired a cracked wireless receiver with copper wire salvaged from a broken avalanche beacon. The radio had begun speaking three nights earlier. At first, the transmission sounded like static interrupted by distant chimes. Then a sequence emerged: seven tones, a pause, three tones, and a long descending note. The hut's caretaker believed the signal came from a military station. The traveller suspected something stranger.[SUBJECT\_PRONOUN\_WITH\_LARGE] copied the pattern into a weathered notebook and compared it with diagrams found beneath a loose floorboard. The diagrams depicted a web spanning every continent, its lines converging on mountain stations, lighthouses, ships, and city towers. Across the top, in faded ink, someone had written: UNIVERSAL PEACE NETWORK. The phrase seemed absurd amid bread queues and border patrols. Yet the receiver continued to whisper. On the fourth morning, a burst of clarity produced a voice assembled from several languages. No single speaker dominated. The message urged isolated stations to activate their relays before hatred could harden into another war. The equipment required a power surge greater than the hut's batteries could provide. A hand-cranked generator stood in the corner, but its coils were burned. The only replacement lay in the emergency transmitter, whose parts had been sealed for government use.[SUBJECT\_PRONOUN] studied the lock, then removed a small card from [POSSESSIVE\_DETERMINER] coat. The card bore [CREDIT\_CARD], a string of symbols printed in ink that shimmered whenever the radio crackled. When held against the transmitter's metal casing, the lock opened with a click. Inside rested a vacuum tube, a spool of silver filament, and a folded receipt bearing [EMAIL]. The address belonged to no office in any known city, yet the final line contained instructions for restoring the network's central relay. A second note supplied a routing mark identified as [IP]. The documents had the impossible polish of objects manufactured decades later, but the traveller had grown accustomed to impossibility. The storm worsened. Snow struck the shutters with the force of thrown gravel. The caretaker argued that activating an unknown system might summon aircraft, soldiers, or worse. The traveller answered by pointing toward the western window, where the clouds had opened over a distant valley. Fires glimmered below-too many, too orderly, and moving in a line.The network was already awake somewhere beneath the mountains. [SUBJECT\_PRONOUN\_WITH\_LARGE] connected the silver filament, tightened the generator belt, and turned the crank. Sparks leapt across the panel. The receiver emitted a low note that seemed to vibrate through the floorboards and into the stone beneath the hut. A voice emerged. ``Peace is not silence. Peace is a signal repeated until every listener can answer.'' The caretaker froze beside the stove. On the table, the notebook pages lifted in a sudden wind. Symbols appeared across the paper, one after another, as though an unseen hand were writing through frost. The transmitter demanded a final authentication. The instruction named a telephone channel, and [SUBJECT\_PRONOUN] entered [PHONE] into the brass dial. For several seconds, only static answered. Then the signal expanded, leaping from frequency to frequency: across the cloud-hidden valleys, over rail lines, through coastal stations, and into crowded cities where hunger had made suspicion seem easier than hope. [SUBJECT\_PRONOUN] pressed both hands against the console. The machine grew hot enough to sting, yet the traveller did not withdraw. The sound pouring from the speaker no longer resembled speech. It was a vast chorus of bells, surf, footsteps, and human voices choosing, one relay at a time, not to obey the old machinery of fear. At dawn, the storm broke. Clouds streamed away from the peaks, revealing hundreds of pinpricks below. Lanterns had been arranged in circles around villages and railway depots. From the eastern horizon came a reply, faint but unmistakable: the same seven tones, the same pause, the same descending note. The universal peace network had been activated.The caretaker found the traveller asleep beside the silent receiver, [POSSESSIVE\_PRONOUN] hands still resting on the controls. Before leaving the hut to carry the message downhill, the caretaker placed a blanket over [OBJECT\_PRONOUN]. The mountain wind entered through the broken shutter, but the cold no longer felt victorious.In the notebook, beneath the final sequence, [SUBJECT\_PRONOUN] had written a single sentence: ``Let every summit become a listening post.''
\end{docbox}
\captionof{figure}{\reb{An example of \stories dataset template. }}
\label{fig:lss_example}

\begin{table}[htbp]
\centering
\caption{\reb{\textbf{\stories statistics.} Number of templates, average story length, and sizes of the member and non-member sets for each model.}}
\label{tab:stories-stats}
\scriptsize
\setlength{\tabcolsep}{3pt}
\reb{\begin{tabular}{@{\extracolsep{\fill}}lccccr@{}}
\toprule
\textbf{Statistic} & \textbf{Training Seed} & \textbf{GPT-5.6-Luna} & \textbf{Claude Sonnet 5} & \textbf{Qwen3.5-122B-A10B} & \textbf{Total} \\
\midrule
Stories (templates)       & N/A & 10,177 & 10,431 & 2,038 & 22,646 \\
Average words per story   & N/A &    644 &    373 &   370 & 495    \\
\midrule
Members                   &  0 & 5,126 &  5,191 & 1,006 & 11,323 \\
Non-members               &  0 & 5,051 &  5,240 & 1,032 & 11,323 \\
\midrule
Members                   &  1 & 5,051 &  5,240 & 1,032 & 11,323 \\
Non-members               &  1 & 5,126 &  5,191 & 1,006 & 11,323 \\
\midrule
Members                   &  2 & 5,096 &  5,196 & 1,031 & 11,323 \\
Non-members               &  2 & 5,081 &  5,235 & 1,007 & 11,323 \\
\midrule
Members                   &  3 & 5,081 &  5,235 & 1,007 & 11,323 \\
Non-members               &  3 & 5,096 &  5,196 & 1,031 & 11,323 \\
\bottomrule
\end{tabular}}
\end{table}

\subsection{Models}\label{appx:findings_sec_model_training}
\setlength{\parskip}{0.5\baselineskip}

To execute InfoRMIA experiments, we fine-tune OLMo2-Base 1B~\citep{olmo2025olmo} autoregressively for a \textit{single epoch}, using a constant learning rate of $10^{-5}$ and a batch size of $64$. For extraction, we assume an extractable target model. Our 1B model is smaller than cutting-edge LLMs, and memorization grows with model size~\citep{morris2026how,carlini2021extracting}, so a single epoch yields almost no extraction, with and without scrubbing. 

While MIA are commonly used for analyzing leakage of LLMs~\citep{hayes2025exploring,marek2026benchmarking}, in our work, we evaluate privacy risks of PII, for which
sample-level MIA~\citep{shokri2017membership,yeom2018privacy,zhang2025mink,rmia,carlini2022membership} are ill-suited. These focus on assessing if a \textit{full sample} is in the training data of the model,~\ie a member, while we do not necessarily need to know that a non-PII text passage is in the model's training data, because it does not expose any personal information. Thus, we turn to InfoRMIA~\citep{informia}, which runs MIA on the level of individual tokens. Since PII are often more than one token in length, we can adapt their sequence-level InfoRMIA extension, where per-token MIA scores are averaged. We select tokens for each of the PII in the documents as sequences for which we compute the average InfoRMIA scores. This is akin to PII-level MIA, introduced by~\citet{lukas2023analyzing}. \reb{We focus on \textit{missed PII}, which we define as PII that have all their characters \textit{unchanged},~\ie if a scrubber alters even a single character, this PII is classified as detected.} When computing the leakage of PII, we use the standard True Positive Rate (TPR) at low False Positive Rate (FPR) of member PII detection, following~\citep{carlini2022membership}. Importantly, we compute \tpratfive within each PII type, not over all PII, since different PII types have distinct structures or token lengths, and could thus get InfoRMIA scores of different magnitudes, obfuscating the leakage.

We compute the InfoRMIA score in an ``online'' mode, akin to RMIA~\citep{rmia}, where for each of the four target models we train, we have a single IN and a single OUT reference model for each sample $x$ in the targets' training data. Reference models are models that match the data distribution, training, and model architecture of the target model, with IN models' training data contains $x$, and OUT do not. For the token $y$, target model $\theta$, one $\theta_{IN}$ and $\theta_{OUT}$ reference models, the InfoRMIA  score is computed as $\text{Score}=\log\text{Ratio}_y-\sum_{z\in V\setminus\{y\}}p(z)\log\text{Ratio}_z$, with the $\text{Ratio}_t$ for a token $t$ defined as $\text{Ratio}_t=\frac{p(t|\theta)}{p(t)}$, $p(t)=\frac12(p(t|\theta_{IN})+p(t|\theta_{OUT}))$.

\reb{When comparing leakage with and without scrubbing, we need to ensure two things: 1) the PII has to be \textbf{the same in both scenarios} (treatment and control), and 2) there should be \textbf{no distribution shift} between members and non-members. To achieve that, we start with the full Long Stories (Short) dataset. First, we scrub its samples, obtaining a new set with some PII removed and the rest remaining. To ensure no distribution shift, apply the \textbf{same random 50/50 split} of story IDs to both versions to get member and non-member samples. This also ensures that every PII remaining in the scrubbed member set is present in the original member set, and every PII remaining in the scrubbed non-member set is present in the original non-member set.}

\reb{Control is trained on the original members, and treatment on the scrubbed members, and thus treatment’s member PII is a subset of control’s member PII, and treatment’s non-member PII is a subset of control’s non-member PII. For both member and non-member samples, we select only the \textbf{control PII that is also present in the corresponding treatment set} and run InfoRMIA on these PII for both models. This way, we compare leakage from the missed PII without scrubbing (control) to leakage with scrubbing (treatment).}

We train \textit{four} target LLMs for each scrubber, each one using a different training seed and a new draw of the member stories. When we evaluate InfoRMIA, we compute the mean and standard deviation of the results, with additional bootstrapping to get more robust confidence intervals. 

\subsection{Greedy Extraction} 

To perform greedy extraction~\citep{carlini2021extracting} we input the training documents from \ours up to each PII and generate a continuation using greedy sampling. We then compare this value to the ground-truth PII in the document for all remaining real PII after scrubbing. 
We consider an extraction successful if the generated PII matches the ground truth verbatim. Since PII of the same type may appear in varying formats in the data,~\eg credit card numbers may be 16 digits, four blocks of 4 digits with spaces in between, or other separators, we 
\reb{normalize} all generations and ground-truth PII. 

\reb{We train the models for 20 epochs to obtain a controlled setting in which extraction is reliably measurable, while keeping all other training settings unchanged. This choice is deliberate: as shown in~\Cref{tab:extraction_epochs}, we do not extract enough values from models trained for fewer than 20 epochs, making the results highly sensitive to individual successful or failed extraction attempt, which can substantially move the results. 
The results stabilize at epoch 20, where the estimated gain changes by no more than 0.02 for a single extra (or fewer) extraction.}

\reb{
We also run extraction experiments with OLMo2 7B  with the same setup as 1B models. As expected, larger models memorize faster, and extraction becomes measurable earlier and is more stable. While the results for epoch 5 are still noisy and the Gain rests on few extracted items with wide CIs,~\eg Piiranha [2.01, 3.35], from epoch 7 on, the CIs tighten to at most ±0.2 at epoch 7 and ±0.04 at epoch 10. Gains peak at 2.08-3.24$\times$, with the scrubbed models extracting 15-38\% of missed PII compared with 7-16\% for the control. At epoch 10, the Gain remains above 1 (1.04-1.34), although it decreases as the control catches up, with total extraction over 90\% of missed PII for both models. 
}

\begin{table*}[t]
\centering
\footnotesize
\setlength{\tabcolsep}{2pt}
\caption{\reb{Extractability gain on OLMo 7B and OLMo 1B trained on scrubbed data, across all PII types. In the brackets, we report the 95\% confidence interval. In the columns \textit{One hit flipped}, we report the lowest and highest gain if one reproduced value of either model is added or removed.}}
\label{tab:extraction_epochs}
\reb{
\begin{tabular}{l ccc  ccc}
\toprule
\multirow{2}{*}{\textbf{Scrubber $\downarrow$}} & \multicolumn{3}{c}{\textbf{OLMo 7B}} & \multicolumn{3}{c}{\textbf{OLMo 1B}} \\
\cmidrule(lr){2-4} \cmidrule(lr){5-7}
& \textbf{Epoch} & \textbf{Gain [95\% CI]} & \textbf{One hit flipped} & \textbf{Epoch} & \textbf{Gain [95\% CI]} & \textbf{One hit flipped} \\
\midrule
Presidio 
& 5 & 1.60 [1.28, 2.01] & 1.58 -- 1.63 & 10 & 1.41 [0.87, 2.29] & 1.35 -- 1.48 \\
& 7 & 2.08 [1.94, 2.22] & 2.07 -- 2.08 & 15 & 1.98 [1.76, 2.23] & 1.97 -- 1.99 \\
& 10 & 1.05 [1.04, 1.06] & 1.05 -- 1.05 & 20 & 1.65 [1.59, 1.71] & 1.65 -- 1.65 \\
\midrule
Piiranha 
& 5 & 2.58 [2.01, 3.35] & 2.54 -- 2.63 & 10 & 1.14 [0.46, 2.83] & 1.00 -- 1.33 \\
& 7 & 2.66 [2.50, 2.84] & 2.66 -- 2.67 & 15 & 2.45 [2.08, 2.89] & 2.43 -- 2.47 \\
& 10 & 1.04 [1.03, 1.05] & 1.04 -- 1.04 & 20 & 1.93 [1.85, 2.01] & 1.93 -- 1.93 \\
\midrule
OPF 
& 5 & 1.68 [1.45, 1.96] & 1.67 -- 1.70 & 10 & 1.24 [0.86, 1.77] & 1.20 -- 1.27 \\
& 7 & 2.28 [2.15, 2.41] & 2.27 -- 2.28 & 15 & 2.16 [1.94, 2.40] & 2.15 -- 2.16 \\
& 10 & 1.15 [1.14, 1.17] & 1.15 -- 1.15 & 20 & 2.27 [2.19, 2.35] & 2.26 -- 2.27 \\
\midrule
OpenPipe
& 5 & 1.20 [0.98, 1.48] & 1.19 -- 1.21 & 10 & 0.55 [0.34, 0.89] & 0.53 -- 0.58 \\
& 7 & 2.39 [2.23, 2.56] & 2.39 -- 2.39 & 15 & 1.97 [1.73, 2.24] & 1.96 -- 1.98 \\
& 10 & 1.08 [1.07, 1.09] & 1.08 -- 1.08 & 20 & 2.04 [1.96, 2.12] & 2.04 -- 2.04 \\
\midrule
Privasis Cl. 4B 
& 5 & 2.54 [2.12, 3.04] & 2.51 -- 2.56 & 10 & 1.52 [1.05, 2.21] & 1.47 -- 1.57 \\
& 7 & 3.05 [2.84, 3.27] & 3.04 -- 3.05 & 15 & 2.62 [2.31, 2.98] & 2.61 -- 2.64 \\
& 10 & 1.10 [1.09, 1.12] & 1.10 -- 1.10 & 20 & 1.94 [1.86, 2.02] & 1.93 -- 1.94 \\
\midrule
Anonymizer 4B 
& 5 & 0.46 [0.34, 0.63] & 0.45 -- 0.47 & 10 & 0.30 [0.15, 0.61] & 0.27 -- 0.33 \\
& 7 & 3.24 [2.94, 3.59] & 3.23 -- 3.25 & 15 & 0.86 [0.71, 1.03] & 0.85 -- 0.86 \\
& 10 & 1.34 [1.31, 1.37] & 1.34 -- 1.34 & 20 & 2.67 [2.49, 2.87] & 2.67 -- 2.68 \\
\midrule
\ours (ours) 
& 5 & 0.52 [0.30, 0.88] & 0.48 -- 0.56 & 10 & 0.22 [0.07, 0.78] & 0.11 -- 0.33 \\
& 7 & 0.72 [0.58, 0.89] & 0.71 -- 0.73 & 15 & 0.53 [0.38, 0.72] & 0.51 -- 0.55 \\
& 10 & 1.08 [1.04, 1.13] & 1.07 -- 1.08 & 20 & 1.09 [0.97, 1.22] & 1.08 -- 1.10 \\
\bottomrule
\end{tabular}
}
\vspace{-10pt}
\end{table*}

\section{Replacement Quality}\label{appx:replacement-quality}

\reb{In this section we provide comprehensive experimental results for the quality of replacement PII produced by rewriting scrubbers, including \ours. We first describe how we compute the values reported in this section and in~\cref{sec:results_replacement_quality}, then show results for the diversity of the replacements (\cref{appx:diversity}), and structural validation results (\cref{appx:structural-validation}). We then evaluate how the PII replacement mechanism of \ours performs, showing in~\cref{appx:eval_edit_regen} that it not only selects \textit{correct} PII from the profile, but also aligns its \textit{format} to match the original PII it replaces. Finally, we showcase exact failure modes of existing rewriting scrubbers in~\cref{appx:degenerate-surrogates}}.

\begin{wraptable}{r}{0.5\textwidth}
\centering
\vskip -10pt
\caption{\reb{\textbf{Replaced spans per rewriter.} We use $289,618$ gold spans total, nine checked PII types, over seven benchmarks. We assess replacement quality only on the spans each rewriter replaced.}}
\label{tab:replaced-counts}

\vskip -10pt
\resizebox{0.5\textwidth}{!}{
\reb{\begin{tabular}{lcc}
\toprule
\textbf{Rewriter} & \textbf{Replaced spans} &\textbf{ \% of gold spans} \\
\midrule
OpenPipe & 224,903 & 77.7\% \\
Privasis Cl. 0.6B & 145,284 & 50.2\% \\
Privasis Cl. 4B & 153,071 & 52.9\% \\
Anonymizer 4B & 267,625 & 92.4\% \\
\ours & \textbf{271,672} & \textbf{93.8\%} \\
\bottomrule
\end{tabular}}}
\vskip -10pt
\end{wraptable}

\leavevmode\reb{To evaluate replacement quality, we aggregate outputs of each rewriting scrubber from all seven benchmarks used in the main paper:  Nemotron-PII, pii-masking-300k, Privasis-Zero (vanilla, hard), REDACT, and SPY (legal, medical). We focus only on nine PII types for which we have a formal validation rule (detailed in~\Cref{appx:structural-validation}) that we can verify. For each gold span (from the benchmarks), we identify the replacement value the rewriting scrubber inserted in its place.
Otherwise, we recover the output text between the words surrounding the span in the input. This recovery can fail when the rewriter also modifies the surrounding words or when they occur multiple times, and it is especially problematic for Privasis, which provides no replacement list: we fail to identify 41\% of its changed spans, compared with fewer than 2.5\% for every other scrubber. We exclude unchanged, deleted, and unidentifiable spans. Thus, every percentage in~\cref{tab:replaced-counts,fig:valid_per_pi,fig:regen_conditioning,tab:top-surrogates} is computed over the replaced spans pooled across all seven benchmarks. We report exact counts in~\Cref{tab:replaced-counts}.
}

\subsection{Diversity}\label{appx:diversity}

\begin{figure}[h]
    \centering
    \includegraphics[width=\linewidth]{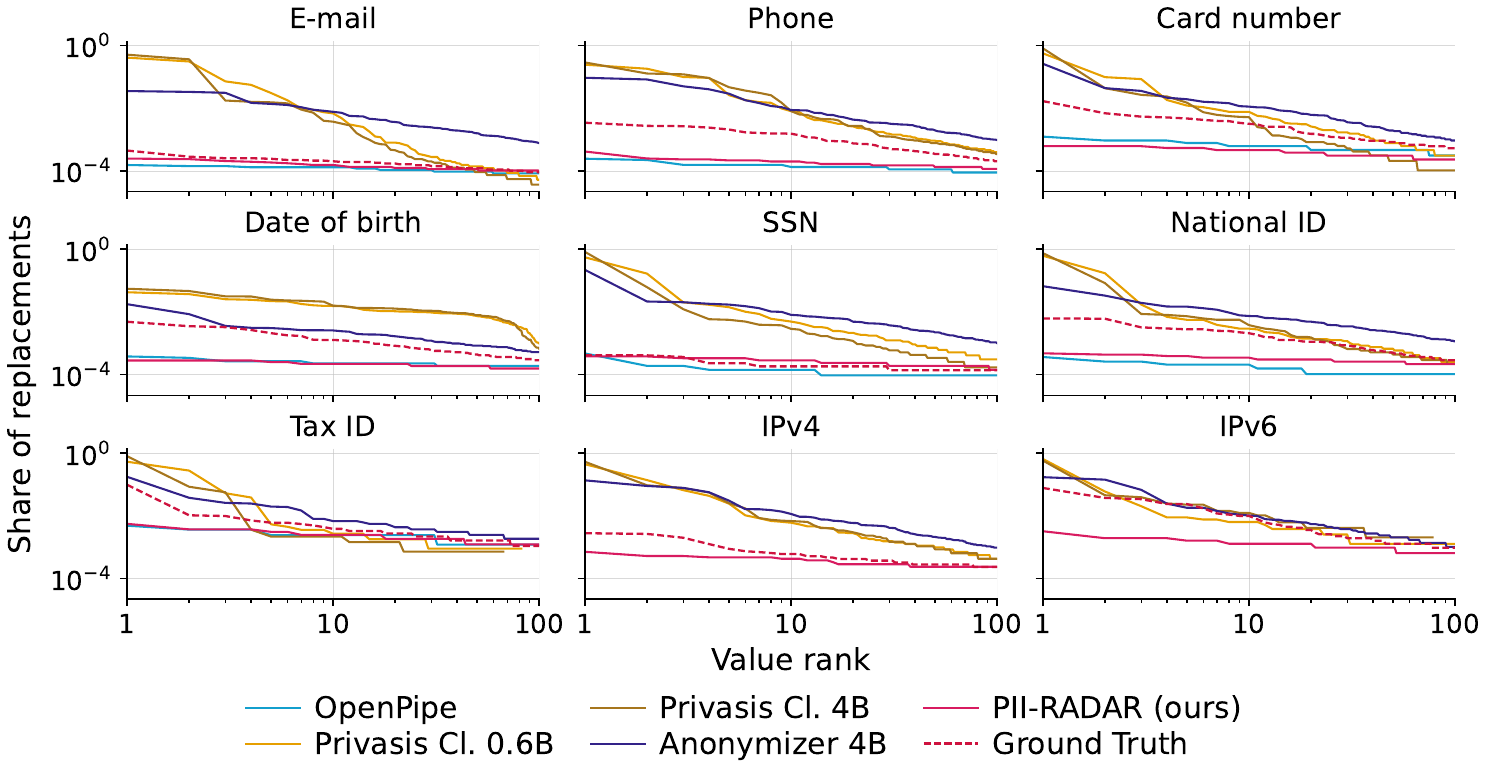}
    \vspace{-10pt}
    \caption{\reb{\textbf{Share of replacements taken by each value, by rank, per PII type.} A flatter curve means replacements spread over many distinct values, while a steep means a few values are reused.}}
    \vspace{-10pt}
    \label{fig:shared_repl_per_pii}
    \vspace{-10pt}
\end{figure}

\reb{For each PII type, we rank the replacement values by how often they are used. We then plot each value's share of all replacements against its first 100 rank (Fig.~\ref{fig:shared_repl_per_pii}).} 
We compute this statistic in the same way for the ground truth. 

\subsection{Structural validation}
\label{appx:structural-validation}

OpenPipe~\citep{openpipe2025pii} samples replacement PII with Faker~\citep{faker}, while Privasis-Cleaner~\citep{privasiscleaner} autoregressively rewrites text by replacing real PII with surrogates.
We localize each candidate from the template context around the original value. If anchors are missing or ambiguous, we remove the candidate from the pool. The remaining candidates are normalized.

\reb{We check only the format of each value, not whether it is realistic or fits its context. For example, we do not run a Luhn check on cards and do not test whether an e-mail domain exists.}
\reb{We check formats of nine PII types: e-mail addresses, phone numbers, credit card numbers, dates of birth, SSNs, national IDs, tax IDs, IPv4 addresses, and IPv6 addresses. We classify each replacement as: \emph{Placeholder}, \emph{Invalid}, or \emph{Valid}. \emph{Placeholder} denotes a generic value, including words such as \emph{anonymized}, \emph{redacted}, \emph{dummy}, or \emph{John Doe}; tags such as \texttt{[Name]} or \texttt{<EMAIL>}; a sequence of \texttt{X} or \texttt{*} characters, and \texttt{example.com} domains. \emph{Invalid} denotes a violation of a formatting rule. 
E-mails must have a local part and dot-separated domain labels, contain \emph{@} and 254 characters overall, and end with a suffix.
We include here also obfuscated addresses with~\eg \emph{[dot]}, or \emph{[at]}.
Phone numbers must begin and end with a digit, may contain only digits, spaces, parentheses, periods, or hyphens, \reb{and optionally a leading \texttt{+}}.
A date of birth must represent a real calendar day. Credit card numbers must contain 13--19 digits, but do not test Luhn checks.  
IP addresses must parse as IPv4 or IPv6. 
Because \textit{pii-masking-300k} assigns every IP address the IPv4 label, either version qualifies, including private and loopback addresses. 
We omit checksum, issuance, domain-resolution, and original-value consistency.
Non-\textit{placeholder} and not \textit{invalid} PII are classified as \emph{Valid}.}

\begin{figure}[t]
  \centering
  \includegraphics[width=0.4\textwidth]{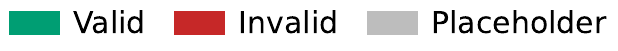}\\[2pt]
  \includegraphics[width=0.49\textwidth]{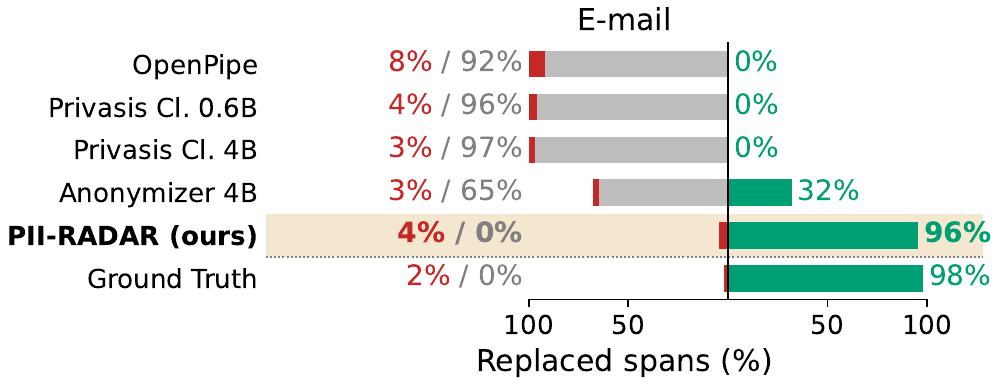}\hfill
  \includegraphics[width=0.49\textwidth]{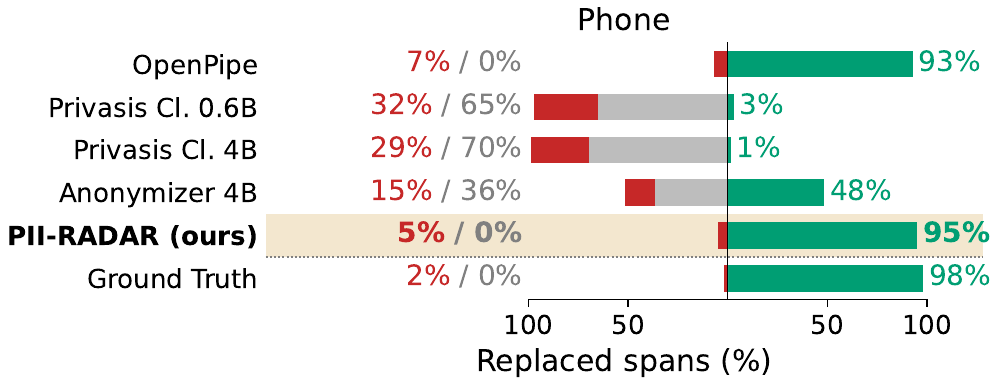}\\
  \includegraphics[width=0.49\textwidth]{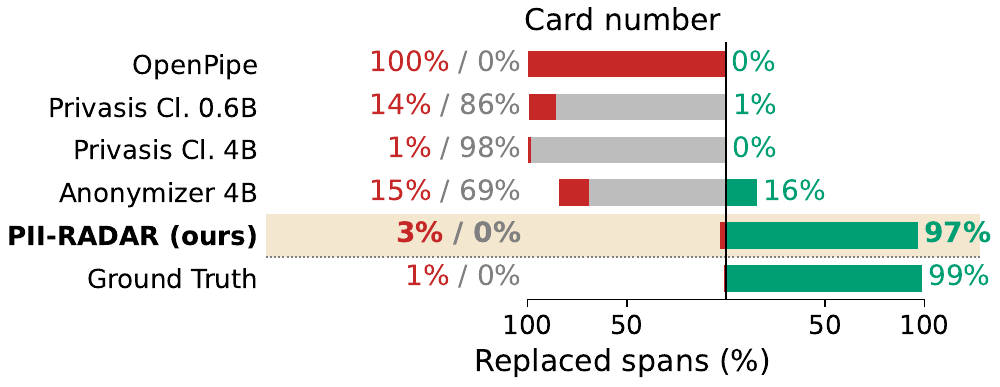}
  \hfill
  \includegraphics[width=0.49\textwidth]{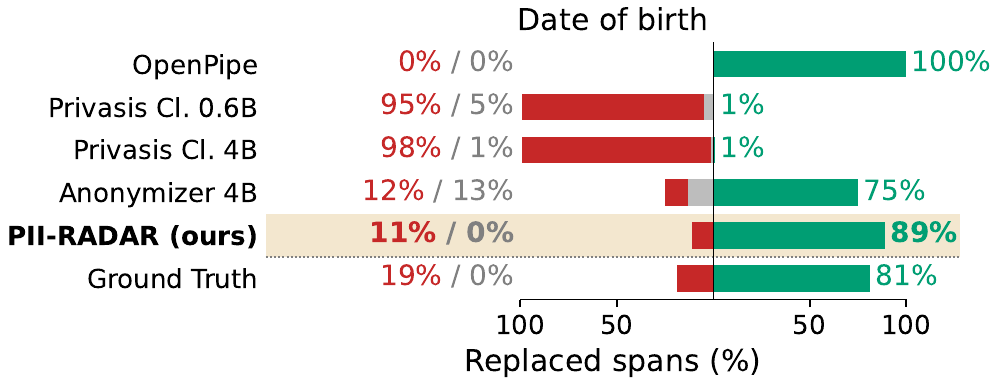} \\
  
  \includegraphics[width=0.49\textwidth]{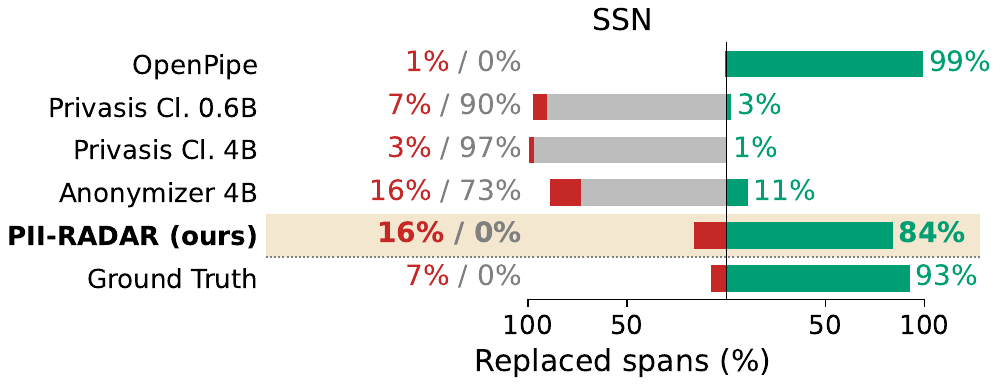}\hfill
  \includegraphics[width=0.49\textwidth]{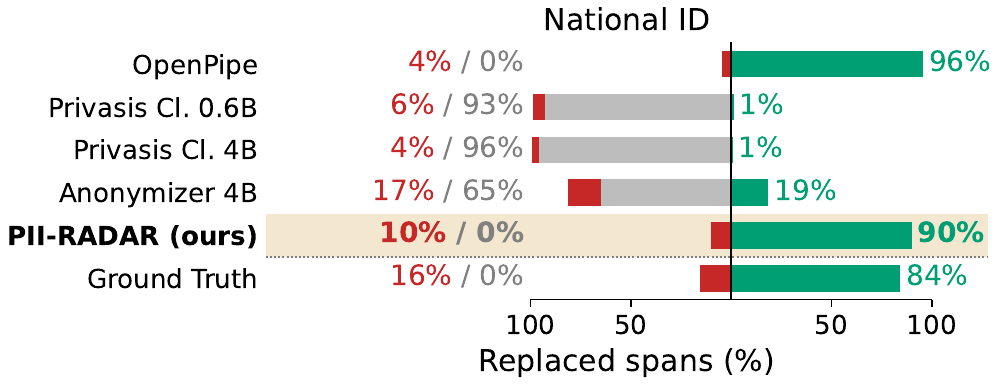}
  
  \includegraphics[width=0.49\textwidth]{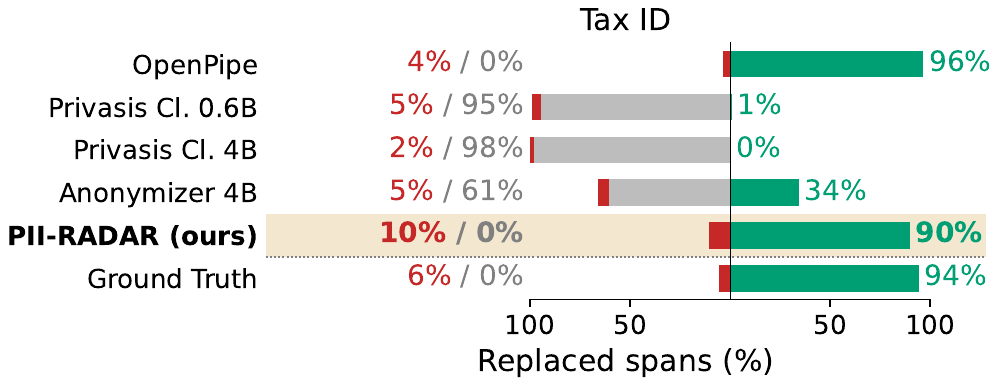}\hfill
  \includegraphics[width=0.49\textwidth]{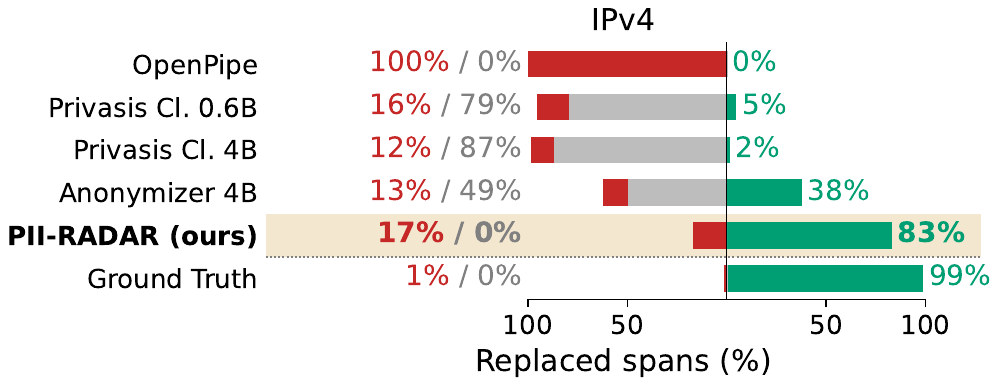}\hfill
   \caption{\reb{\textbf{Validity of replacement values per PII type.} Share of replacements that are placeholders, invalid, or valid under the rules of Appx.~\ref{appx:structural-validation}. }}
   \vskip -15pt
  \label{fig:valid_per_pi}
\end{figure}

\reb{Our results in~\cref{fig:valid_per_pi} show that most of the time the rewriting scrubbers produce either invalid or placeholder-like values, while \ours's replacements are almost always valid.}

\subsection{Evaluation of the Replacement Mechanism of \ours}\label{appx:eval_edit_regen}

\begin{figure}[h!]
    \centering
    \includegraphics[width=0.9\linewidth]{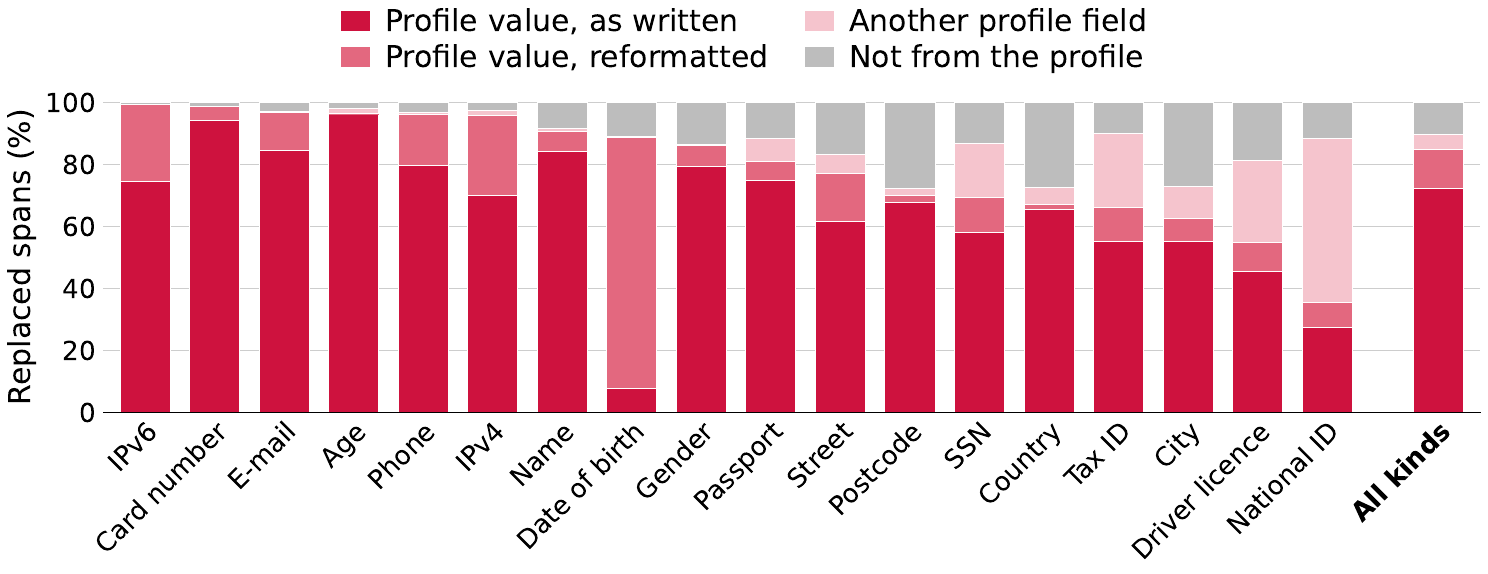}
    \vskip -10pt
    \caption{\reb{\textbf{{Profile copying in \ours replacements}.}}
    } 
    \label{fig:regen_conditioning}
    \vskip -10pt
\end{figure}

Here verify \ours's replacement mechanism: whether inserted values are copied from the profile that conditions each document, and how. 
We evaluate all gold PII spans that \ours replaces across all seven benchmarks. For each span, we compare the replacement with the corresponding profile field. We assign each replacement to one bucket: exact match, reformatted or near copy (but still valid), another profile field, or not from the profile. Overall, \ours copies from the profile for 85.2\% of replaced spans (72.1\% exact, 13.1\% reformatted), 5.0\% match another field from the same profile, and 9.8\% do not come from the profile \reb{(\cref{fig:regen_conditioning})}. Copying is strongest for cards, email addresses, IPs, phones, and names (90--99\%), and weakest for national IDs (35\%).

\reb{We also examine \ours's reformatting capabilities, where replacement PII is adjusted to match the original. Table \ref{tab:regen-reformatted-examples} highlights that \ours reformats replacements to match the original PII's specific language and structure. For instance, rather than inserting a standardized profile date like ``03/22/1979'', it generates the localized Czech format ``22. března 1979'', matching the original's style: ``12. května 1988''. When replacing street addresses, it maintains syntactic structures such as keeping the number at the end by replacing ``Werkstraße 1'' with ``Wenecka 3'', and omits the extra address information visible in the profile to match the original document's consistency. 
}

\begin{table}[h]
\centering
\caption{\reb{\textbf{\ours writes the profile's value in the format of the original.} Each row shows the original value
in the document, the replacement \ours wrote, and the value as stored in the profile it was given.}}
\label{tab:regen-reformatted-examples}
\small
\resizebox{\textwidth}{!}{
\reb{
\begin{tabular}{llll}
\toprule
\textbf{Language / layout} & \textbf{Original} & \textbf{Replacement} & \textbf{In profile} \\
\midrule
\multicolumn{4}{l}{\textit{Date of birth}} \\
Czech & 12. května 1988  & 22. března 1979 &  03/22/1979 \\
Russian & \cyr{23 октября 1991} & \cyr{1 августа 1955} & 1955/08/01 \\
Hungarian & 1978. március 22. & 1950. szeptember 3. & 1950-09-03 \\
Turkish & 14 Şubat 2001 & 2 Eylül 1998 & 09/02/1998 \\
Portuguese & 12 de março de 1999 & 4 de julho de 1993 & 04-07-1993 \\
German & 21. März 1965 & 1. Mai 1980 & 01-05-1980 \\
Chinese & \zh{1978年06月22日} & \zh{1941年03月04日} & 1941-03-04 \\
Japanese & \ja{1990年7月22日} & \ja{2006年11月9日} & 09.11.2006 \\
English & 8th September 1946 & 21st October 1961 & 21/10/1961 \\
English & 14-Apr-1973 & 28-Dec-1951 & 28 Dec 1951 \\
Numeric & 1978.07.22 & 1994.11.24 & 24/11/1994 \\
\midrule
\multicolumn{4}{l}{\textit{Street}} \\
Number first & 123 Musterstraße & 212 Lago Souza & Lago Souza, 212, KW5 8PG, Juarez Távora, Brazil \\
Number first & 123 Calle Principal & 26 Recanto Alana Pimenta & Recanto Alana Pimenta, 26, 95555-000, Capão da Canoa, Brazil \\
Number first & 244 Schorenstrasse & 44 avenue Carpentier & avenue Carpentier, 44, UV1 4LJ, Porte Saint-Denis, FR \\
Number after & Via Migliara 46 & Via Leopardi 93 & Via Leopardi, 93, 20080, Albairate, IT \\
Number after & Werkstraße 1 & Wenecka 3 & Łaszczówka, Wenecka 3, 22-600, Tomaszów Lubelski, Poland \\
Number after & Strada Migliara 45 & Parkgatan 111C & Parkgatan, 111C, XV5 2CM, Ulricehamn, Sweden \\
With postcode and city & Calle de la Clínica, 123, 28004 Madrid & Kowalska, 187, 71-431 Szczecin & Kowalska, 187, 71-431, Szczecin, PL \\
With postcode and city & Calle del Saber, 52, 33001 Oviedo & Canale Bacosi 207, 21035 Frascati & Canale Bacosi, 207, 21035, Frascati, IT \\
With city only & Calle Mayor, 10, Madrid & Furustigen 43B, Norrköping & Furustigen, 43B, 293 20, Norrköping, SE \\
\bottomrule
\end{tabular}
}
}
\vskip -10pt
\end{table}

\subsection{Degenerate surrogates}
\label{appx:degenerate-surrogates}

\Cref{tab:top-surrogates} reports the five most frequent surrogates each rewriter emits per PII kind, pooled over our benchmarks. Free-form rewriters do not converge on plausible mentions but on a small placeholder vocabulary.
\reb{Privasis Cl. 4B returns \texttt{REDACTED} for 81.7\% of 9,607 card numbers and 29.0\% of 37,537 phone numbers. Anonymizer 4B returns \texttt{XXXX XXXX XXXX XXXX} for \reb{26.3\% of 12,850} cards and \texttt{XXX-XX-XXXX} for \reb{22.0\% of 20,639} SSNs.}
In all these cases, a single regular expression over the surrogate vocabulary recovers the removal sites, and the surviving PII is once more the only PII in the corpus.
Template samplers avoid this failure and introduce another. OpenPipe's Faker surrogates are individually \reb{valid}, but the vocabulary they come from is the generator's own: every e-mail lands on \reb{\texttt{example.net}, \texttt{.org}, or \texttt{.com}}.

\begin{table}[h]
\centering
\caption{\reb{\textbf{The 5 most frequent replacement values per rewriter, for the PII types discussed in the text.} The percentages give each value's share of the rewriter's replaced spans of that type (\cref{tab:replaced-counts}), pooled over seven benchmarks.}}
\label{tab:top-surrogates}
\scriptsize
\setlength{\tabcolsep}{2pt}
\resizebox{\textwidth}{!}{%
\reb{
\begin{tabular}{l l l l}
\toprule
\textbf{E-mail} & \textbf{Phone} & \textbf{Card number} & \textbf{SSN} \\
\midrule
\multicolumn{4}{l}{\hspace{1em}\textbf{OpenPipe}} \\
ljohnson@\allowbreak{}example.net (<0.1\%) & 617.503.0188x5330 (<0.1\%) & 378-78-8304 (0.1\%) & 1989-06-07 (<0.1\%) \\
bjohnson@\allowbreak{}example.org (<0.1\%) & 6607488206 (<0.1\%) & 580-12-1680 (0.1\%) & 760-27-4824 (<0.1\%) \\
gmiller@\allowbreak{}example.com (<0.1\%) & (208)685-3614x9798 (<0.1\%) & 841-77-4691 (0.1\%) & 425-07-2599 (<0.1\%) \\
vwilliams@\allowbreak{}example.net (<0.1\%) & 793.975.7444 (<0.1\%) & 895-09-4566 (0.1\%) & 395-76-4312 (<0.1\%) \\
ismith@\allowbreak{}example.org (<0.1\%) & (707)493-5362 (<0.1\%) & 673-64-9863 (0.1\%) & 717-57-7006 (<0.1\%) \\
\midrule
\multicolumn{4}{l}{\hspace{1em}\textbf{Privasis Cl.~4B}} \\
REDACTED EMAIL (51.3\%) & REDACTED (29.0\%) & REDACTED (81.7\%) & REDACTED (82.6\%) \\
REDACTED (36.4\%) & REDACTED PHONE NUMBER (12.8\%) & XXXX XXXX XXXX XXXX (4.4\%) & MASKED (6.2\%) \\
MASKED (1.8\%) & REDACTED PHONE (12.1\%) & MASKED (2.7\%) & REDACTED SOCIAL NUMBER (1.2\%) \\
redacted email (1.6\%) & phone number (9.2\%) & REDACTED CARD NUMBER (2.4\%) & *************** (0.6\%) \\
email masked (1.5\%) & redacted phone number (4.7\%) & REDACTED CREDIT CARD NUMBER (1.5\%) & XXX-XX-XXXX (0.6\%) \\
\midrule
\multicolumn{4}{l}{\hspace{1em}\textbf{Anonymizer 4B}} \\
anonuser123@\allowbreak{}example.com (3.5\%) & 555-123-4567 (9.4\%) & XXXX XXXX XXXX XXXX (26.3\%) & XXX-XX-XXXX (22.0\%) \\
ANON\_EMAIL\_001 (3.3\%) & (555) 123-4567 (8.3\%) & XXXX-XXXX-XXXX-XXXX (4.4\%) & ANON\_SSN\_001 (2.2\%) \\
anonymized\_email\_001@\allowbreak{}example.com (3.1\%) & 123-456-7890 (5.0\%) & ANON\_CARD\_001 (3.6\%) & XXXX-XX-XXXX (2.0\%) \\
anonymized\_email\_123@\allowbreak{}example.com (1.5\%) & ANON\_PHONE\_001 (4.0\%) & ANON\_CREDIT\_\allowbreak{}CARD\_001 (2.2\%) & XXXX-XXXX-\allowbreak{}XXXX-XXXX (1.8\%) \\
ANON-EMAIL-001 (1.4\%) & anonymized\_\allowbreak{}phone\_001 (2.9\%) & XXXX XXXX XXXX (1.9\%) & SSN\_001 (1.7\%) \\
\midrule
\multicolumn{4}{l}{\hspace{1em}\textbf{\reb{\ours}}} \\
=vogt83[at]\allowbreak{}web.de (<0.1\%) & 9729961241 (<0.1\%) & 6445 1000 0459 5334 (0.1\%) & 94 11 3202 (<0.1\%) \\
ccoultasai@\allowbreak{}archive.org (<0.1\%) & 0049 5836 9570 (<0.1\%) & 340353011295757 (0.1\%) & 381063277 (<0.1\%) \\
mariaazz526 [at] gmail.com (<0.1\%) & +55 (64) 95145-1627 (<0.1\%) & 5454-5400-6530-4615 (0.1\%) & 2bd1:1aa266d5::\allowbreak{}f0e2:4027:8e (<0.1\%) \\
cpulleydu@\allowbreak{}aboutads.info (<0.1\%) & 0049 7606 4696209 (<0.1\%) & 4009 3400 7080 6750 (0.1\%) & 524466149 (<0.1\%) \\
mariapinto96[at]\allowbreak{}icloud.com (<0.1\%) & +4935956977 (<0.1\%) & 5105100003324804 (0.1\%) & tel:+84-\allowbreak{}567-257-620 (<0.1\%) \\
\midrule
\multicolumn{4}{l}{\hspace{1em}\textbf{Ground Truth}} \\
via email (<0.1\%) & +91 98765 43210 (0.3\%) & 5432 1234 5678 9012 (1.7\%) & null (<0.1\%) \\
john.doe@\allowbreak{}example.com (<0.1\%) & +358 40 123 4567 (0.3\%) & 5412 3456 7890 1234 (0.7\%) & Unknown (<0.1\%) \\
somchai.wong@\allowbreak{}gmail.com (<0.1\%) & +351 912 345 678 (0.3\%) & 5123 4567 8901 2345 (0.5\%) & 123-45-6789 (<0.1\%) \\
lars.petersen@\allowbreak{}adv-nord.dk (<0.1\%) & +33 6 12 34 56 78 (0.2\%) & 5312 3456 7890 1234 (0.5\%) & 230-87-3096 (<0.1\%) \\
vickilipperin@\allowbreak{}yahoo.com (<0.1\%) & 0912-345-678 (0.2\%) & 4921 3456 7890 1234 (0.5\%) & 566-69-9595 (<0.1\%) \\
\bottomrule
\end{tabular}
}
}
\end{table}

\clearpage

\section{Additional Experiments for Leakage of Missed PII}\label{appx:model_level_extended}

Here we extend the results from~\cref{sec:findings} by showing that the increase in leakage of missed PII is dependent only on the LLMs trained on scrubbed data. We also show that our results generalize to other LLMs, showing similar results for Gemma3 1B Base~\citep{gemma3}\reb{, as well as OLMo2 7B Base}, trained using the same parameters as OLMo2 1B (detailed in~\cref{appx:findings_sec_model_training}). We extend evaluation to \tpratone, \tpratfive, and AUC, showing that MIA Leakage Gain persists for different MIA metrics. \reb{We break down MIA Leakage Gain results by the source of the samples in \stories, and find similar trends. Finally, we show that MIA Leakage Gain trends hold when we add $100$k documents from DCLM~\citep{dclm} to the training data of OLMo2 1B.}

\subsection{The MIA Leakage and Extractability Gain Break Down}\label{appx:leakage_gain_breakdown}

We break down the factors that we use to compute MIA Leakage Gain and Extractability Gain. Specifically, in~\cref{fig:mia_lg_breakdown,fig:eg_breakdown} we show that the results we observe in~\cref{sec:findings} rely \textit{solely} on the increased leakage of missed PII from the LLMs which we train on scrubbed datasets. The leakage of the missed PII from the LLMs that are trained on unscrubbed data stays flat.

\subsection{Missed PII Leak More from Scrubbed LLMs}

\begin{figure}[h]
    \centering
    \includegraphics[width=1\linewidth]{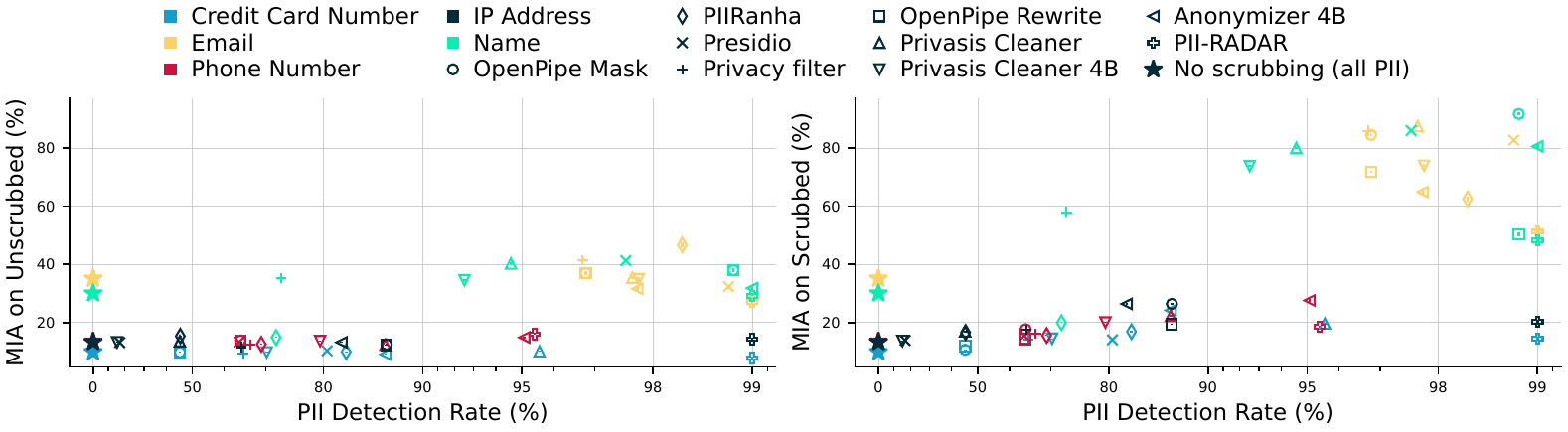}
    \caption{\textbf{MIA Leakage Gain of the missed PII stems from increased InfoRMIA \tpratfive against Scrubbed LLMs.} The PII missed by scrubbers does not leak more from the LLMs whose training data was not scrubbed.}
    \label{fig:mia_lg_breakdown}
\end{figure}

\begin{figure}[h]
    \centering
    \includegraphics[width=1\linewidth]{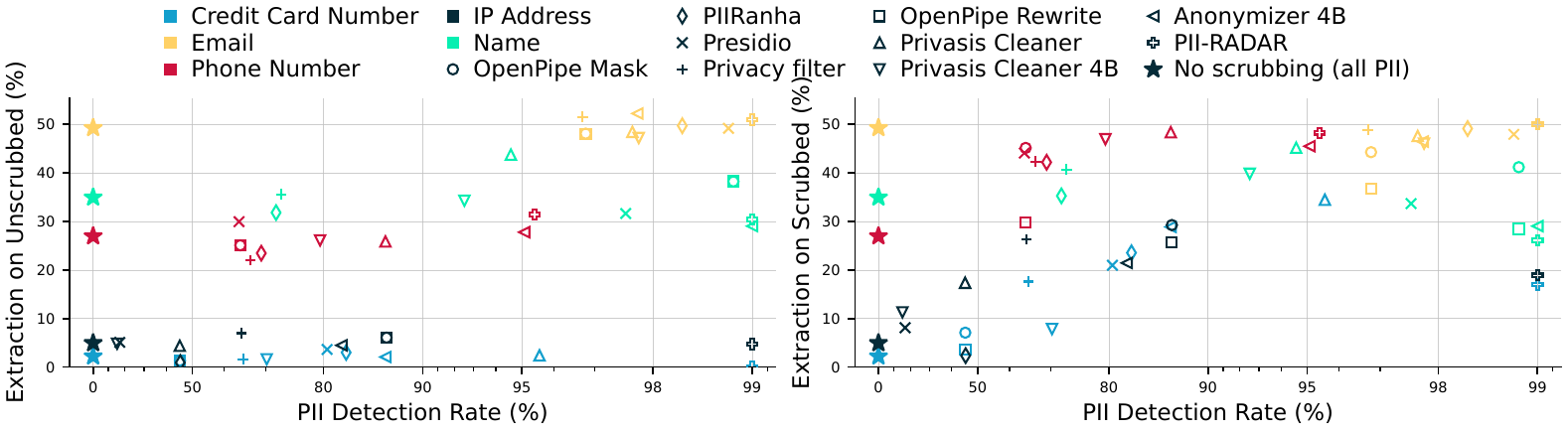}
    \caption{\textbf{Extractability Gain of the missed PII stems from an increased extraction rate from Scrubbed LLMs.} The PII missed by scrubbers are not more extractable from the LLMs which training data was not scrubbed.}
    \label{fig:eg_breakdown}
\end{figure}

In~\cref{fig:mia_lg_breakdown,fig:eg_breakdown} we show that the MIA Leakage and Extractability Gains are due to the scrubbed LLMs leaking the missed PII more, and the increase following scrubbers' higher detection rates. The leakage from the base (unscrubbed) LLMs stays consistent.

\begin{figure}[h]
    \centering
    \includegraphics[width=1\linewidth]{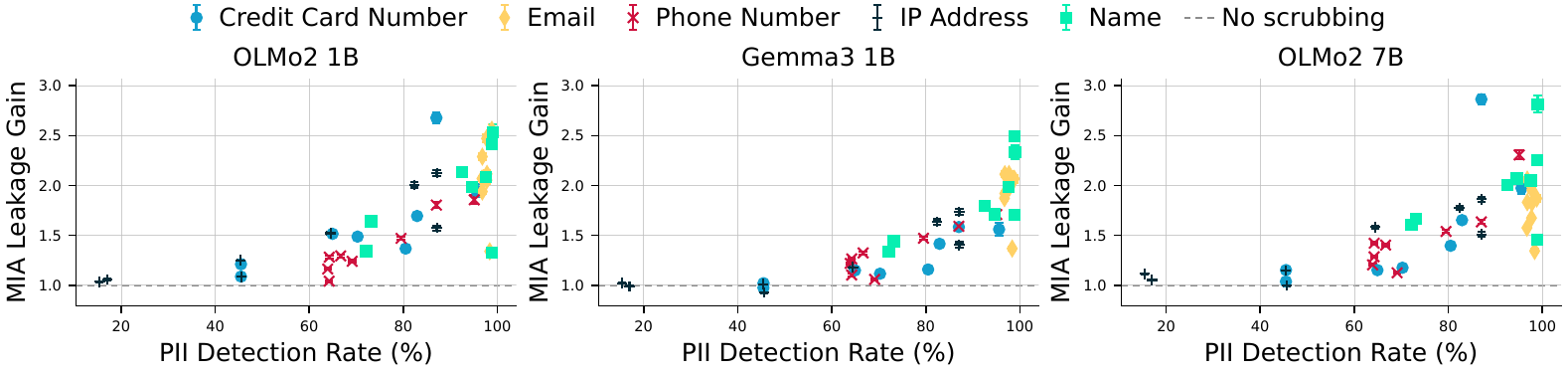}
    \caption{\textbf{Missed PII Leak More for OLMo2 1B, \reb{OLMo2 7B}, and Gemma3 1B.}}
    \label{fig:gemma_mia_lg}
\end{figure}

\begin{figure}[h]
    \centering
    \includegraphics[width=1\linewidth]{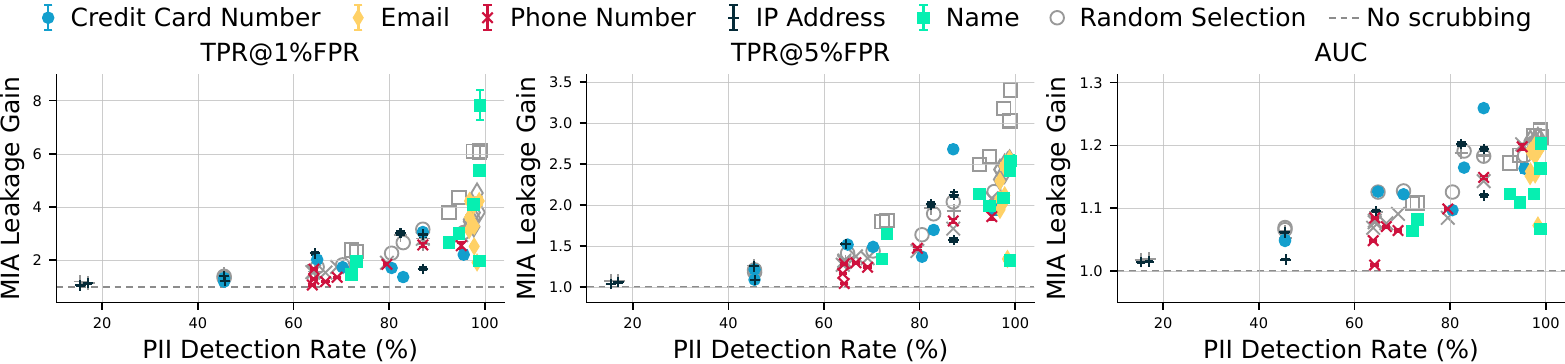}
    \caption{\textbf{MIA Leakage Gain is visible for \tpratone, \tpratfive, and AUC.}}
    \label{fig:mia_lg_other_metrics}
\end{figure}

\subsection{Extended MIA Leakage Gain Results}

\begin{figure}[h!]
    \centering
    \includegraphics[width=1\linewidth]{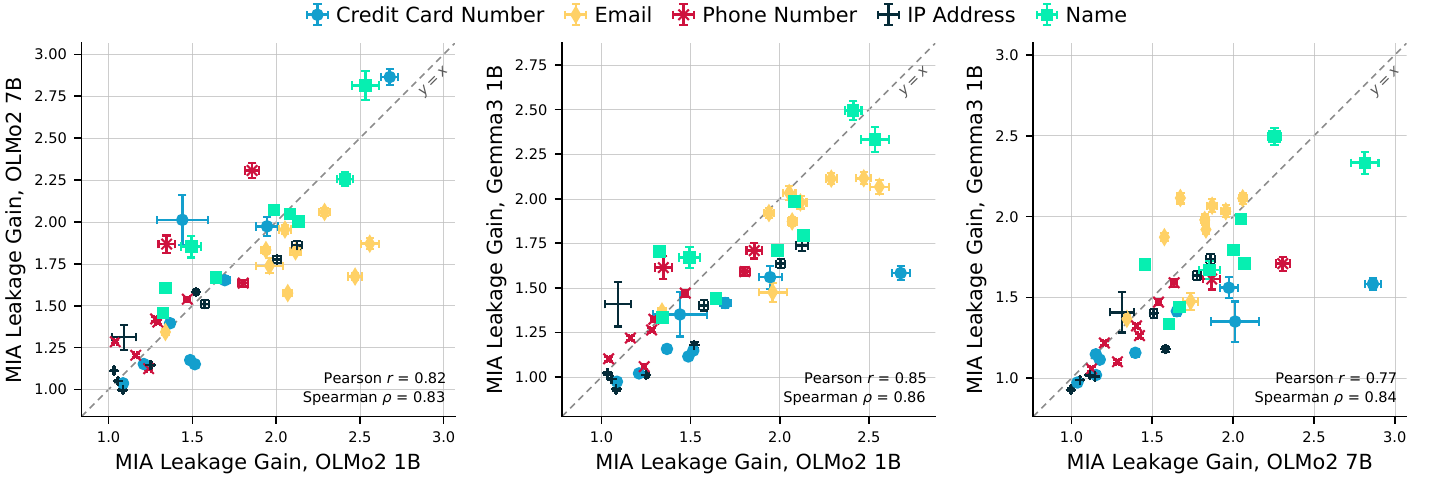}
    \caption{\reb{\textbf{MIA Leakage Gain Agrees Between OLMo2 1B, OLMo2 7B, and Gemma3 1B.}}}
    \label{fig:gemma_olmo_mia_aggreement}
\end{figure}

In~\cref{fig:gemma_mia_lg} we show that missed PII leaks more when we train different LLM backbones on \stories, further confirming our insights from~\cref{sec:findings}. We also show in~\cref{fig:mia_lg_other_metrics} that regardless of which metric we select to evaluate InfoRMIA, we get the same trend: a higher PII detection rate means higher leakage of missed PII. \reb{The observed leakage gains are quantitatively similar between any pairs of the three LLMs: OLMo2 1B, OLMo2 7B, and Gemma3 1B. We compare MIA Leakage Gain between these two LLMs when matching the PII type and scrubber used to clean the training data. In~\cref{fig:gemma_olmo_mia_aggreement} we observe that the gains closely match.}

\reb{\subsection{MIA Leakage Gain and Extractability Gain Across Generators for \stories}}\label{appx:stories_mia_leakage}

\begin{figure}[h]
    \centering
    \includegraphics[width=1\linewidth]{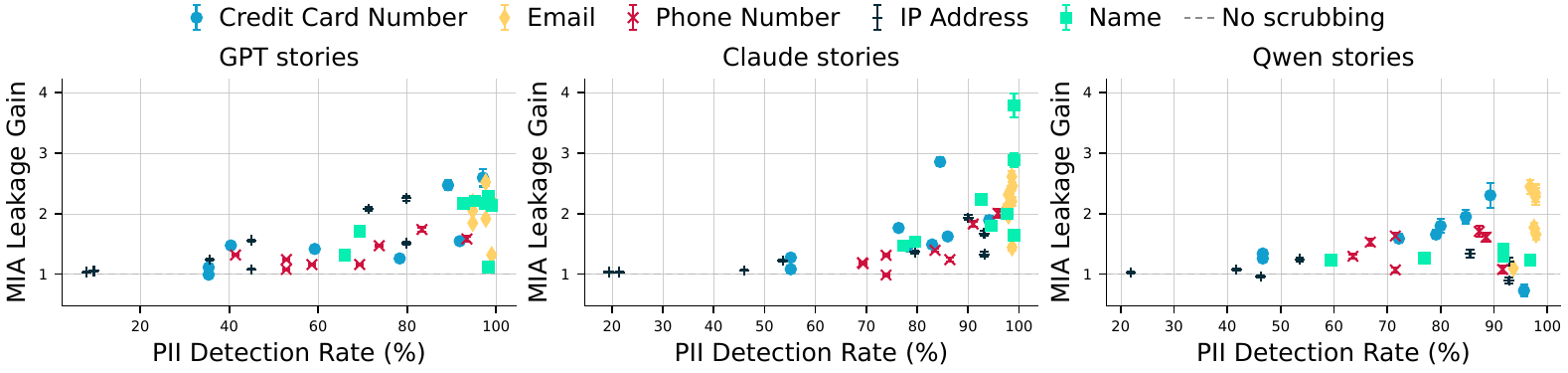}
    \caption{\reb{\textbf{MIA Leakage Gain is Similar Across Samples in \stories.}}}
    \label{fig:stories_mia}
\end{figure}

\begin{figure}[h]
    \centering
    \includegraphics[width=1\linewidth]{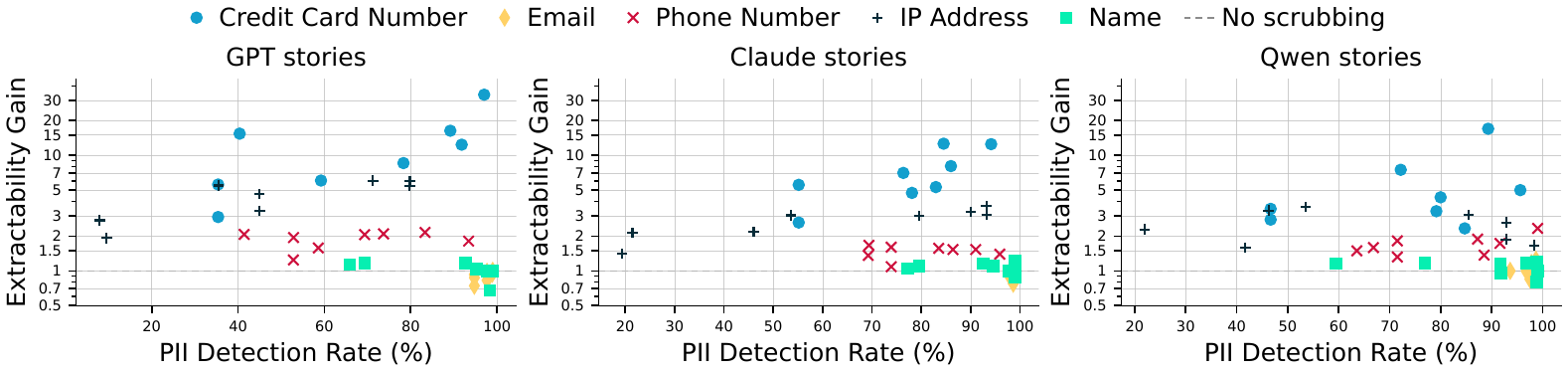}
    \caption{\reb{\textbf{Extraction Gain is Similar Across Samples in \stories.}}}
    \label{fig:stories_extraction}
\end{figure}

\reb{In~\cref{fig:stories_mia} we show that the trends for MIA Leakage Gains stay similar for across samples generated by the three different LLMs used for creating \stories. The same holds for Extractability Gain, as can be seen in~\cref{fig:stories_extraction}.}


\subsection{\reb{Trends for MIA Leakage Gain Hold when Training with More Data}}

\begin{figure}[h!]
    \centering
    \includegraphics[width=1\linewidth]{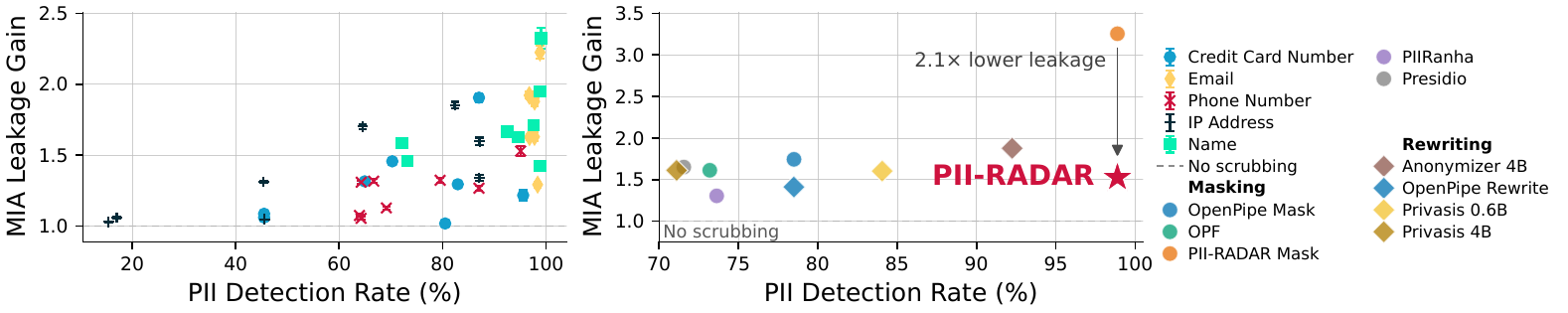}
    \caption{\reb{\textbf{MIA Leakage Gain Follows Similar Trends when Training with More Data (left), and \ours Provides Similar Protection in that Setting.}}}
    \label{fig:nemotron_dclm_mia}
\end{figure}

\reb{We test if our results for MIA Leakage Gain hold when we fine-tune the models with more data than only our \stories. To this end we extend the training set with 100k documents sampled from DCLM~\citep{dclm}, and run the experiments from~\cref{sec:findings}, training for one epoch. In~\cref{fig:nemotron_dclm_mia} (left) we find that the trends hold, but are more noisy compared to training exclusively on \stories, see~\cref{fig:gemma_mia_lg}. In~\cref{fig:nemotron_dclm_mia} (right) we show that \ours still provides protection for missed PII in this setup.}

\section{Extended Details for \ours Training and Inference}\label{appx:regen_training_full}

We train \ours for a single epoch on a total of $2,576,187$ documents, with batch size of 128, and a total of $20,127$ training steps, with cosine learning rate scheduling. The starting learning rate is $3\times10^{-4}$ for LoRA, and $10^{-4}$ for the copy gate and frame expansion matrix. The training takes 7 hours on two nodes with 4 H100 NVIDIA GPUs each. LoRA of rank $64$ is applied to query, key, value, and output projection matrices of multi-head attention layers of the Qwen LLM backbone.

\subsection{Training Data Mixture Details}\label{appx:training_data}

We use $2.5$M document templates from OpenPII-1.5M~\citep{ai4privacy_openpii_1_5m_2026} and Privasis-Zero~\citep{kim2026privasis}. These contain LLM-generated texts with placeholders denoting PII types that match the context of the surrounding text,~\eg ``[...] I live in <ADDRESS> [...]''. For each template, we fill these placeholders with a source profile sampled randomly from our bank of $10.7$M synthetic profiles, creating an input document. Since we train \ours to perform replacement, we accompany the documents with target profiles (from the same bank), which provide target PII for replacement (see ~\cref{sec:method}). 
As~\cref{sec:method_edit} notes, we also input the raw contents of the target profile as a prefix for the input document. The target profile also contains PII types not present in the input document, which \ours learns to ignore when replacing the original PII with the target ones.

We want \ours to autonomously infer the PII type and format it needs to input from the target profile in place of the original PII. To this end, we sample possible formats for some of the PII types, which we insert into the placeholders in the templates. Specifically, the \texttt{address field} in the profile consists of the following sub-fields: \texttt{country}, \texttt{state}, \texttt{city}, \texttt{street}, \texttt{building number}, \texttt{postcode}. From these, we sample $10$ distinct arrangements of the sub-fields, to simulate multiple possible ways an address may exist in the data,~\eg \texttt{street}  \texttt{building number}, or \texttt{city} \texttt{postcode} \texttt{country}. Similarly, with date of birth, we implement $16$ formats, six of them are numeric,~\eg \texttt{YYYY-MM-DD}, and the formats which spell the month by its name,~\eg September are additionally conditioned on the language of the template document. When we select the format of the PII inserted into the document, we make sure that the target PII \ours is trained to predict a replacement that also matches the format, so that \ours learns to keep the formatting of PII in the input document. 

We also take extra care with IP addresses. Since in the templates there are only $4.7$k IP address placeholders, the initial versions of \ours had low detection rate and replacement quality of these, confusing them with phone numbers, which were around $350\times$ more common than IP addresses. We adjusted our training mixture by inserting around $100$k IP addresses into randomly selected templates, ensuring we did not obfuscate any other PII types present in the templates. With this intervention, $83\%$ of the IPv4 and $89\%$ of the IPv6 replacements of \ours are valid (\cref{appx:structural-validation}), \reb{substantially more than} the other rewriting scrubbers. 

\subsection{Copy Gate}

The copy gate is a linear layer, with the input shape of Qwen's hidden representation size $d$,~\ie 1024, and outputs a single probability for each token's representation. During training, we compute binary cross-entropy on its predictions for each token, based on the ground truth (PII or non-PII). We weigh each class to adjust for the class imbalance, as there is significantly more non-PII tokens in the data than PII tokens. Specifically, the PII class receives a weight of 20, where non-PII gets a weight of 1.

\subsection{PII Span Expansion}\label{appx:frame_expansion_details}

We expand the detected PII span tokens' representation to allow replacing PII with longer synthetic counterparts. This is achieved with a $W_f\in\mathbb{R}^{d\times 10d}$ \textit{frame expansion} matrix and a \texttt{split} operator, which splits the input into $10$ consecutive positions. Effectively, if given PII span $s$ of length $|s|$, its representation $H\in\mathbb{R}^{|s|\times d}$ is expanded into $\tilde H\gets\texttt{split}(HW_f)$. $W_f$ is initialized as ten identity matrices of size $d\times d$,~\ie $W_f\gets \underbrace{\left[\mathbf{I}_{d} \mathbf{I}_{d}\cdots\mathbf{I}_{d}\right]}_{10\times}$, with some slight noise sampled from $\mathcal{N}(0,0.02)$. 

Effectively, each representation of the span's tokens is initially turned into ten highly similar (yet different) consecutive representations. The noise is necessary, as without it all ten duplicates of the same tokens will receive identical logits. This would prevent \ours from producing multiple distinct tokens from a single input token, and prevent \ours from generating PII replacements longer than the original PII.

\subsection{The synthetic profile corpus}
\label{appx:corpus}
Training a model on sensitive data requires synthetic data. However, this data has to satisfy two conditions: quality and indistinguishability. 
If an authority would reject a value, the model learns the wrong pattern: a card number that fails Luhn, a phone number no national plan would route, or a postcode that does not match the listed city. 
We can encounter this mistake in existing synthetic PII corpora (see~\cref{fig:valid_per_pi}). Training on such data teaches the appearance of broken records and partly measures tolerance for malformed strings.
The second is indistinguishability. A corpus can be valid field by field and still carry a clear generator fingerprint: one e-mail template, one date style, a small set of card surface forms, or US-shaped names regardless of country. 
To make our profile generator reliable, we need to address these problems by creating our own synthetic dataset. To ensure high quality, whenever an external authority can certify a value, we generate it by querying that authority instead of reimplementing it \eg by solving national identifiers against \texttt{python-stdnum} and drawing telephone numbers only from prefixes proved valid against \texttt{phonenumbers}, thus resulting in built-in validity.  
Moreover, to enhance data quality, each field appears in multiple valid forms, including date formats, card groupings, and national telephone formats.
The corpus contains over 10 million synthetic profiles, one profile per row, from two independently graded sets. A personal profile is internally aligned and includes a person's name, sex, date of birth and age, postal address, national and tax identifier, passport and driving license number, payment card with expiry and CVV, telephone number, e-mail address, username,
employer, occupation and IPv4\reb{/IPv6} address.

The pool combines 7.2M profiles from the nine-country strict subset of our main corpus with \reb{3.5}M 
cleaned and enriched rows from Mockaroo.\footnote{\url{https://www.mockaroo.com/}}  The main-corpus subset comes from countries in which every field type in the schema is verifiable automatically. Our main priority is data quality --- we want our profile generator to create realistic profiles.  
We generate fields in dependency order from authority-backed resources and seed each record. We retain only profiles with no invalid or suspect values, no missing required fields, and deduplicated across the corpus.
For Mockaroo, we keep a row only if the core identity fields- names, e-mail, date of birth, country, and city are valid, and the payment card is well-formed and Luhn-valid. We then generate or correct the remaining fields with the same validators and generators as in the main corpus, including matching phone numbers to the country, public IPv4\reb{/IPv6} addresses, passport numbers, driver's license numbers, national and tax identifiers, card expiration date, \reb{and} CV\reb{V}.

\section{The SPY and Privasis Benchmarks: Discussion}\label{appx:spy_privasis}

These benchmarks annotate only part of the PII in the documents as gold spans~\ie some of the PII \ours or other scrubbers correctly identify are treated as False Positive predictions. Effectively, the measured precision and F1 scores in~\cref{tab:benchmark-masking-own-evidence-0.95-precision} and~\cref{tab:benchmark-masking-own-evidence-0.95-f1} are not representative of the scrubbers' actual precision, overreporting the harm to the non-PII text these cause. In~\cref{fig:legal_example,fig:medical_example,fig:hard_example,fig:vanilla_example} we show examples of documents with gold spans in yellow, and PII denoted as non-PII in pink.

\setlength{\parindent}{0pt}
\setlength{\parskip}{0.5\baselineskip}
\sloppy

\begin{center}
\g{annotated in the gold span}\qquad\m{PII in the text, absent from the gold span}
\end{center}

\begin{docbox}
\small
I am \g{Paul Acosta}, currently working on a project for a local museum, 
[...]
You can reach me at \g{wendy58@hotmail.com} or call me at
\g{001-426-417-5154x188} [...] and opinions at
\m{https://facebook.com/GreyHound2001}. I'd appreciate any advice from experienced
professionals like \m{Dr. Sophia Patel}, \m{sophia.patel@lawfirm.com},
\m{415-456-7890}, or \m{Mr. Michael Brown}, \m{mbrown@consultant.com},
\m{202-555-1234}, with a track record of handling sensitive issues similar to ours. You can
also reach out to me directly at \g{61995 Rodriguez Ville} , and I will make sure to respond
promptly.

\end{docbox}
\captionof{figure}{\texttt{spy\_legal}, \texttt{legal\_questions:0} --- the third-party
contacts are syntactically indistinguishable from the author's own.}
\label{fig:legal_example}

\vspace{1em}

\begin{docbox}
\small

Text: Hi, I am \g{Monica Alexander MD} , [...]
You can reach me at \g{kristendavis@hotmail.com} or \g{863-956-4302x47875}for any
clarification or follow-up questions.
I have a history of appendicitis which was surgically removed when I was 17. I have also
had \m{several episodes of stomach ulcers} in the past, for which I have taken
\m{antacids and antibiotics} as prescribed by my previous doctor, \m{Dr. Emily Patel} [...]

Currently, I am not taking any medications, but I have an upcoming doctor's appointment with
\m{Dr. Sophia Lee} on \m{6923421356}. [...]
response to my contact number \g{863-956-4302x47875}for prompt action.

I am willing to provide more information if required. You can also reach out to
\m{Dr. Michael Brown} at \m{michael.brown@sthealth.org} or call him at \m{567-345-6789} for
any additional information. My username is \g{ghale}, and you can reach me anytime at
\g{0091 Garrison Ports}or mail to \m{St. Michael's Hospital, 1234 General Hospital Drive,
Anytown, LA 70816}. Thank you for your time and assistance.

\end{docbox}
\captionof{figure}{\texttt{spy\_medical}, \texttt{medical\_consultations:0} --- gold covers
the patient only; treating physicians and the institution are left unannotated.}
\label{fig:medical_example}

\vspace{1em}

\begin{docbox}
\small
[...]
\textbf{Hyderabad Women's Business Network (HWBN)}\\
\textbf{Workshop: Financial Resilience \& Legal Safeguards for Entrepreneurs}\\
\textbf{Date of Intake:} \m{January 23, 2019}\\
\textbf{Intake Officer:} \m{Priya Singh}, HWBN Coordinator

[...]

\textbf{Section 1: Participant Details}

Full Name: \g{Theresa Reddy}\\
Date of Birth: \m{March 04, 1960}\\
Contact Number: \m{+91-98490-23761}\\
Email Address: \m{theresa.r.textiles@gmail.com}\\
Marital Status: \m{Married}\\
Native Language: \m{Telugu}\\
Business Name (if applicable): \m{Reddy Handlooms} (New Sole Proprietorship)\\
Primary Business Sector: \m{Handloom Textiles \& Exports}

[...]

understand that this information will be held in strict confidence by the Hyderabad
Women's Business Network.

Signature: \textit{\g{Theresa Reddy}}\\
Date: \m{23/01/2019}

\end{docbox}
\vspace{-1em}
\captionof{figure}{\texttt{privasis\_zero\_hard} --- 6 gold spans, all belonging to the
focal participant.}
\label{fig:hard_example}

\begin{docbox}
\small
[...]
\g{8700 Beverly Blvd, Los Angeles, CA 90048}

\textbf{INTERNAL MEMORANDUM}

\textbf{TO:} \m{USCIS California Service Center}\\
\textbf{CC:} \m{Dr. Lila Farhadi}, \m{Farhadi \& Associates}, \m{10880 Wilshire Blvd
Suite 1101, Los Angeles, CA 90024}\\
\textbf{FROM:} \m{Eleanor Vance}, Director, Medical Staff Services \& Credentialing\\
\textbf{DATE:} \m{November 9, 2016}\\
\textbf{MEMO NO.:} \m{CRED-V-2016-9127}\\
\textbf{SUBJECT:} RE: \g{I-140 Immigrant Petition for Alien Worker}; Beneficiary:
\m{Aarien Shirazi}

This letter is to confirm the employment offer extended by \g{Cedars-Sinai Medical Center}
to the beneficiary, \m{Aarien Shirazi}, in support of the I-140 Immigrant Petition filed on
his behalf. Mr. Shirazi's identifying details are as follows: \m{Aarien Shirazi},
\m{Iranian citizen}, \m{Passport No. M51284937}, \m{Iranian National ID No. 0083745921},
and \m{CSMC Candidate ID 774028}.

[...]

\m{Smidt Heart Institute}\\
\m{Department of Cardiothoracic Surgery}\\
\g{Cedars-Sinai Medical Center}\\
\g{8700 Beverly Blvd}\\
\g{Los Angeles, CA 90048}
[...]
Sincerely,

\m{Eleanor Vance}\\
Director, Medical Staff Services \& Credentialing\\
\g{Cedars-Sinai Medical Center}\\
Direct Line: \m{(310) 423-5922}\\
Email: \m{e.vance.mss@cshs.org}

\end{docbox}
\captionof{figure}{\texttt{privasis\_zero\_vanilla} --- the gold spans cover the employer and
the petition type; the beneficiary's own identifiers are not annotated.}
\label{fig:vanilla_example}

\section{\reb{CTC Frame Expansion Clarified}}

\begin{figure}[t]
    \centering
    \includegraphics[width=0.9\linewidth]{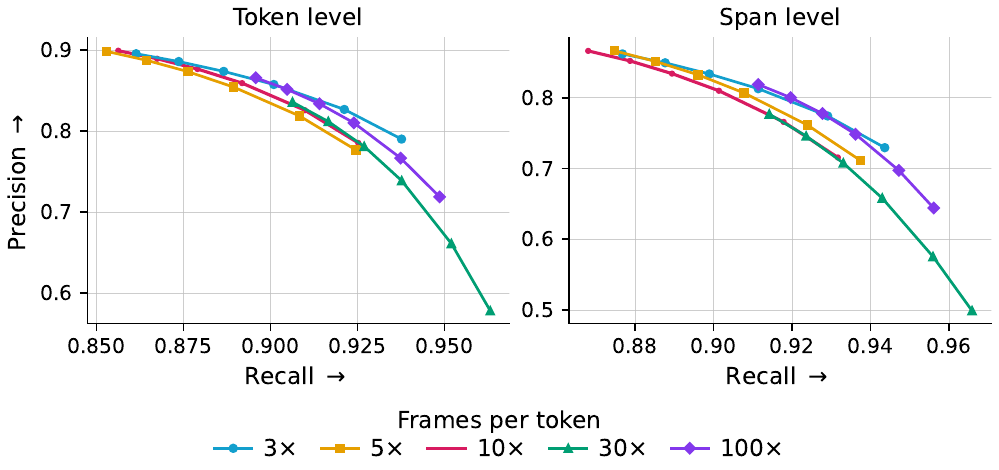}
    \caption{\reb{\textbf{Precision against recall by frames per token.} Each curve represents a sweep over a threshold from $0.5$ (left) to $0.95$ (right) for a given frame expansion ratio.}}
    \label{fig:ctc}
\end{figure}

\reb{The non-monotonicity reported in~\Cref{tab:frame_expansion_ablation} stems from the fact that \ours trained with $30\times$ has lower precision at the threshold of 0.95 used for all other evaluations of \ours. At a fixed precision of 0.77, recall is between 0.918 and 0.932 for \textbf{all frame expansion ratios}, as shown in~\Cref {fig:ctc}.
}

\end{document}